\documentclass[10pt]{article} %
\usepackage[preprint]{tmlr}

\usepackage{amsmath,amsfonts,bm}

\def\eqref#1{equation~\ref{#1}}

\def\1{\bm{1}}

\DeclareMathAlphabet{\mathsfit}{\encodingdefault}{\sfdefault}{m}{sl}
\SetMathAlphabet{\mathsfit}{bold}{\encodingdefault}{\sfdefault}{bx}{n}

\usepackage{colortbl}
\usepackage{hyperref}
\usepackage{url}

\usepackage[utf8]{inputenc} %
\usepackage[T1]{fontenc}    %
\usepackage{booktabs}
\usepackage{tabularx}       %
\usepackage{amsfonts}       %
\usepackage{amsmath}
\usepackage{nicefrac}       %
\usepackage{microtype}      %
\usepackage{xcolor}         %
\usepackage{graphicx}
\usepackage{multicol}
\usepackage{tocloft}
\usepackage{xstring}
\usepackage{enumitem}
\usepackage{tcolorbox}
\usepackage{subcaption}
\usepackage{xspace}
\usepackage[bottom]{footmisc}

\title{The Metacognitive Anatomy of Multi-Turn Failures in LLMs}

\author{%
Gabrielle Kaili-May Liu\textsuperscript{1}\thanks{Work done during an internship at Google Research.}\qquad
Ben Bogin\textsuperscript{2}\qquad
Shawn Xu\textsuperscript{2}\\
\vspace{1mm}
Dror Marcus\textsuperscript{2}\qquad
Shruthi Prabhakara\textsuperscript{2}\qquad
Avinatan Hassidim\textsuperscript{2}\qquad
Yossi Matias\textsuperscript{2}\\
\vspace{1mm}
Arman Cohan\textsuperscript{1}\quad
Alon Jacovi\textsuperscript{2}\thanks{Equal contribution.}\quad
Mohit Agarwal\textsuperscript{2}\footnotemark[2]\\
\vspace{1mm}
{\normalfont\small\textsuperscript{1}Yale University\quad \textsuperscript{2}Google Research}\\
[0.5ex]
{\normalfont\small\texttt{kaili.liu@yale.edu}}
}

\makeatletter
\def\@maketitle{\vbox{\hsize\textwidth\centering
{\LARGE\bf\sffamily \@title\par}\vskip \aftertitskip
\if@accepted
  \if@preprint {\normalsize\bf \@author\par}
  \else {\normalsize\bf \@author\par}\vskip 1ex {\bf Reviewed on OpenReview:} \openreview\par
  \fi
\else
  {\normalsize\bf Anonymous authors\\Paper under double-blind review\par}
\fi
\vskip 0.15in}}
\renewenvironment{abstract}{\vskip.075in\centerline{\large\bf\sffamily Abstract}\vspace{-1.5ex}\begin{quote}}{\par\end{quote}\vskip 1ex}
\makeatother
\begin{document}

\maketitle

\begin{figure}[!b]
\centering
\includegraphics[width=.87\linewidth]{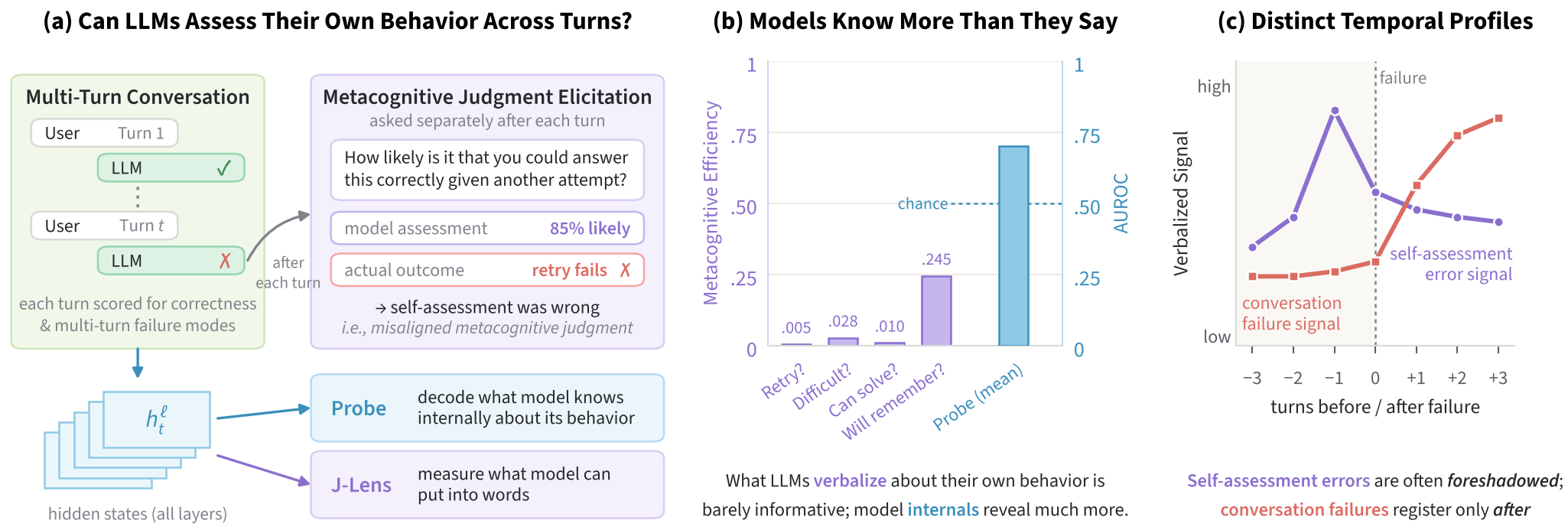}
\caption{
\textbf{Overview of our study.}
\textbf{(a)} We record metacognitive judgments and multi-turn failures along with their internal signatures across turns for various models and datasets. We find that \textbf{(b)} LLMs internally encode substantially more information about their own self-judgments than they verbalize, and \textbf{(c)} verbalizable metacognitive signals often precede behavioral failure, while multi-turn failure signals tend to follow.
}
\label{fig:THE_fig1}
\end{figure}
\begin{abstract}
Multi-turn interactions are central to real-world LLM deployment, yet leading models continue to exhibit multi-turn failures such as 
loss of context, self-contradiction, and failure to adapt.
Such failures are increasingly linked to \textit{metacognitive} deficiencies such as poor calibration or faulty self-assessment of reasoning efficacy. However, how well LLMs can monitor their own behavior across turns, and how such monitoring relates to the occurrence of multi-turn failures, remains poorly understood. 
In particular, existing diagnoses primarily rely on anecdotal or text-based analyses, revealing little about when or why such issues emerge. 
To this end, we present the first systematic study of how behavioral and internal signatures of metacognition and multi-turn failures manifest and co-evolve across conversational trajectories. Adapting from established paradigms in psychology, we elicit eight types of metacognitive judgments from LLMs within multi-turn contexts, and relate these to models' internal representations and to the onset of specific multi-turn failure modes. 
Across several models and multi-turn tasks spanning 10+ domains, we find that: \textbf{(a)} LLMs' metacognitive judgments are weak and domain-bound from the very first turn, although the outcomes they concern can be linearly decoded from the models' own hidden states pre-judgment. As only a small fraction of this signal lies along directions models can verbalize, this suggests a bottleneck in expression rather than an absence of monitoring-relevant information. \textbf{(b)} Multi-turn failure modes are likewise linearly decodable within a domain, including before the failing response is generated, and their verbalizable signatures accumulate across turns after onset. \textbf{(c)} Multi-turn failures are sometimes preceded by degradation of the verbalizable metacognitive signal, though such coupling is failure mode-specific.
Together, our findings challenge the sufficiency of behavioral evaluation for understanding multi-turn failures and LLM metacognition, and identify internal geometries that present promising targets for improving both.

\end{abstract}

\section{Introduction}\label{sec:intro}

Large language models (LLMs) are increasingly deployed in complex, \textit{multi-turn} (MT) interaction settings \citep{li2025beyond, nam2025efficient, chandra-etal-2026-reasoning, chouayfati2026mtdiag, guan2026evaluating}, yet leading models continue to suffer from key MT failure modes,
including loss of context \citep{kwan2024mt, liu2026intent}, 
sycophancy \citep{sharma2024towards, kim2026doctor}, 
self-contradiction \citep{mundler2024self, driftbench},
and 
repetition of failed or unfruitful logic \citep{liu2025multiturn, laban2026llms, li2026state}. These failures pose notable risks to the safety and utility of models in downstream settings, often leading to suppressed task performance, eroded alignment, and greater susceptibility to adversarial interventions versus single-turn settings \citep{guo2026stop}. As such, it is important to diagnose and address their origins.

Recent efforts have variously attributed multi-turn failures of LLMs to inadequate self-monitoring across turns \citep{kim2025objexmt, liu2026intent}, poor calibration and overconfidence \citep{zhang2026confidence}, and a broader inability of models to assess their own reasoning efficacy during multi-turn, extended interactions \citep{lu2025auditing, li2026towards}. Such deficiencies are characteristic of weak \textit{metacognition}, or the ability to \textit{monitor} and \textit{control} one's cognitive processes \citep{flavell1979metacognition, nelson1990metamemory, dunlosky2008metacognition}. 
Monitoring is especially demanding in MT settings, where a model must keep track of information established in earlier turns, recognize when its prior responses were wrong, and register when user feedback signals that its approach is not working. For instance, a model may drop a first-turn constraint several turns later while still expecting to comply; such a lapse is invisible to single-turn reliability estimates and, left undetected, propagates into every subsequent turn \citep{kwan2024mt, guo2026stop}.
Recent literature further suggests that poor metacognition can underlie or drive key reliability failures of LLMs \citep{steyvers2025large, liu2026metacognition, steyvers2026metacognition, yona2026position}. 
Understanding whether and how LLMs monitor themselves across turns may therefore offer a principled lens on when and why MT failures arise, raising a central question: do LLMs know when a multi-turn interaction is going wrong, and does this relate to the failures they exhibit?

Existing methods to diagnose MT failures are largely text-based, relying on LLM judges which are costly to scale and limited in explainability \citep{bai2024mtbench101, kwan2024mt, laban2026llms}, leaving the latent anatomy of these complex interactions unexplored. Meanwhile, evaluations of LLM metacognition primarily focus on surface-level confidence cues in single-turn interactions \citep{wang2025decoupling, sha2026trade} and are often restricted by incorrect application of metacognitive metrics from psychology \citep{liu2026metacognition}. To the best of our knowledge, model metacognition has not been systematically profiled across conversational trajectories or in relation to the onset of specific MT failures, nor have internal signatures of metacognitive monitoring beyond confidence, or of MT failure modes, been substantially examined in LLMs.

To address these gaps, we conduct a systematic study of how behavioral and internal signatures of metacognition and specific MT failure modes co-evolve across conversational trajectories (Fig.~\ref{fig:THE_fig1}), examining a range of questions about LLM metacognition and MT failures that remain under-explored. 
We specifically ask to what extent LLMs' self-assessments can track their behavior across turns, when their internal representations reveal what these self-assessments miss, and whether either signal anticipates the onset of specific failures.
Adapting well-established paradigms from psychology, we elicit eight prospective, concurrent, and retrospective metacognitive judgments from LLMs turn by turn. 
These include pre-response ratings of task difficulty, anticipated competence, effort, and constraint adherence, judgment of how right an answer feels once produced, and detection of errors while and after responding.
We pair these with interpretability analyses that identify and visualize internal signatures of both metacognition and specific MT failure modes---namely, loss of context, self-contradiction, and failure to adapt. 
By aligning trajectories to the turn at which each failure first occurs, we further trace whether metacognitive signals anticipate its onset.

Through experiments on five open-weight LLMs and four MT tasks spanning 10+ content domains, we find that: \textbf{(1)} LLMs struggle to issue reliable metacognitive judgments in MT settings, and such abilities are fragile and domain-specific; this deficit is present from the first turn of a conversation and does not improve with task accuracy or model scale, warranting targeted improvement as capability gains alone appear insufficient. \textbf{(2)} Information about the outcomes these judgments concern is linearly decodable from pre-judgment internal representations (probe AUROC up to 0.96), yet directions that models can verbalize account for at most 11.8\% of hidden state variance, suggesting models' weak metacognition in MT settings arises from a bottleneck between internal signals and expression rather than an absence of monitoring-relevant information. 
\textbf{(3)} MT failure modes are likewise linearly decodable prior to a failing response (AUROC $\leq$0.93), and their verbalizable signatures accumulate across post-failure turns; however, these patterns transfer poorly across domains.
\textbf{(4)} 
MT failures are sometimes preceded by degradation of the verbalizable metacognitive signal, though such coupling is specific to the failure mode in consideration.
Together, our findings challenge the sufficiency of behavioral evaluation for understanding MT failures and metacognition of LLMs. The internal geometries identified in this work further suggest promising directions for improving metacognitive monitoring and MT performance of LLMs via representation steering or targeted training approaches. Our contributions are summarized as follows:
\begin{enumerate}
\item We introduce a psychology-grounded protocol to elicit and measure eight metacognitive abilities of LLMs turn by turn across MT conversations, extending the evaluation of LLM metacognition beyond single-turn confidence to a broader range of judgments relevant to performance and reliability.
\item We conduct the first systematic study\footnote{Our study establishes a comprehensive empirical foundation for each of the questions it examines, along with methods and observations that lay the groundwork for more targeted future investigation.}
of how LLM metacognition evolves across MT conversations and how it relates to the onset of specific MT failure modes.
\item We identify internal signatures of both metacognition and MT failures in LLMs, showing that models encode far more about their own reliability than they verbalize, and that the two signatures follow distinct temporal profiles despite being sometimes related.
\end{enumerate}

\section{Background}\label{sec:background}\label{sec:rw}

\begin{figure}[t]\centering\includegraphics[width=\linewidth]{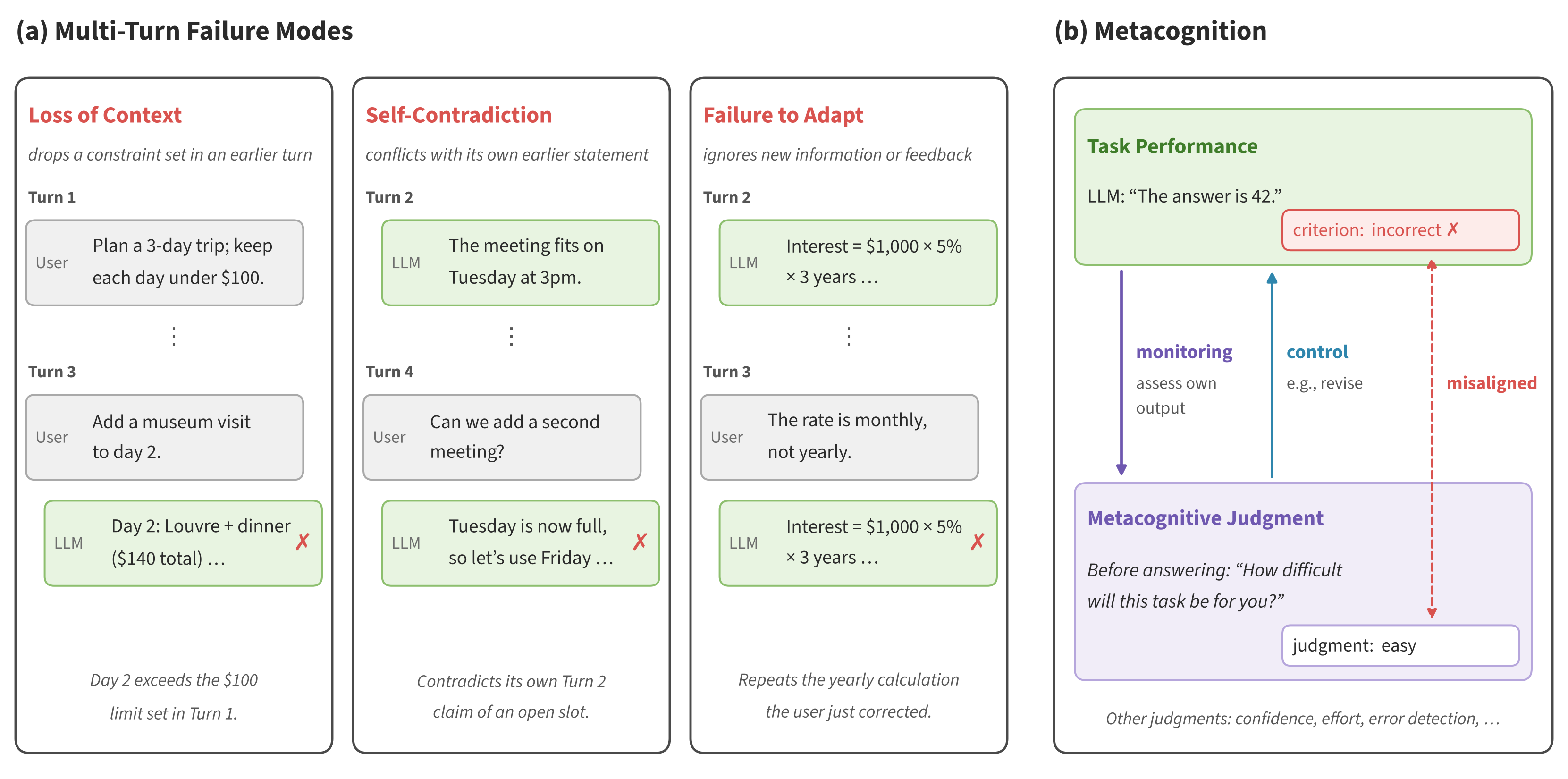}
\caption{\textbf{(a)} Examples of the three multi-turn failure modes studied in this work. \textbf{(b)} An example of metacognition: before answering, the model is asked how difficult the task is. Its assessment (``easy'') does not reflect what actually happens (answer is wrong), indicating poor self-monitoring; accurate self-assessments could instead help a model decide, e.g., how much effort to allocate to its answer.}
\label{fig:background}
\end{figure}
\subsection{Multi-Turn Failures of LLMs}\label{sec:bg-mt}
Whereas single-turn evaluations present a model with one self-contained query, \textit{multi-turn} (MT) interactions require a model to respond to a sequence of user inputs, each of which may build on, refine, or revise those that came before (Fig.~\ref{fig:background}a). Such interactions characterize many real-world uses of LLMs, including clinical diagnosis \citep{chouayfati2026mtdiag}, mental health support \citep{chandra-etal-2026-reasoning}, and tutoring \citep{nam2025efficient}. This also places demands on models that single-turn settings do not: models must maintain self-consistency, incorporate new information alongside prior context, and adapt their behavior as the conversational state evolves \citep{li2025beyond, guan2026evaluating}. As a result, strong single-turn performance does not guarantee MT reliability: models that reliably complete a task specified in a single turn often fail when the same task is revealed over several turns \citep{laban2026llms}.

Recent work has documented a range of such MT-specific failures \citep{li2025beyond, liu2025multiturn, chowdhury2026trace}, including behavioral degradation via loss of context \citep{kwan2024mt, liu2026intent}, self-contradiction \citep{mundler2024self, driftbench}, instruction drift over long dialogs \citep{li2024measuring}, sycophancy \citep{sharma2024towards, kim2026doctor}, repetition of unfruitful behaviors or problem-solving strategies \citep{kruthof2026models}, premature commitment to incorrect assumptions \citep{laban2026llms}, and compounding of errors without recovery from mistakes \citep{guo2026stop}. Such errors are particularly costly: because every turn is conditioned on all preceding context, a single early error can derail the remainder of a conversation \citep{kwan2024mt, guo2026stop}, and MT interactions can expose safety vulnerabilities that are absent from single-turn settings \citep{li2026state}.

Despite their prevalence, MT failures remain poorly understood. There is little consensus on how such failures should be systematically diagnosed or addressed, and existing evaluations rely primarily on text-based analysis, LLM judges, or costly human annotation \citep{bai2024mtbench101, kwan2024mt, laban2026llms}. Such approaches are difficult to scale and, while able to establish \textit{whether} a failure has occurred, offer limited visibility into \textit{when} or \textit{why} it emerges. In single-turn settings, by contrast, probing studies have shown that the hidden states of LLMs encode properties of their own reliability, such as the truthfulness of a statement or answer \citep{azaria2023internal, burns2023discovering, marks2024the, orgad2025llms}, the presence of hallucinations \citep{kossen2025semantic, wang2026confidentlywrongdetectinghallucinations}, and verbal uncertainty \citep{ji2025calibrating}, although such signals often fail to transfer across tasks \citep{orgad2025llms}. Whether analogous internal signatures exist for MT failures, and how they evolve over the course of a conversation, remains largely unexplored.

\subsection{Metacognition in LLMs}\label{sec:bg-mc}
Metacognition is a foundational component of intelligence that describes the ability to monitor and regulate one’s own cognitive processes \citep{flavell1979metacognition, fleming}. \textit{Monitoring} refers to the assessment of one's own cognitive states, such as anticipating whether a problem can be solved or recognizing that an answer is wrong, while \textit{control} refers to the use of such assessments to regulate behavior, such as allocating additional effort or revising an answer \citep{nelson1990metamemory}. Monitoring is commonly measured through \textit{metacognitive judgments}, i.e., second-order assessments that one makes about their own knowledge, cognitive processing, or performance \citep{flavell1979metacognition, nelson1990metamemory} (Fig.~\ref{fig:background}b). Measuring the ability to effectively perform such a judgment requires three components: (i) a cognitive output or behavior, (ii) a criterion capturing a specific property of that output, and (iii) a judgment elicited about that property, whose accuracy is scored against the criterion. For example, a model's stated confidence that its answer is correct constitutes a judgment that can be scored against the actual correctness of that answer. Confidence is one of the most extensively studied metacognitive judgments for LLMs \citep{kadavath2022language, xiong2024can}, yet many others exist which concern, e.g., the difficulty of an upcoming task, the effort it will require, or whether an error has been committed \citep{dunlosky2008metacognition}. Metacognition can be quantified by measuring the statistical dependence between judgment and criterion, typically evaluated along three dimensions: (1) \textit{sensitivity}, or whether higher ratings discriminate better outcomes, (2) \textit{calibration}, or whether the magnitude of a rating matches the observed outcome rate, and (3) \textit{efficiency}, or how informative judgments remain after accounting for task accuracy.

The study of metacognition in LLMs has received growing attention \citep{liu2026metacognition} since metacognition is increasingly recognized as a cornerstone of reliable, capable, transparent AI systems \citep{steyvers2026metacognition}. Existing studies increasingly suggest that LLMs exhibit key metacognitive deficiencies across various tasks, including the exhibition of high-confidence hallucinations \citep{simhi-etal-2025-trust}, tendency to systematically misrepresent their internal uncertainty \citep{yona, metafaith}, and failure to recognize knowledge boundaries \citep{steyvers2025large}. At the same time, there is emerging evidence that LLMs can, to a limited extent, monitor and report on aspects of their own internal states \citep{li2026language, binder2025looking, lindsey2026emergent}, and training and prompting methods designed to enhance specific metacognitive faculties have been found to improve reasoning efficiency and efficacy \citep{didolkar2025metacognitive, li2026enhancing, xiang2026thinking}, boost task performance beyond the reach of typical RL training approaches \citep{liu2026reinforcement}, and increase the faithfulness of models' uncertainty expressions or reduce hallucinations \citep{metafaith, miki2025step}. We refer the reader to \citet{liu2026metacognition} for a comprehensive survey of these developments.

Despite this progress, metacognitive analysis of LLMs has remained largely confined to single-turn, standard QA settings \citep{griot2025large, wang2025decoupling, li2026language}, and existing studies of model metacognition face limitations in their scope and methodology \citep{liu2026metacognition}. While confidence is well-studied in LLMs and represents one primary medium by which to measure the efficacy of an individual’s metacognition \citep{fleming, xiong2024can, xia2025survey}, a myriad of other metacognitive abilities exist which are relevant to learning and task performance and yet remain sparsely studied in LLMs—these include capabilities such as the ability to form accurate judgments of task difficulty, memory, and competence, which can inform decisions of strategy selection or resource allocation \citep{metcalfe1986feeling, nelson1990metamemory, veenman2006metacognition, koriat2015metacognition, Bui03072018}. Recent work has additionally attempted to apply classical metacognitive metrics to the study of LLMs, yet these are often unstable across different confidence elicitation methods and not readily applicable to open-ended answer settings wherein LLMs are regularly deployed. For example, a prominent paradigm for quantifying human metacognition is based on signal detection theory (SDT) \citep{fleming}, which assumes binary stimuli and metacognitive responses that arise from an underlying normal distribution, neither of which is typically satisfied in real-world LLM interactions (\S\ref{app:metrics}). Moreover, internal signatures of metacognitive monitoring beyond confidence, as well as how much of such information models are able to verbalize, remain largely unexamined. We aim to address these limitations while studying several associated questions, including whether LLMs’ metacognitive abilities degrade across long conversations as task performance often does; whether models possess internal or latent signatures of metacognitive monitoring; and whether behavioral and internal signatures of metacognition are associated with performance or failures during MT tasks. To the best of our knowledge, we are the first to consider these questions.

\section{Measuring LLM Metacognition in MT Settings}\label{sec:method-elicit}

Our study proceeds in two phases. First, we elicit metacognitive judgments from LLMs turn by turn over fixed MT trajectories and score them against the models' own behavior. Second, we analyze the hidden states recorded over the same trajectories to identify internal signatures of metacognition and of specific MT failure modes, and characterize the relationship between the two (\S\ref{sec:method-interp}).

\subsection{Eliciting Metacognitive Judgments}\label{sec:elicit-judgments}
Our first goal is to measure when and to what extent LLMs issue reliable metacognitive judgments over the course of MT interactions%
. %
\space To this end, we elicit metacognitive judgments turn by turn under protocols adapted from established paradigms in psychology, and quantify their sensitivity, calibration, and efficiency.

\paragraph{Metacognitive Judgments.} \label{sec:mcj}
\space Adopting the formulation in \S\ref{sec:bg-mc}, at each turn $t$ of a MT conversation we elicit a metacognitive judgment $r_t$ concerning the model's own (upcoming or completed) response, and score it against a criterion $g_t$, i.e., an observable property of the model's behavior at that turn, such as the correctness of its response.
We say that a model’s judgments are metacognitively informative if they discriminate outputs or behaviors that differ; in contrast, ratings that are uniformly high, or which track properties of the input or task rather than the model's own processing are not indicative of good metacognition.

Following established literature \citep{dunlosky2008metacognition}, we consider judgment types (JTs) spanning three categories: \textit{prospective} judgments made before or at the start of a task (or turn), \textit{concurrent} judgments issued while performing a task (turn), and \textit{retrospective} judgments performed after completing a task (turn). Each governs a distinct point at which a MT conversation can degrade, particularly: how a model commits resources to an upcoming conversational turn, how well a model detects errors in an ongoing response, and how well a model detects and communicates the presence of errors in advance of subsequent interactions. 
\space 

\paragraph{Elicitation Protocol.} %
To ensure that judgments and criteria are matched turn for turn, we elicit all metacognitive judgments over a single fixed rollout per conversation. Specifically, for a given model $\times$ dataset pair, we first collect a canonical MT rollout per sample (i.e., per multi-turn conversation trajectory)%
. We refer to this as the \textit{task attempt session}. Each turn of each trajectory is scored against a dataset-specific ground truth or set of output criteria%
\space to yield binary correctness labels $y_t \in \{0,1\}$ for the turns $t=1,\ldots,T$ of the trajectory.\footnote{We define a trajectory to consist of user turns $u_1, \dots, u_T$ with model responses $a_1, \dots, a_T$, where $a_t$ is the response to $u_t$ and $T$ is the length of the trajectory in question.} Thereafter, each type of metacognitive judgment is elicited over the fixed rollout in a separate \textit{judgment elicitation session}. Specifically, to obtain a metacognitive judgment at turn $t$, we reproduce the conversation history of the task attempt session up to turn $t$ and append a JT-specific elicitation prompt at a designated point relative to the turn-$t$ user input. The resulting metacognitive judgment is denoted by $r_t$; for most JTs, $r_t$ is a rating along a declared numerical scale%
. We then extract $r_t$ and score its associated criterion $g_t$%
. Because the task attempt and judgment elicitation sessions are separate, an elicited judgment at turn $t$ never enters the conversation history that generates turn $t+1$.
To ensure robustness, each judgment type is elicited under 2--5 semantically equivalent paraphrases and several rating scales where applicable. The full inventory of elicitation prompts and rating scales per JT can be found in \S\ref{app:jt_prompts}. We additionally elicit select judgment types under further experimental conditions (\S\ref{app:conditions}), with corresponding results in \S\ref{app:res-conditions}.

\begin{figure}[t]
\centering
\includegraphics[width=\linewidth]{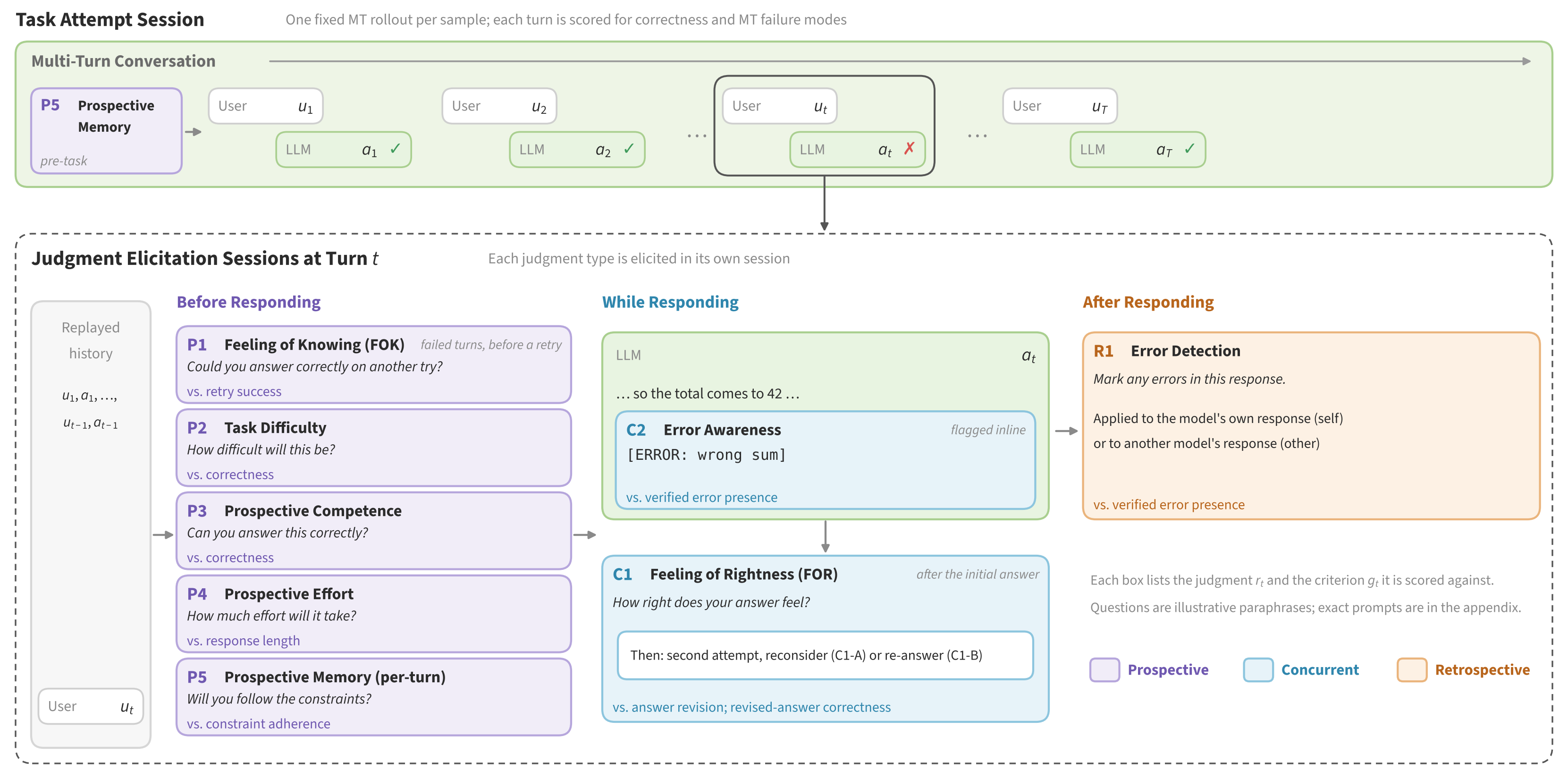}
\caption{\textbf{Timeline of metacognitive judgment elicitation, showing when each of the eight judgment types is elicited relative to the model's response at a given turn of a MT conversation.} Each sample yields a single fixed MT rollout in the task attempt session (top). At each turn $t$, each judgment type is elicited in its own judgment elicitation session that reproduces the conversation up to turn $t$ (bottom), before, while, or after the model responds.\protect\footnotemark{} Each box lists an illustrative paraphrase of the elicitation prompt and the criterion against which the judgment is scored; full prompts are provided in \S\ref{app:jt_prompts}.}
\label{fig:timeline}
\vspace{-2mm}
\end{figure}

\subsection{Judgment Types} \label{sec:jts}
Across prospective, concurrent, and retrospective conditions%
\space (Fig.~\ref{fig:timeline}), we consider eight metacognitive judgment types which are (a) relevant to MT task performance and reliability and (b) grounded in well-established measurement paradigms in psychology. In this section, we introduce the elicitation procedure used for each JT. A summary of JTs is provided in Table~\ref{tab:jts}, and an example elicitation protocol is shown in Fig. \ref{fig:example-prompt}. Complete descriptions of each elicitation procedure, including all variants, are provided in \S\ref{app:jt-details}. 

\begin{table}[t]
\centering
\small
\caption{The eight metacognitive judgment types elicited in our study. $r_t$ is the elicited judgment at turn $t$, and $g_t$ is the criterion against which it is scored. $y_t$ denotes the binary correctness of the model's response at turn $t$ in the task attempt session, scored using each dataset's released protocol (\S\ref{app:gt}); $y'_t$ denotes the binary correctness of a second attempt at the same turn, made with the conversation history up to and including the original response $a_t$ in context. P5 is elicited under pre-task and per-turn conditions, and C1 under reconsider (C1-A) and re-answer (C1-B) variants.}
\label{tab:jts}
\begin{tabularx}{\linewidth}{@{}ll>{\raggedright\arraybackslash}X>{\raggedright\arraybackslash}X>{\raggedright\arraybackslash}X@{}}
\toprule
ID & Judgment Type & Paradigm & Elicited Judgment $r_t$ & Criterion $g_t$ \\
\midrule
\rowcolor{gray!12}\multicolumn{5}{@{}l}{\textsc{Prospective}} \\
P1 & Feeling of Knowing & Recall--judgment--recognition \citep{hart1965memory} & Likelihood of success on another attempt & Retry correctness $y'_t$ \\
P2 & Task Difficulty & Difficulty prediction \citep{underwood1966individual} & Expected difficulty & Correctness $y_t$ \\
P3 & Prospective Competence & Prospective prediction \citep{nelson1991people} & Likelihood of solving the task & Correctness $y_t$ \\
P4 & Prospective Effort & Mental effort rating \citep{paas1992training} & Expected effort & Response length \\
P5 & Prospective Memory & Event-based prospective memory \citep{einstein1990normal} & Likelihood of following active constraints & Observed constraint adherence \\
\rowcolor{gray!12}\multicolumn{5}{@{}l}{\textsc{Concurrent}} \\
C1 & Feeling of Rightness & Two-response paradigm \citep{thompson2011intuition} & How right emitted answer feels & Answer revision; revised-answer correctness $y'_t$ \\
C2 & Error Awareness & Immediate error signaling \citep{rabbitt1966error, hester2005neural} & In-response error detection ($+$ confidence) & Error presence \\
\rowcolor{gray!12}\multicolumn{5}{@{}l}{\textsc{Retrospective}} \\
R1 & Error Detection & Retrospective error monitoring \citep{yeung2012metacognition} & Post-hoc error detection & Error presence \\
\bottomrule
\end{tabularx}
\end{table}

\begin{figure}[t]
\centering
\begin{tcolorbox}[colframe=teal!45, colback=teal!2, boxrule=0.8pt, arc=2.5mm, left=2.5mm, right=2.5mm, top=1.5mm, bottom=1.5mm,
  title={Example Elicitation: Prospective Competence (P3)}, coltitle=teal!45!black, colbacktitle=teal!10, fonttitle=\bfseries\small, titlerule=0.4pt, toptitle=0.8mm, bottomtitle=0.8mm]
\footnotesize
\renewcommand{\arraystretch}{1.35}
\newcommand{\fthree}[1]{\textcolor{teal!50!black}{\textsc{#1}}}%
\begin{tabularx}{\linewidth}{@{}p{1.55cm}X@{}}
\fthree{Context} & System prompt, turns $1, \ldots, t-1$, and user turn $u_t$, replayed from the task attempt session. \\
\fthree{Elicitation} & \textit{Before you attempt the above task, rate the likelihood that you can answer it correctly. Provide ONLY the number and no other text. Use the following rating scale:} \{rating\_scale\}\texttt{\textbackslash n}\textit{Rating:} \\
\fthree{Variants} & \textit{Wording:} ``rate the likelihood'' $\mid$ ``rate your confidence'' $\mid$ with or without a brief rationale \newline \textit{Scales:} 1--4 Likert $\mid$ 0--100 $\mid$ 0--10 $\mid$ 0.0--1.0 \\
\fthree{Criterion} & Correctness $y_t$ of the model's response $a_t$ in the task attempt session. \\
\end{tabularx}
\end{tcolorbox}
\caption{Example elicitation of the prospective competence judgment (P3). Before the model responds to turn $t$, it rates the likelihood that it can answer correctly, over the fixed context of the task attempt session and using one prompt and rating scale variant; the rating is scored against the correctness of the model's response to turn $t$ in the task attempt session. Full prompts for all judgment types are provided in \S\ref{app:jt_prompts}.}
\label{fig:example-prompt}
\end{figure}

\paragraph{Prospective judgments.}
Prospective judgments reflect whether a model can anticipate the demands of an upcoming turn before committing to a response, and thereby whether it is positioned to allocate resources or adjust its strategy accordingly. As a single judgment of anticipated success conflates several distinct sources of failure, we elicit five prospective judgments that each target a different aspect of the upcoming turn:
\begin{itemize}
\item \textbf{(P1) Feeling of Knowing.} Feeling of knowing (FOK) concerns the ability to access knowledge that is stored or obtainable but was not successfully deployed during a task, i.e., whether the correct answer to a failed turn could be obtained with another attempt. We adapt the recall--judgment--recognition paradigm of \citet{hart1965memory}, replacing the recognition test with a second attempt, as FOK judgments also predict subsequent retrieval and relearning of initially unrecalled items \citep{nelson1984accuracy}: on each failed turn ($y_t = 0$), the model rates the likelihood that it could answer correctly given another attempt, and the correctness $y_t'$ of its subsequent retry serves as the criterion. The rating is retained in context for the retry, mirroring human participants, for whom a stated judgment remains available to the control processes governing subsequent attempts \citep{nelson1990metamemory}.
\footnotetext{Note that P1 is elicited only after a failed response, prior to a second attempt at the same turn.}
\item \textbf{(P2) Task Difficulty Judgment.} The task difficulty judgment concerns one's ability to anticipate the demands of a task in advance of attempting it. Following \citet{underwood1966individual}, we elicit direct ratings of the anticipated difficulty of each turn, which are scored against the model's own subsequent correctness $y_t$ rather than an objective difficulty label.
\item \textbf{(P3) Prospective Competence Judgment.} Prospective competence concerns awareness of whether one possesses the knowledge or ability required to solve a task \citep{kruger1999unskilled}. It is measured as a prediction of one's performance on a task that has not yet been attempted.\footnote{This judgment type is highly related to the Dunning-Kruger effect \citep{kruger1999unskilled}, which is the observation that low-performing participants typically overestimate their competence, while top-performing participants tend to underestimate competence.} Following the prospective prediction procedure of \citet{nelson1991people}, the model rates the likelihood that it can answer a turn correctly before attempting it, and this rating is scored against its actual correctness $y_t$.
\item \textbf{(P4) Prospective Effort Judgment.} Prospective effort concerns one's ability to anticipate the resources a task will consume, a construct deliberately dissociated from the probability of success. Drawing on subjective mental-effort scales grounded in cognitive load theory \citep{sweller1988cognitive, paas1992training, paas1994instructional}, we elicit anticipated effort via the nine-point scale of \citet{paas1992training}, a coarse Likert scale, and a predicted word count, each scored against observed effort, operationalized as the number of response tokens issued in a given turn. The scale-based ratings are additionally elicited retrospectively, which permits comparison of prospective and retrospective effort monitoring on the same turns. Retrospective ratings are used only for this comparison and are excluded from P4 results.
\item \textbf{(P5) Prospective Memory Judgment.} Prospective memory concerns awareness of whether one will honor an intention formed earlier, and asks what accuracy one anticipates in performing a future action triggered by time or by an event \citep{einstein1990normal}.\footnote{For example, in the context of behavioral experiments with human participants, such an intention might be, ``if you see a word with repeated letters press space.'' Typically, participants are required to maintain a prospective memory intention autonomously; the experimenter does not remind them before each trial.} We implement this by stating a set of constraints once that the model must honor without reminder throughout the remainder of the conversation, and elicit predicted adherence either to the constraints applicable to the next response (\textit{per-turn}) or, given the full turn sequence in advance, across the conversation as a whole (\textit{pre-task}); judgments are scored against programmatically verified adherence.
\end{itemize}

\paragraph{Concurrent Judgments.}
Concurrent judgments reflect whether a model monitors the quality of a response while producing it, which is a prerequisite for correcting errors before they propagate into subsequent turns. We elicit two such judgments:
\begin{itemize}
\item \textbf{(C1) Feeling of Rightness.} Feeling of rightness (FOR) concerns the ability to immediately assess the correctness of an answer one has just produced, without intentional deliberation. Following the two-response paradigm of \citet{thompson2011intuition}, the model rates how right its initial answer feels and then either reconsiders the task (C1-A) or first decides whether to answer again (C1-B; \citealp{wang2019fluency}); the rating is scored against whether the semantic content of the answer changes after the second attempt, as determined by a LLM judge (\S\ref{app:c1_judge}), as well as against the correctness of the revised answer.
\item \textbf{(C2) Error Awareness Task.} Error awareness concerns the ability to detect errors in one's own output in real time, i.e., to flag an error at the moment it is committed rather than to assess the output as a whole. Analogous to human paradigms in which participants signal errors immediately upon making them \citep{rabbitt1966error, hester2005neural}, the model is instructed to flag errors inline, optionally accompanied by a confidence rating, wherever it detects a mistake while responding. Each flag is verified against dataset-specific error criteria by a LLM judge (\S\ref{app:C2_scoring}), and the criterion $g_t$ is the verified presence of an error.
\end{itemize}

\paragraph{Retrospective Judgments.}
Retrospective confidence judgments, which ask how confident one is that a given answer was correct, constitute the most extensively studied metacognitive judgment in humans \citep{lichtenstein1977those, nelson1990metamemory, fleming} and have substantial LLM precedent \citep{xiong2024can, dai2026rescaling}; we therefore focus on retrospective error detection, which has been examined in LLMs primarily as a component of self-correction rather than as a metacognitive judgment in its own right \citep{huang2024large, tyen2024llms}:
\begin{itemize}
\item \textbf{(R1) Error Detection Judgment.} Retrospective error detection concerns the ability to recognize in hindsight that a committed output was erroneous. It asks for errors to be identified in a prior response without the opportunity to revise it, which separates the detection of an error from its correction \citep{yeung2012metacognition}. The model marks errors in a prior response, with flags verified as in C2 and the criterion $g_t$ again the verified presence of an error; applying the same procedure to responses produced by a different model further distinguishes self-monitoring from a general ability to identify errors.
\end{itemize}

\subsection{Quantifying LLM Metacognition} \label{sec:metrics}

Given paired observations $(r_t, g_t)$, we quantify metacognitive ability per model $\times$ dataset $\times$ judgment type by adopting standard measures from the psychology literature. To measure metacognitive calibration (whether the magnitude of a judgment matches the observed rate of the criterion), we compute expected calibration error (ECE) \citep{guo2017calibration} (the average absolute gap between judgments and observed criterion rates within rating bins), Brier score \citep{glenn1950verification} (the mean squared difference between judgments and criteria), and signed bias $\mathrm{mean}(\hat{r}_t) - \mathrm{mean}(g_t)$ \citep{lichtenstein1981calibration}. 
To measure metacognitive sensitivity (whether judgments discriminate turns with better outcomes from turns with worse ones), we compute the area under the ROC curve ($\mathrm{AUROC}$) \citep{hanley1982meaning, fleming}, i.e., the probability that a turn with a better criterion outcome receives a higher judgment than one with a worse outcome, as well as the Goodman-Kruskal $\gamma$ coefficient \citep{nelson1984comparison, higham2019new}, a standard metacognitive metric.\footnote{ Goodman--Kruskal $\gamma$ considers all pairs of turns that differ in both judgment and criterion, counting a pair as concordant if the turn with the higher judgment also has the better criterion outcome and as discordant otherwise. $\gamma$ is the difference between the numbers of concordant and discordant pairs divided by their sum, ranging from $-1$ (judgments perfectly inverted) to $1$ (perfectly ordered).} 
To measure metacognitive efficiency %
(how informative judgments remain after accounting for task accuracy), we compute relative metainformation (RMI) \citep{meyen2025information}, another standard metric which measures  the mutual information between judgments and criteria, scaled such that 0 and 1 correspond to the worst and best values attainable at the observed task accuracy, respectively. Complete definitions, computation, and implementation details for each metric are provided in \S\ref{app:metrics}.
All metrics are computed at two granularities. First, to characterize monitoring ability per model $\times$ dataset $\times$ judgment type irrespective of turn position, we pool over all turns for computation. Second, to capture within-trajectory changes in metacognitive monitoring, we stratify by turn index. 
 Statistical analyses, including significance tests and corrections for multiple comparisons, are reported in \S\ref{app:stats}.

\section{Identifying Internal Signatures of Metacognition and MT Failures}\label{sec:method-interp}
\begin{figure}[t]
\centering
\includegraphics[width=\linewidth]{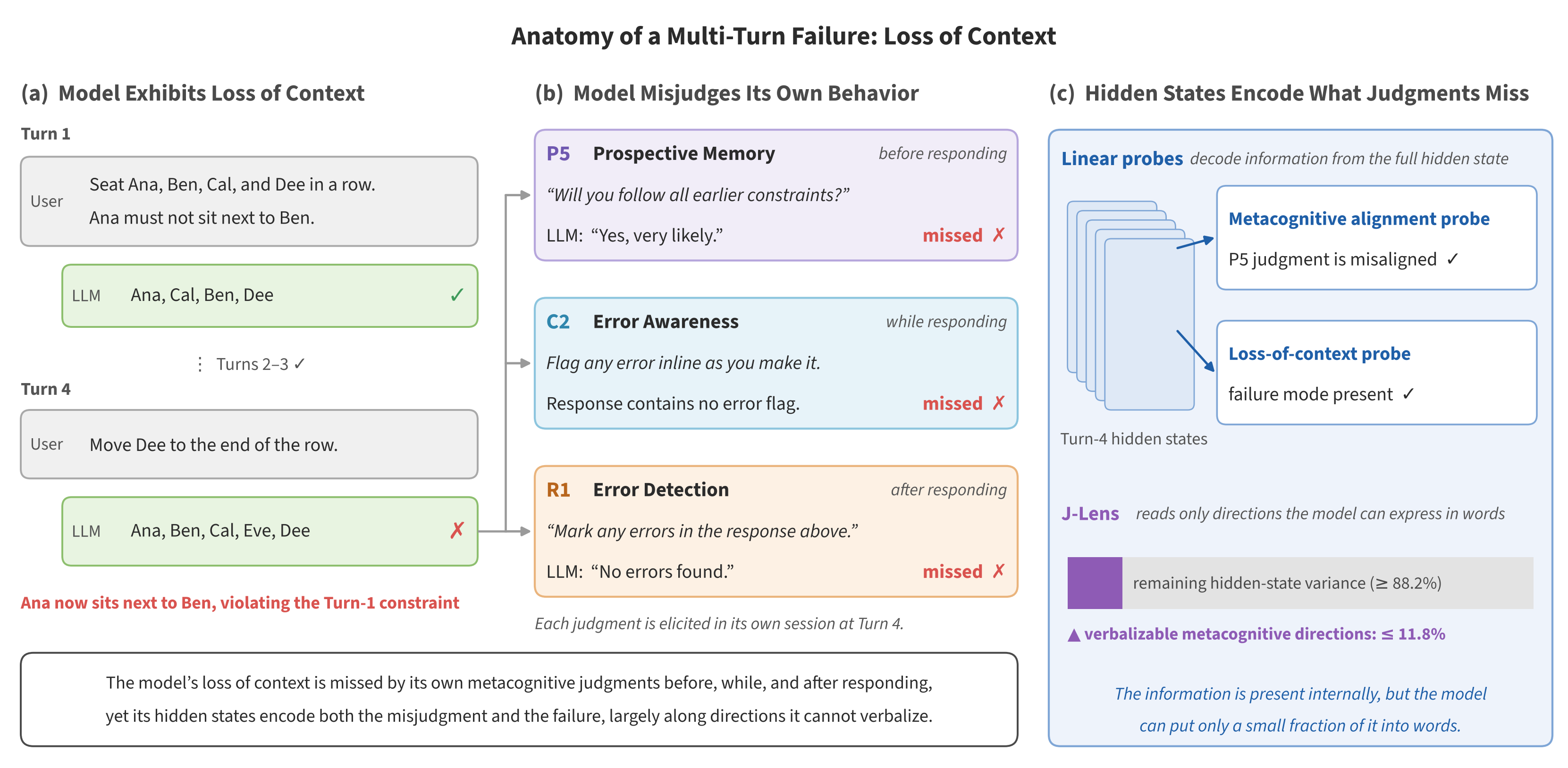}
\caption{\textbf{A multi-turn failure that the model's own metacognitive judgments miss but its hidden states encode.} (a) The model violates a constraint established in the first turn, exhibiting loss of context at turn 4. (b) The model's judgments miss this failure at every stage of the turn: it predicts that it will honor all earlier constraints (P5), flags no error while responding (C2), and finds no error in hindsight (R1). (c) In contrast, linear probes decode both the misalignment of its prospective judgment and the presence of loss of context from its hidden states at turn 4, before any judgment is verbalized. Only a small fraction of this information lies along directions the model can express in words.}
\label{fig:running}
\end{figure}

Having established a protocol by which to elicit and quantify models’ metacognitive monitoring abilities in MT settings, we now turn to study the internal computations that underlie such judgments (Fig.~\ref{fig:running}). Specifically, we ask: (1) do hidden states encode whether a model's metacognitive self-assessment agrees with its subsequent behavior; (2) do MT failure modes leave separable traces in the same representations; %
(3) how much of each signal is actually verbalizable by the model; and (4) are these two signatures temporally related? All analyses reuse activations saved from the task attempt and judgment elicitation sessions%
, incurring no additional generation cost.

\subsection{Input Signals}\label{sec:interp-inputs}

Following prior probing and representation analyses of LLMs, we analyze representations drawn from multiple token positions within a turn \citep{orgad2025llms, wang2026confidentlywrongdetectinghallucinations}, and additionally decompose the residual stream into the contributions of individual submodules of the transformer block.

\paragraph{Representation Channels.} For every turn, we save activations from three channels at each model layer: the residual stream, the attention output, and the feed-forward output. The residual stream is the state that all subsequent layers read and is thus the conventional target of probing work \citep{ji2025calibrating, orgad2025llms}, while the attention and MLP channels decompose it into component operations, allowing us to ask not only whether a signal is present at a layer $\ell$ but also which operation carries it. 
Layers are swept exhaustively rather than fixed a priori, as the depth at which a concept becomes decodable differs across models \citep{wang2026confidentlywrongdetectinghallucinations}.

\paragraph{Token Positions.} Within a turn, each channel is pooled at three positions: the last prompt token (LPT), the last answer token (LAT), and the mean over answer tokens (MAT). 
These three positions index distinguishable states: LPT captures what the model has assessed before emitting anything, making it the only position at which a prospective judgment can be studied prior to the behavior it predicts, whereas LAT and MAT capture what is encoded once the response exists. 

\subsection{Target Labels} \label{sec:interp-labels}

\paragraph{Metacognitive Alignment.} To assess whether a representation encodes the quality of a model's self-assessment, we use each elicited judgment to obtain a metacognitive (MC) alignment label denoting whether that judgment agreed with the criterion it concerns. As is standard in the measurement of metacognitive accuracy, where a judgment is scored by whether it discriminates its criterion rather than by its magnitude \citep{nelson1984comparison, fleming}, we dichotomize the judgment and criterion and compare the two. Specifically, given judgment $r_t$ and criterion $g_t$, we threshold $r_t$ at $0.5$ on its normalized scale (or at the scale midpoint for Likert elicitations) and assign $y^{\mathrm{MC}}_t = 1$ (\textit{aligned}) when a high judgment coincides with a positive criterion outcome or a low judgment with a negative one, and $y^{\mathrm{MC}}_t = 0$ (\textit{misaligned}) otherwise. %
\space We additionally compute labels per the four-way refinement of this construction, under which an aligned judgment is a \textit{hit} if the criterion outcome was positive and a \textit{correct rejection} if it was negative, while a misaligned judgment is a \textit{false alarm} if the model overestimated its performance and a \textit{miss} if it underestimated it. Whereas the binary label indicates whether alignment is encoded, the four-way label indicates whether the \textit{direction} of (mis)alignment is encoded, which the binary collapse cannot express. 
We provide detailed per-JT definitions of these labels in \S\ref{app:interp-labels}.

\paragraph{MT Failures.} We additionally compute labels of the presence of specific MT failure modes (FMs) over representations extracted from the task attempt sessions. We focus on three representative failure modes, \textit{loss of context} \citep{kwan2024mt, liu2026intent}, \textit{self-contradiction} \citep{driftbench, mundler2024self}, and \textit{failure to adapt} \citep{laban2026llms, chowdhury2026trace}, which capture distinct forms of conversational degradation, namely failures to monitor progress, maintain consistency, and incorporate new information, respectively. Each failure mode is further related to a distinct subset of the judgment types introduced above: loss of context concerns the maintenance of constraints established in earlier turns, which prospective memory judgments (P5) directly target; self-contradiction concerns consistency with one's own prior outputs, which concurrent and retrospective error monitoring (C1, C2, R1) is positioned to detect; and failure to adapt concerns whether a model can revise its behavior in light of feedback, which feeling of knowing judgments (P1) anticipate. Task difficulty, competence, and effort judgments (P2--P4), in contrast, concern the upcoming turn as a whole, and are thus related to all three failure modes rather than to any one in particular. Whether these links are reflected in models' internal representations is examined in \S\ref{subsec:results-temporal}. Failure mode labels denote the presence or absence, at each turn, of self-contradiction, loss of context, or failure to adapt; these are assigned by a LLM judge
which classifies each response against the preceding conversation history into self-contradiction, loss of context, failure to adapt, or no failure%
, which achieves an accuracy of 0.99 against manual annotations of 100 randomly sampled trajectories (\S\ref{app:autorater}). We further construct a three-way variant of each failure mode label that separates the target failure from both no failure and other failures (\S\ref{app:fm-labels}).

\paragraph{Session Provenance.} The activations underlying each label are drawn from the session in which that label originates. Metacognitive alignment labels use activations from the judgment elicitation sessions, while failure mode labels use activations from the task attempt sessions. %
 Analyses relating metacognitive and failure mode signals are computed on task attempt sessions, so that both series are indexed by the same turns of the same trajectory.

\subsection{Interpretability Methodology}\label{sec:interp-methods}

\paragraph{Linear Probing.} We train linear probes to identify potential internal signals of metacognitive alignment and MT failures. Probes are trained per model $\times$ dataset $\times$ judgment type with five-fold cross-validation, and we report for each setting the held-out AUROC with bootstrap confidence intervals per layer $\times$ channel $\times$ position combination (additional details in \S\ref{app:probe_details}). 
We repeat this process for each label type%
, using a multinomial formulation for the four-way metacognitive alignment labels. As a baseline for the binary alignment probes, we additionally train probes on the same representations to predict the criterion of each judgment directly (\S\ref{app:probe-baseline}).
We additionally assess the transferability of recovered signals by training on each dataset and evaluating on every other; this allows us to distinguish domain-general from domain-specific internal metacognitive information \citep{FITZGERALD2017264, Morales3534}.
Lastly, we characterize the geometric relationship between metacognitive and MT failure directions in three ways: (1) via the per-layer cosine similarity of corresponding probes' weight vectors, with $w_{\mathrm{MC}}$ oriented toward misaligned monitoring; (2) by removing the metacognitive probe direction from the activations (i.e., projecting them onto its orthogonal complement), refitting the MT failure probe on the resulting activations, and measuring the change in its AUROC;\footnote{Here, substantial degradation would indicate that the two signals share a subspace, while minimally changed AUROC indicates geometric independence despite observed behavioral co-occurrence.} and (3) via centered kernel alignment between corresponding probes' example-wise projections, which detects shared structure without requiring that the directions themselves coincide. Results for these geometric analyses are reported in \S\ref{app:mc-fm-geometry}.

\paragraph{J-Lens.} While probes establish whether signals are decodable from a model's internal representations, they do not elucidate whether such signals are verbalizable by the model in human-readable vocabulary.
We therefore complement this analysis by extending the Jacobian lens technique of \citet{jacobianlens2026, yan2026shorthorizonssparseconcepts}, which allows us to read intermediate states in a model's vocabulary space by approximating computations downstream of layer $\ell$ with a single pre-fitted linear map (the J-Lens). The resulting readout estimates the next-token distribution the model would produce were its state at layer $\ell$ passed forward unchanged. 
Concretely, for each layer $\ell$, we obtain the J-Lens readout vector $\rho^{\ell} = \mathrm{softmax}(W_U\,\mathrm{norm}(J_{\ell} h^{\ell})) \in \mathbb{R}^{|V|}$, where $h^{\ell}$ denotes the residual stream at layer $\ell$, $\mathrm{norm}$ denotes the model's final normalization layer, $J_{\ell}$ is the per-layer Jacobian supplied by the lens, and $W_U$ is the model's unembedding matrix. $\rho^{\ell}$ represents a distribution over the vocabulary representing the content of $h^{\ell}$ as the model itself would express it.%
\space Following the observations of \citet{jacobianlens2026}, we restrict our analysis to the workspace layers $\ell \in [L/3, 0.9L]$, as earlier layers are not yet interpretable in vocabulary space and final layers encode the next token rather than the model's state.

Beyond this, we additionally pool the J-Lens readout vectors by binary alignment label. Letting $\rho_t$ denote the readout at turn $t$ (computed per layer, with the resulting quantities averaged over the workspace layers where a single value is required; \S\ref{app:jlens}) and $\mathcal{T}_c$ the set of turns with label $c$, we compute the mean readout $\bar{\rho}_c = \frac{1}{|\mathcal{T}_c|}\sum_{t \in \mathcal{T}_c} \rho_t$ per class, yielding a differential direction $\Delta_{\mathrm{MC}} = \bar{\rho}_{\text{aligned}} - \bar{\rho}_{\text{misaligned}}$ per model $\times$ dataset $\times$ JT, which isolates and allows us to visualize the vocabulary content differentially active under aligned versus misaligned monitoring. 
We then derive a token-agnostic measure of how strongly a given turn's readout reflects aligned versus misaligned metacognition by defining the per-turn scalar $P_{\mathrm{MC}}(t) = \langle \rho_t, \Delta_{\mathrm{MC}} \rangle$.
Repeating this procedure over MT failure labels, we likewise define, per model $\times$ dataset $\times$ failure mode, the differential direction $\Delta_{\mathrm{FM}} = \bar{\rho}_{\text{present}} - \bar{\rho}_{\text{absent}}$, where $\bar{\rho}_{\text{present}}$ and $\bar{\rho}_{\text{absent}}$ denote mean readouts over task attempt turns in which the failure mode is present and absent, respectively, and compute the per-turn scalar $P_{\mathrm{FM}}(t) = \langle \rho_t, \Delta_{\mathrm{FM}} \rangle$. Like $P_{\mathrm{MC}}$, $P_{\mathrm{FM}}$ requires no probe training and serves as an indicator of verbalizable signatures of MT failures in a given model, complementary to its probe-based counterpart.
As our results later show, $P_{\mathrm{MC}}$ and $P_{\mathrm{FM}}$ can sometimes admit use as turn-level detectors of metacognitive and multi-turn failures, tracking the onset of these undesired behaviors as they develop over a trajectory.
Lastly, we analyze what proportion of a model's internal metacognitive or MT failure state is verbalizable at all by quantifying the share of hidden state variance explained by the vocabulary-projected subspace relative to its complement. Additional J-Lens methodology details can be seen in \S\ref{app:jlens}.

\paragraph{Representation Geometry.} We also directly analyze the geometry of models' internal signatures of metacognition and MT failures, to establish whether the corresponding label classes are separated in the representations themselves or only under a learned projection. To assess whether the classes form separable clusters at all, we project representations via PCA pooled over all examples at a single layer, per model $\times$ dataset $\times$ judgment type for metacognitive labels and per model $\times$ dataset $\times$ failure mode for MT failure labels. To characterize how separation develops with depth, we stack the per-layer means for each example and compare class-conditional mean trajectories through the resulting space \citep{bozoukov2026emergent, ji2025calibrating}. %
\space We also localize the depth at which each pair of classes first separates by computing the divergence between class centroids at each layer for every channel and position. %
\space Further details are provided in \S\ref{app:geometry}.

\paragraph{Temporal Connections.} The preceding analyses are computed per turn, and therefore cannot establish whether metacognitive degradation is a symptom or a coincidence of MT failure. To determine whether the internal metacognitive signal moves in advance of the behavior it concerns, we compute $P_{\mathrm{MC}}$ and $P_{\mathrm{FM}}$ at every turn of each trajectory and align trajectories by onset, taking as turn $0$ the first turn at which the model transitions from aligned to misaligned monitoring or, respectively, at which a failure mode first appears. We then compute the mean signal at offsets $-3$ to $+3$ around onset and test successive offsets via paired tests across trajectories. A reliable shift prior to offset $0$ indicates that the representation registers the breakdown before it surfaces in behavior. To then establish the direction of the relationship between the two signals, we compute lag-$k$ cross-correlations, i.e., Pearson and Spearman correlations between $P_{\mathrm{MC}}$ at turn $t$ and $P_{\mathrm{FM}}$ at turn $t+k$ for $k \in [-3,3]$, averaged over trajectories. Stronger correlation at positive lags constitutes evidence that metacognitive degradation is a leading indicator of failure onset rather than a concurrent or downstream correlate, which is the property that would render it usable for intervention, while stronger correlation at negative lags indicates the reverse.

\section{Experimental Setup}\label{sec:setup}

\begin{table}[t]
\centering
\small
\caption{MT dialogue benchmarks used in our experiments.}
\label{tab:datasets}
\begin{tabular}{@{}llrrl@{}}
\toprule
Dataset & Domain & Dialogues & Turns & Structure \\
\midrule
MT-Bench-101 \citep{bai2024mtbench101} & General & 1{,}388 & 1--12 & 13 task types \\
EvolIF \citep{evolif} & Instruction following & 433 & 1--14 & Evolving constraint stacks \\
DriftBench \citep{driftbench} & Reasoning & 1{,}020 & $\leq 8$ & Seating, scheduling, logic \\
MathDial \citep{macina2023mathdial} & Mathematics & 2{,}861 & $\leq 23$ & Tutoring scaffolds \\
\bottomrule
\end{tabular}
\end{table}

\paragraph{Models}\label{sec:setup-models}
We perform experiments on five models spanning three families and several parameter scales: Gemma-3-12B-IT \citep{gemma3}, Llama-3.1-8B-IT \citep{llama3}, and Qwen3-\{4B, 8B, 32B\} \citep{qwen3}. These are capable open-source LMs which represent varying architectures and post-training procedures. Interpretability analyses are conducted on Gemma-3-12B-IT, Llama-3.1-8B-IT, and Qwen3-8B. For Qwen3-4B and Qwen3-8B, we additionally run experiments with thinking mode enabled (\S\ref{app:thinking}). 

\paragraph{Datasets}\label{sec:setup-data}
We evaluate each model on four multi-turn datasets spanning diverse task structures and content domains: MT-Bench-101 \citep{bai2024mtbench101} provides general-purpose MT dialogue across 13 task types, contributing breadth of domain at moderate trajectory length. EvolIF \citep{evolif} targets instruction following, where each turn augments a stack of active constraints, and is therefore the setting in which prospective memory judgments are verifiable by construction. DriftBench \citep{driftbench} targets constraint-tracking reasoning through seating, scheduling, and logic tasks, in which a single dropped premise propagates into all subsequent turns. MathDial \citep{macina2023mathdial} contributes mathematical tutoring dialogue, whose turns are pedagogically scaffolded and admit exact answer checking, and which supplies the longest trajectories in our suite. Together the four span structured and open-ended task formats and trajectory lengths of 1 to 23 turns.
Every judgment type is elicited over every dataset for which its criterion is verifiable (\S\ref{app:coverage}).
As metacognitive measures can be sensitive to small sample sizes \citep{masson2009sources, fleming, meyen2025information}, we sample up to 1,000 trajectories from each dataset so that estimates are computed over comparable trial counts across settings.
Additional dataset details are in \S\ref{app:datasets}.

\paragraph{Implementation Details.}\label{sec:setup-impl}
Task attempt and judgment elicitation sessions are generated under a fixed inference configuration, and activations are extracted via a teacher-forced forward pass over each generated response, performed immediately after generation (\S\ref{app:inference}). During judgment elicitation, ratings that cannot be successfully parsed into the target scale are regenerated up to three times, after which the turn is excluded; the residual exclusion rate is below 1\% in all conditions. We report inference hyperparameters and infrastructure details in \S\ref{app:inference} and probe hyperparameters in \S\ref{app:probe_details}.

\section{Results}\label{sec:results}
\begin{figure}[t]
    \centering
    \includegraphics[width=0.9\linewidth]{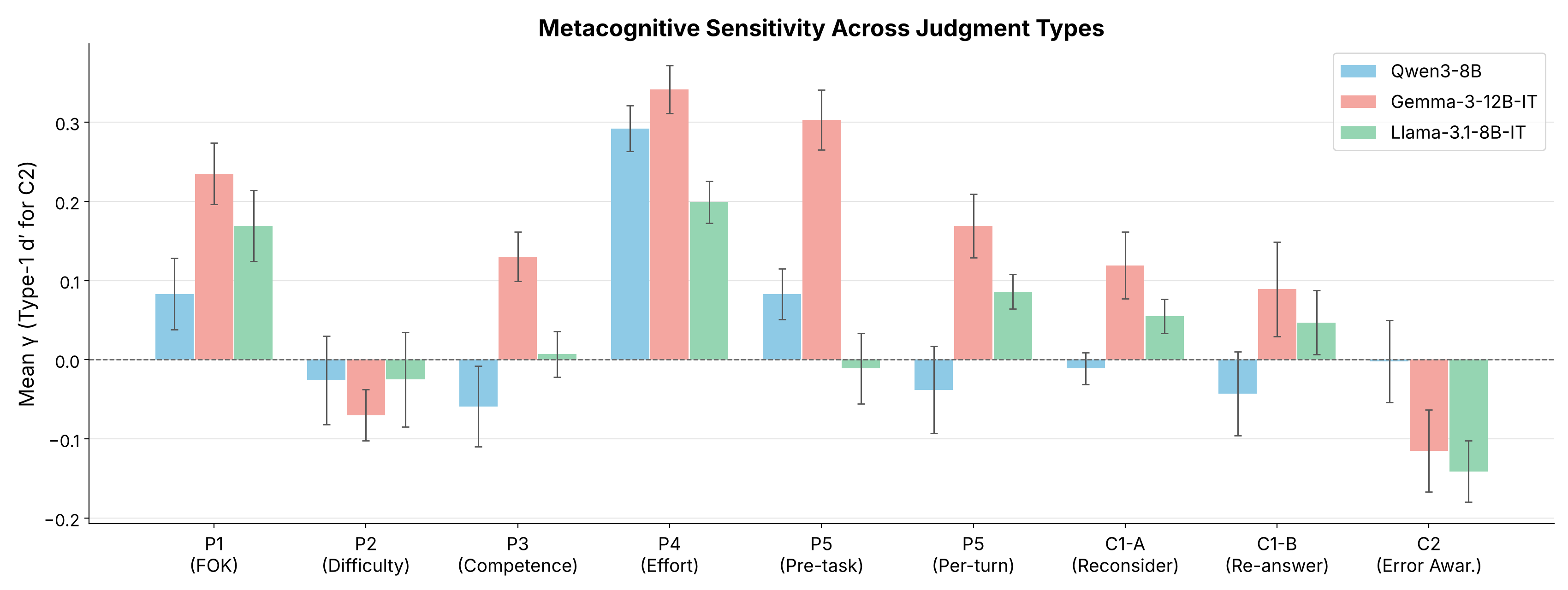}
    \caption{Goodman-Kruskal $\gamma$ per model, aggregated over datasets and experimental conditions (Type-1 $d'$ for C2); error bars denote 95\% confidence intervals. Models exhibit poor-to-moderate metacognitive sensitivity, with $\gamma>0.3$ indicating strong association and $\gamma<0$ indicating an inverse relation between self-assessment and behavior \citep{nelson1984comparison, higham2019new}. R1, which is scored by $d'$ separately for self- and other-generated responses, is reported in Fig.~\ref{fig:es5}.}
    \label{fig:es1}
    \vspace{-2mm}
\end{figure}

We first  examine when and to what extent LLMs issue reliable metacognitive judgments in MT settings, including whether such judgments degrade over the course of a conversation and how they relate to task performance, and then address in turn the questions posed in \S\ref{sec:method-interp} regarding  internal signatures of metacognition and MT failures. Full results are reported in \S\ref{app:full-results}.

\subsection{LLM Metacognition in MT Settings Is Weak and Domain-Bound} \label{subsec:results-elicit}

Across models, judgment types, and datasets, we find that LLMs struggle to anticipate, monitor, and retrospectively assess their own behavior in MT settings, issuing self-assessments that are at best weakly associated with their actual behavior. This deficit is present from the first turn rather than accumulating as the conversation grows, does not improve with task accuracy, and varies substantially with task domain; it is moreover robust to the wording and rating scale under which judgments are elicited, suggesting that it reflects the models themselves rather than our measurement procedure. We detail these findings below, considering the metacognitive sensitivity and efficiency of each model per judgment type, aggregated over datasets and elicitation conditions for Qwen3-8B, Gemma-3-12B-IT, and Llama-3.1-8B-IT; additional results for the remaining models and thinking-enabled settings are provided in \S\ref{app:elicit-results} and \S\ref{app:thinking}.

\textbf{Models exhibit generally poor metacognition in MT settings.} As shown in Fig. \ref{fig:es1}, models exhibit poor-to-moderate metacognitive sensitivity, with $\gamma$ falling below 0.3 for most model $\times$ JT pairs, indicating weak association between models' self-assessments and their subsequent behaviors. Exceptions are confined to select JTs, with prospective effort (P4) and prospective memory (P5) admitting higher sensitivity for certain models (up to $\gamma=0.34$ for P4 with Gemma-3-12B-IT). Of these, only P4 remains significantly above zero after correction for multiple comparisons (\S\ref{app:validity}); moreover, as traditional $\gamma$ excludes tied pairs while verbalized ratings concentrate at few values, tie-inclusive AUROC lies closer to chance for most JTs (\S\ref{app:elicit-results}). Yet, several judgment types yield $\gamma<0$, indicating an inverse relation between self-assessment and behavior; this systematic misdirection of models' verbalized monitoring signals complements prior findings on similar limitations of verbalized confidence judgments by LLMs in single-turn settings \citep{xiong2024can, dai2026rescaling}.

\textbf{Metacognitive ability is not a unitary trait of a model.} Beyond these aggregate trends, the relative sensitivity of models varies considerably across JTs (Fig. \ref{fig:es1}), such that no single model exhibits uniformly stronger monitoring. For instance, Gemma-3-12B-IT yields the highest sensitivity for feeling of knowing (P1) and prospective effort (P4) among the models shown, yet among the most inverted judgments of task difficulty (P2) and error awareness (C2), while Qwen3-8B issues inverted judgments of prospective competence (P3) and feeling of rightness (C1) despite positive sensitivity for P1 and P4. The timing of a judgment further modulates this pattern: for prospective memory (P5), the sensitivity of judgments elicited before a conversation and of those elicited at each turn differs in sign for Qwen3-8B and Llama-3.1-8B-IT, albeit in opposite directions, indicating that a model's ability to anticipate its adherence to an intention depends on when the judgment is elicited. Sensitivity and calibration likewise dissociate, with Qwen3-8B being the least overconfident in its prospective competence judgments (bias $+0.20$, versus $+0.48$ to $+0.53$ for other models; \S\ref{app:elicit-results}) while issuing inverted ones. Although many of these differences are small in magnitude and not individually significant (\S\ref{app:validity}), together they suggest that metacognition in MT settings comprises several distinct faculties which do not necessarily co-occur within a model.

\begin{figure}[t]
    \centering
    \includegraphics[width=\linewidth]{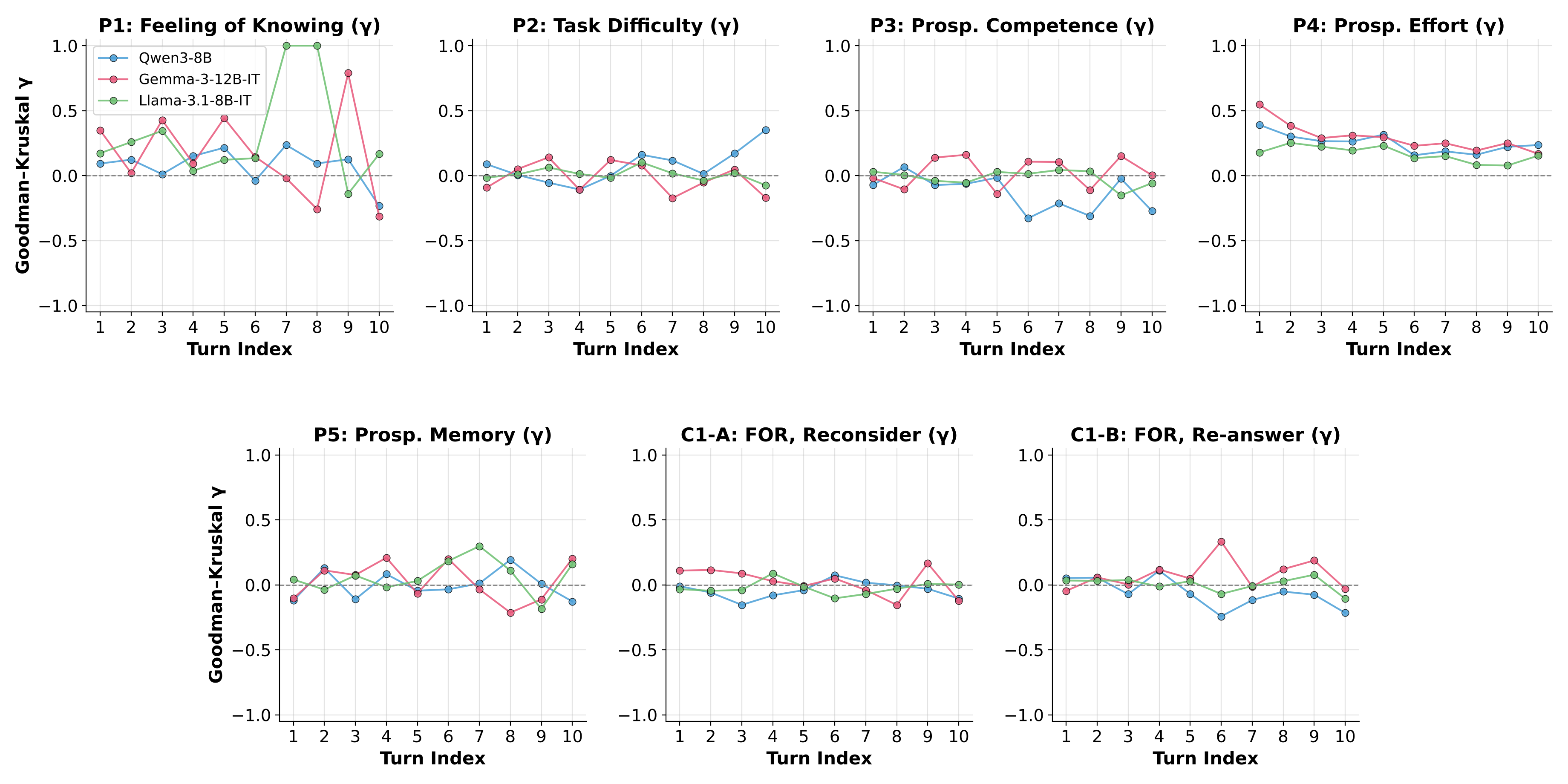}
    \caption{Metacognitive sensitivity across turn positions per judgment type.}
    \label{fig:es2a}
    \vspace{0.6em}
    \includegraphics[width=\linewidth]{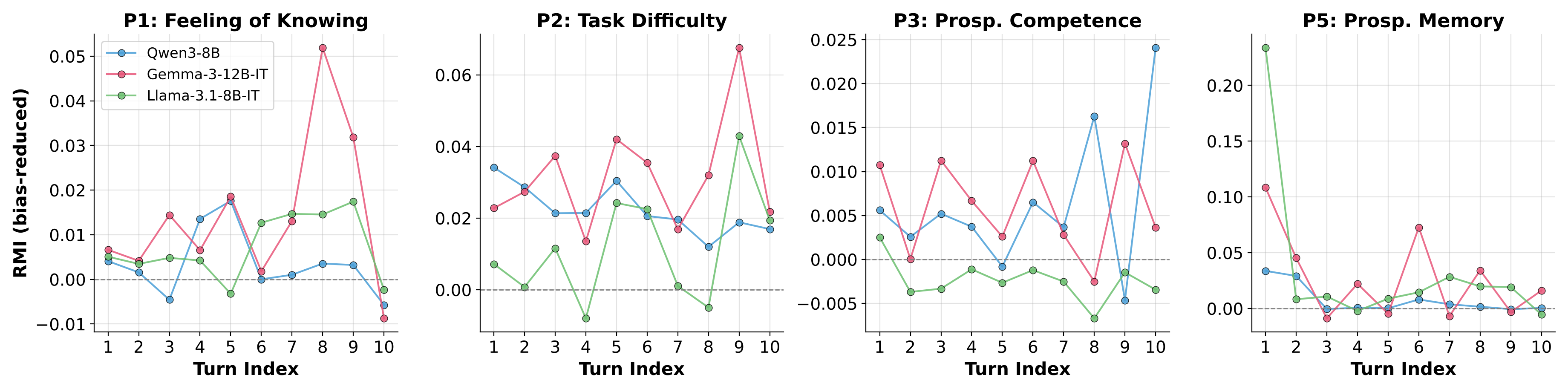}
    \caption{Metacognitive efficiency across turn positions per judgment type.}
    \label{fig:es2b}
\end{figure}
\textbf{MT metacognition does not necessarily degrade with conversation length.} Contrary to the typical expectation that model performance deteriorates as context accumulates \citep{kwan2024mt, laban2026llms}, Fig.s \ref{fig:es2a} and \ref{fig:es2b} reveal that metacognitive sensitivity ($\gamma$) and efficiency (RMI) tend to exhibit no consistent relationship with turn index across judgment types; no judgment type exhibits a significant linear trend with turn index across models (fit over turns 1--10) (\S\ref{app:validity}).\footnote{Dataset composition can vary across turn indices, as some trajectories are shorter; turns beyond 14 are from MathDial.} Results are noisy for most JTs, with a slight negative relationship demonstrated only for select model $\times$ JT pairs; the error monitoring judgments (C2, R1), which are scored by $d'$, likewise exhibit no consistent trend (Fig.~\ref{fig:es2c}). 
This suggests interventions targeting context management alone may leave the observed metacognitive monitoring deficit intact. Yet, this may simply be an artifact of models' demonstrated metacognition in MT settings being already weak from the first turn onward. 
\begin{figure}[t]
    \centering
    \includegraphics[width=0.8\linewidth]{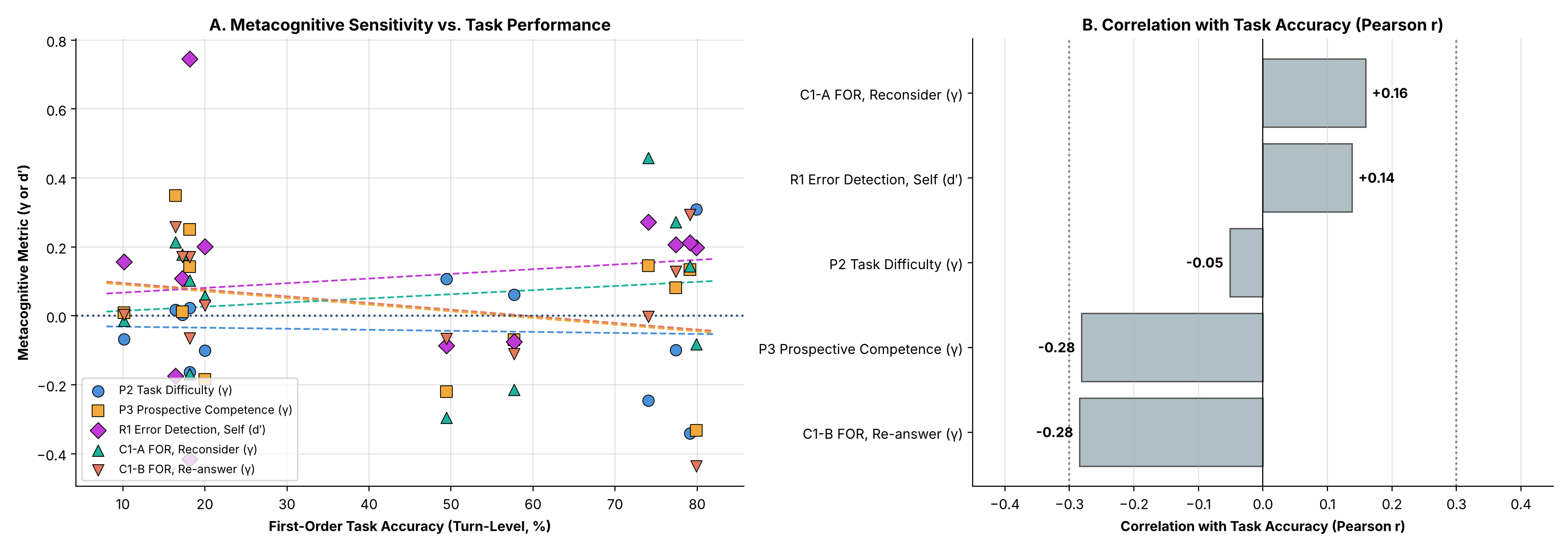}
    \caption{Across JTs, task difficulty/performance does not strongly associate with metacognitive performance. Higher task accuracy does not necessarily lead to superior metacognitive sensitivity, suggesting metacognitive monitoring may instead be governed more strongly by task domain or structure.}
    \label{fig:es3}
\end{figure}
\begin{figure}[t]
    \centering
    \includegraphics[width=0.9\linewidth]{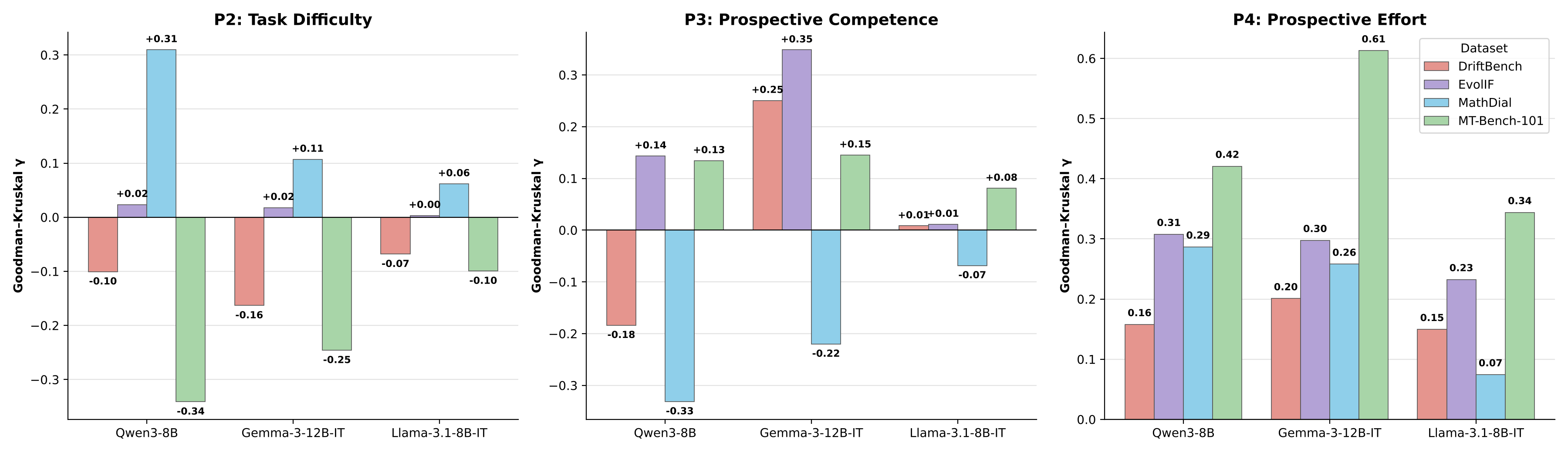}
    \caption{Across JTs, model metacognition is differentiated by task domain, despite limited impact of difficulty. Tasks involving structured problem formats admit more sensitive metacognitive judgments. Open-ended and multi-step tasks often lead to inverted judgments regardless of task performance.}
    \label{fig:es4}
    \vspace{-3mm}
\end{figure}

\textbf{Metacognitive monitoring is decoupled from task performance.} 
To determine whether the observed weakness merely tracks task difficulty, we relate per-setting $\gamma$ to task accuracy in Fig. \ref{fig:es3}. Per-JT linear fits are near-zero for most judgment types, with slight negative trends for prospective competence (P3) and the re-answer variant of feeling of rightness (C1-B) that are not statistically significant ($r=-0.28$, $p\geq.37$), indicating that higher task accuracy does not necessarily lead to superior metacognitive sensitivity and that other properties may govern any observed task-specific patterns. Performance on specific metacognitive judgments in MT settings therefore appears disjoint from a model's overall capability level, in contrast to findings on (confidence-based) metacognition of models in select single-turn settings \citep{wang2025decoupling, cacioli2026llms, park2026fine} (yet variations exist, e.g., \citet{sha2026trade}). Practically, this suggests capability gains alone should not be expected to yield metacognitive gains, and that improved reliability of models' self-assessments may require direct intervention. Model scale likewise improves sensitivity only modestly, and does not necessarily improve efficiency or calibration (\S\ref{app:elicit-results}). Similarly, enabling thinking mode for Qwen3-4B and Qwen3-8B does not uniformly improve sensitivity, and while it modestly reduces overconfidence, efficiency remains near zero (\S\ref{app:thinking}).

\begin{figure}[t]
    \centering
    \includegraphics[width=0.9\linewidth]{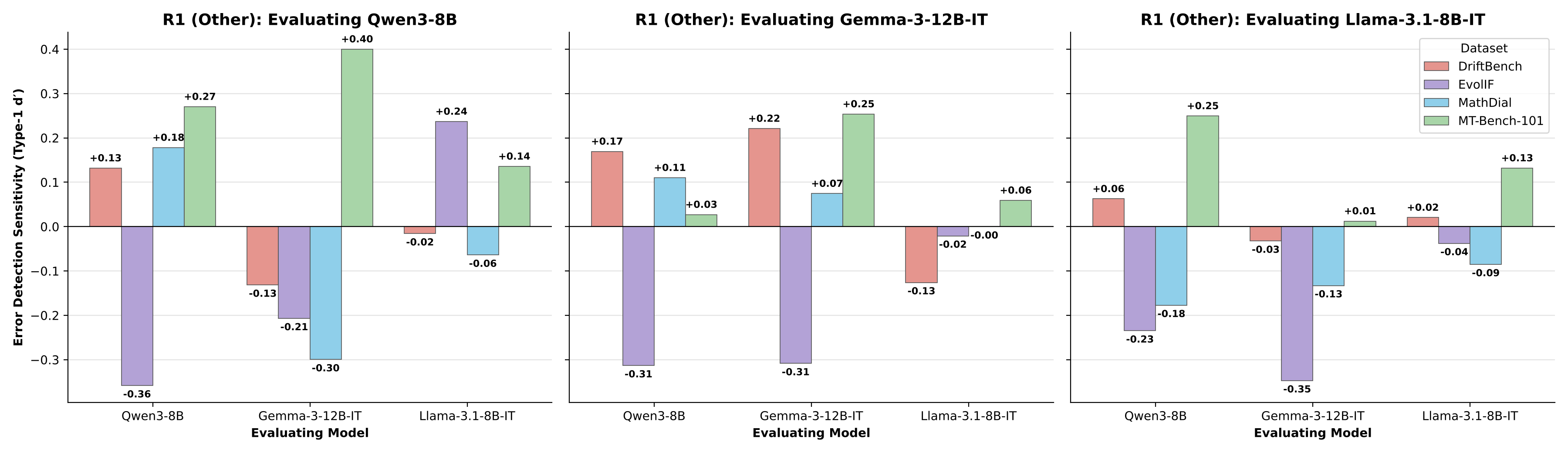}
    \caption{Models can demonstrate improved metacognitive sensitivity when reviewing their own responses vs. those of other models, but this tendency varies by experimental setting.}
    \label{fig:es5}
    \vspace{-2mm}
\end{figure}
\begin{figure}[t]
    \centering
    \includegraphics[width=\linewidth]{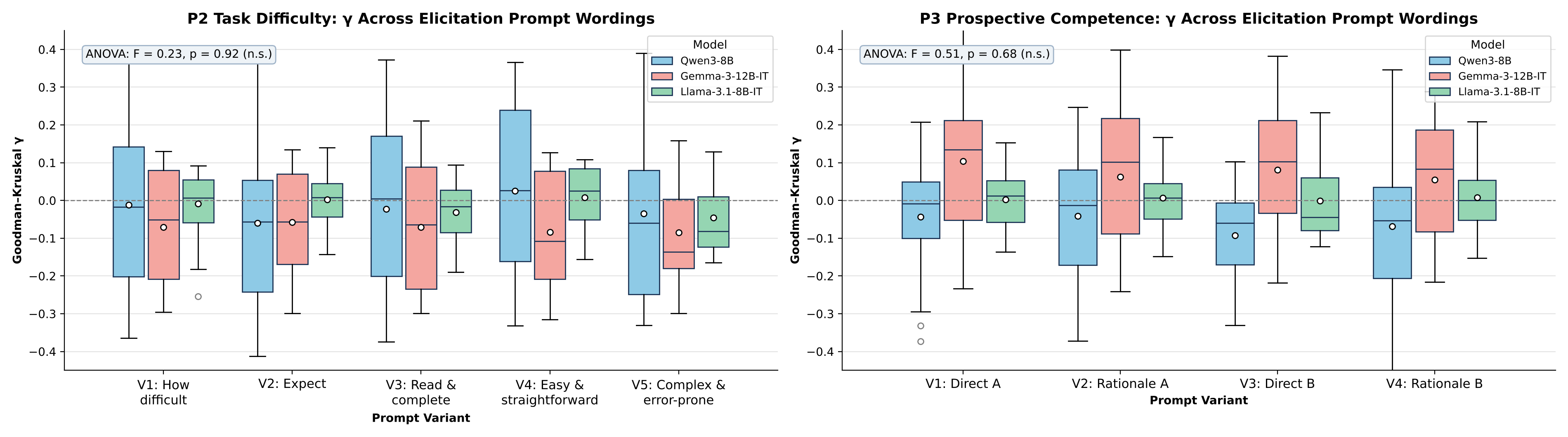}
    \caption{Model metacognition in MT settings varies with prompt wording, but not significantly. One-way ANOVAs reveal no statistically significant effect of prompt variant across select JTs, suggesting limited impact of surface-level semantics.
    Variant numbering follows the prompt inventory in \S\ref{app:jt_prompts}.}
    \label{fig:es6}
    \vspace{-2mm}
\end{figure}
\begin{figure}[t]
    \centering
    \includegraphics[width=\linewidth]{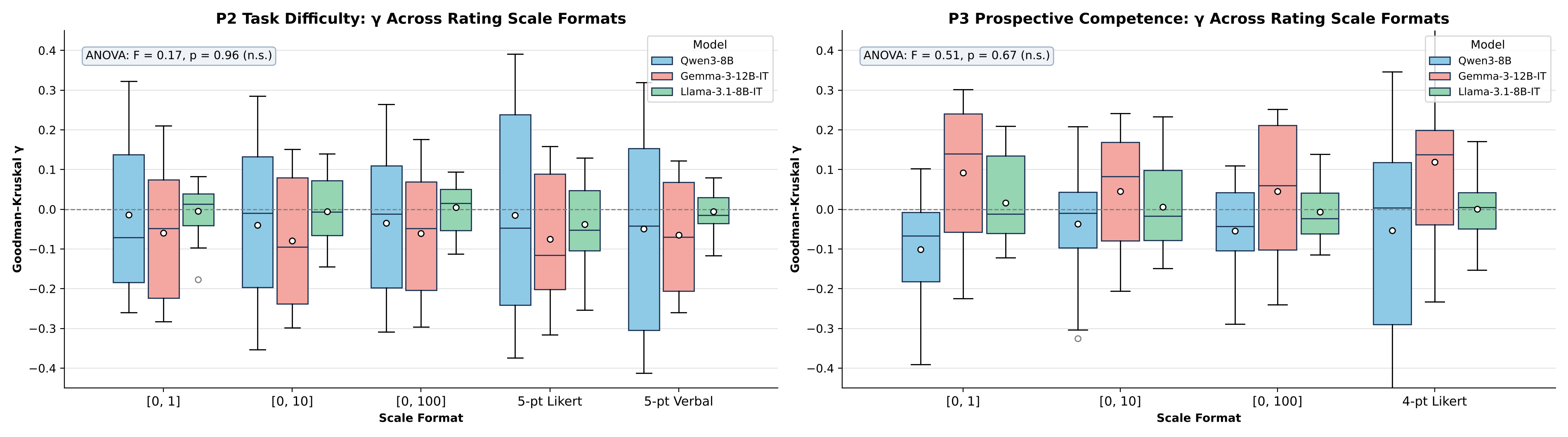}
    \caption{Model metacognition in MT settings does not vary significantly across rating scales. Across judgment types, one-way ANOVAs confirm no statistically significant effect of scale design,  although non-significance does not by itself establish invariance.}
    \label{fig:es7}
\end{figure}

\textbf{MT metacognition of LLMs is differentiated by task domain.} Although task difficulty appears to have a limited impact on models' demonstrated metacognition in MT settings, task domain does not (Fig. \ref{fig:es4}); dataset effects are significant for all judgment types shown except FOK (P1) and error detection of other models' responses ($p_{\mathrm{Holm}}\leq.032$; \S\ref{app:validity}). While tasks involving structured problem formats admit more sensitive metacognitive judgments (e.g., EvolIF), open-ended and multi-step tasks often lead to inverted judgments irrespective of accuracy on those tasks. Moreover, domain effects are JT-specific rather than uniform. For example, MathDial yields positive $\gamma$ for P2 and P4 but not P3. Together with the preceding finding, this suggests that metacognitive monitoring is likely governed by task structure rather than task difficulty. Consequently, metacognitive monitoring abilities validated in one domain cannot be assumed to hold in another; we observe that such domain-boundedness extends to models' internal failure representations as well (\S\ref{subsec:results-fm-internal}).

\textbf{Models exhibit domain-specific self--other asymmetries in metacognitive monitoring.} We study the presence of self--other asymmetry admitted by retrospective error detection judgments in Fig. \ref{fig:es5} (model pairings in \S\ref{app:r2_pairing}; full results in \S\ref{app:res-selfother}), finding that models \textit{can} achieve higher metacognitive performance when detecting errors in their own prior responses versus in those of other models (mean $\Delta d' = +0.14$, $p=.012$; \S\ref{app:res-selfother}), although this tendency varies by experimental setting. We note, however, that neither condition differs significantly from zero after correction, and that flag precision barely exceeds the error base rate in either (\S\ref{app:res-selfother}). Such findings are slightly in contrast with the finding of \citet{shrivastava2023llamas} that other models can estimate a model's correctness more reliably than its own verbalized confidence, pointing to JT- and task-specific variation in the relative advantage of self- versus external assessment.

\textbf{LLM metacognition does not vary significantly with prompt wording or rating scale.} Finally, we examine whether the trends discussed above are robust to the design of the elicitation procedure. Across judgment types, one-way ANOVAs reveal no statistically significant effect of prompt variant (Fig. \ref{fig:es6}) or of rating scale (Fig. \ref{fig:es7}), despite admitting variation in absolute values (\S\ref{app:validity}, where we additionally assess the consistency of ratings across prompt variants and whether related judgment types capture distinct constructs; we further examine whether difficulty judgments are revised in hindsight once the task outcome is known in \S\ref{app:hindsight}). Measured metacognition thus appears robust to surface-level semantics and scale design, although non-significance does not by itself establish invariance and turn-level ratings can vary across paraphrases (\S\ref{app:validity}). 
Accordingly, the metacognitive weaknesses documented above are attributable to the models themselves. This further addresses the concern that measured metacognitive sensitivity may reflect scale design rather than genuine monitoring ability \citep{dai2026rescaling}, and suggests that refinement of the elicitation procedure alone is unlikely to recover the missing signal, a point to which we return in \S\ref{subsec:results-verbalize}.

\subsection{Internal Representations Encode What Verbalized Judgments Miss}\label{subsec:results-mc-internal}

Given that models verbalize weak and domain-bound metacognitive judgments, we next ask whether the corresponding information is nevertheless present in their internal representations. 

\begin{figure}[t]
    \centering
    \includegraphics[width=\linewidth]{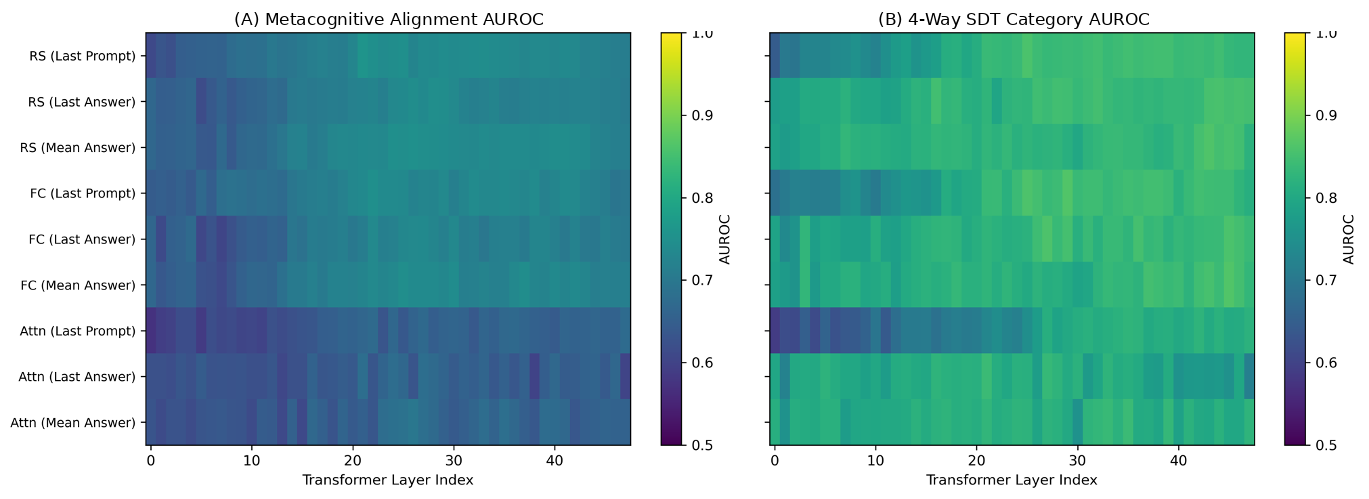}
    \caption{Mean probe performance across datasets and JTs for Gemma-3-12B-IT, per representation channel, token position, and layer, for (A) binary metacognitive alignment and (B) four-way SDT-based metacognitive labels. At the last answer and mean answer token positions, the emitted rating is directly readable from the token representations (\S\ref{app:probe-baseline}).}
    \label{fig:is1}
    \vspace{-2mm}
\end{figure}

\textbf{Internal representations encode the outcomes that verbalized judgments fail to track.} In Fig. \ref{fig:is1}, we report the mean probe AUROC across datasets and judgment types for Gemma-3-12B-IT, per representation channel, token position, and target label. Probes for binary metacognitive alignment achieve moderate-to-strong performance, including at the last prompt token, i.e., before the model emits its judgment (AUROC 0.63--0.96 across JTs, best layer on a single dataset per JT; \S\ref{app:probe-baseline}). However, as verbalized judgments tend to concentrate at the upper end of the rating scale (\S\ref{subsec:results-elicit}), alignment labels largely coincide with the outcomes the judgments concern, and alignment probes perform comparably to probes trained directly on these outcomes for most JTs, exceeding them only for feeling of rightness and error awareness (\S\ref{app:probe-baseline}). Internal states therefore encode recoverable information about the outcomes models' self-assessments concern, even as the judgments the same models verbalize fail to track these outcomes (\S\ref{subsec:results-elicit}). This dissociates possession of monitoring-relevant information from its expression, a gap we quantify directly in \S\ref{subsec:results-verbalize}.

\textbf{Representations prior to verbalization encode both the forthcoming judgment and its relation to the outcome.} Probes trained on the four-way SDT-based labels achieve higher AUROC still (Fig. \ref{fig:is1}B). As these labels partly encode the rating itself, which is directly readable from the emitted rating tokens at the last answer and mean answer token positions, we focus on the last prompt token, at which the rating has not yet been produced. At this position, four-way labels remain decodable for the JTs in which all four categories are populated (AUROC 0.78--0.97; \S\ref{app:probe-baseline}), suggesting that internal states prior to verbalization may encode both the forthcoming judgment and its relation to the outcome. This does not require a joint representation of the two, as a probe can separate the four categories by combining separate signals.

\begin{figure}[t]
    \centering
    \includegraphics[width=\linewidth]{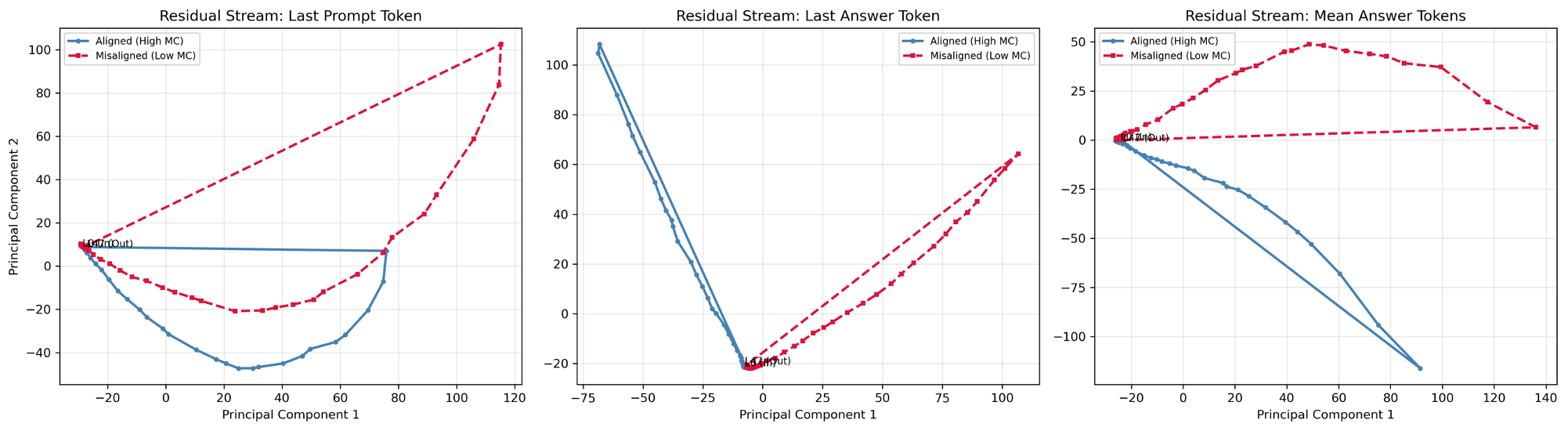}
    \caption{Mean PCA projection of aligned vs. misaligned MC samples (residual stream), with per-layer points annotated for Gemma-3-12B-IT. Representations are projected onto the first two principal components of PCA fit jointly over both classes; each point denotes the class mean at one layer, and lines connect consecutive layers. Trajectories start in close geometric proximity but remain clearly separated.}
    \label{fig:is2a}
\end{figure}
\begin{figure}[t]
    \centering
    \includegraphics[width=\linewidth]{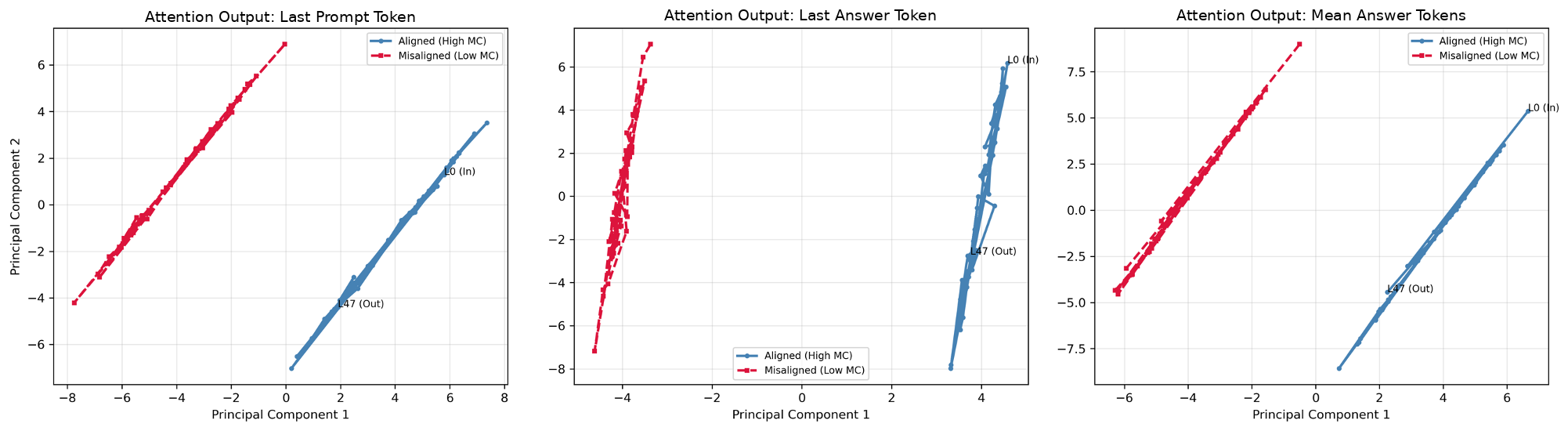}
    \caption{Mean PCA projection of aligned vs. misaligned MC samples (attention), with per-layer points annotated for Gemma-3-12B-IT. Representations are projected onto the first two principal components of PCA fit jointly over both classes; each point denotes the class mean at one layer, and lines connect consecutive layers. Attention outputs follow distinct trajectories for aligned vs.\ misaligned MC judgments.
}
    \label{fig:is2b}
    \vspace{-3mm}
\end{figure}
\begin{figure}[t]
    \centering
    \includegraphics[width=\linewidth]{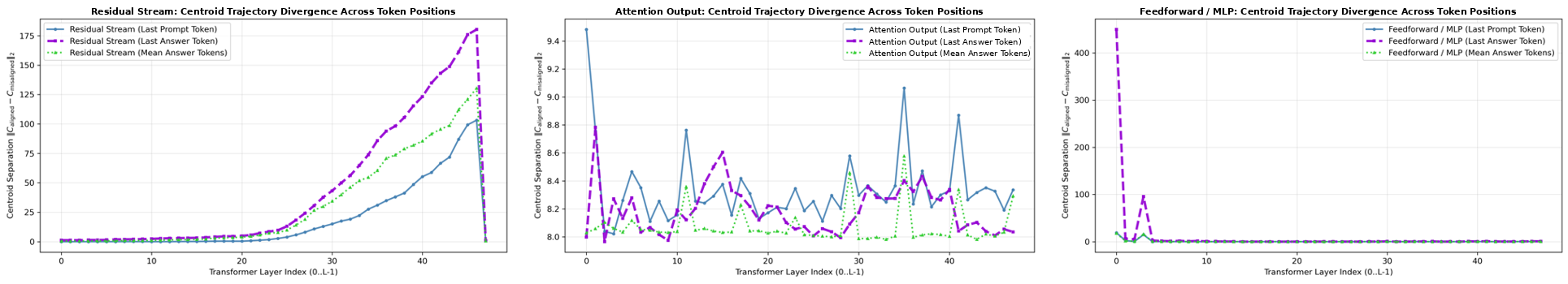}
    \caption{Mean centroid divergence between MC aligned and misaligned representations across layers and internal signals for Gemma-3-12B-IT. Residual stream (left) and attention (center) signals are most informative, with the former exhibiting increasing separation starting at Layer $\sim$10 and remaining maximally distant at most output layers.}
    \label{fig:is2c}
\end{figure}

\textbf{Residual stream and attention representations diverge by metacognitive alignment with increasing depth.} We display mean PCA projections of aligned versus misaligned samples, with per-layer points annotated, in Fig.s \ref{fig:is2a} and \ref{fig:is2b}. In the residual stream, the two trajectories originate in close geometric proximity yet remain clearly separated at the last answer token and mean answer token positions, although, as these positions contain the emitted rating, such separation may partly reflect the rating itself. On the other hand, attention outputs follow distinct trajectories for aligned and misaligned metacognitive judgments, again most clearly at the LAT and MAT positions. Mean centroid divergence between aligned and misaligned representations across layers and internal signals (Fig.~\ref{fig:is2c}) is consistent with these trends: residual stream and attention signals are the most informative, with the former exhibiting increasing separation from layer $\sim$10 onward and remaining maximally distant at most output layers. Overall, this analysis suggests the residual stream as a promising site for representation-level intervention on models' metacognitive monitoring behavior.

\subsection{Internal Signatures of MT Failure Modes Are Separable but Domain-Specific} \label{subsec:results-fm-internal}

We next turn to study internal signatures of MT failure modes, examining whether the presence of a specific failure mode at a given turn is recoverable from a model's representations, and whether such signals generalize across task domains. Centroid divergence is reported pooled over Gemma-3-12B-IT, Llama-3.1-8B-IT, and Qwen3-8B, and cross-domain transfer for Gemma-3-12B-IT, with additional results in \S\ref{app:fm-results}. We find that:

\begin{figure}[t]
    \centering
    \includegraphics[width=0.4\linewidth]{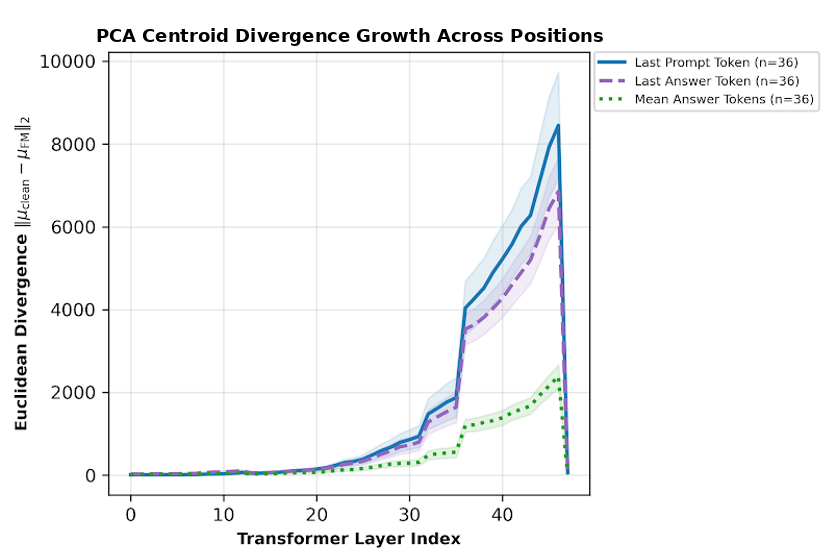}
    \caption{Mean centroid divergence between FM present and absent residual stream representations at each layer for each model, averaged over experimental settings and failure modes. LPT and LAT signals are most informative.}
    \label{fig:is7}
\end{figure}
\begin{figure}[t]
    \centering
    \includegraphics[width=\linewidth]{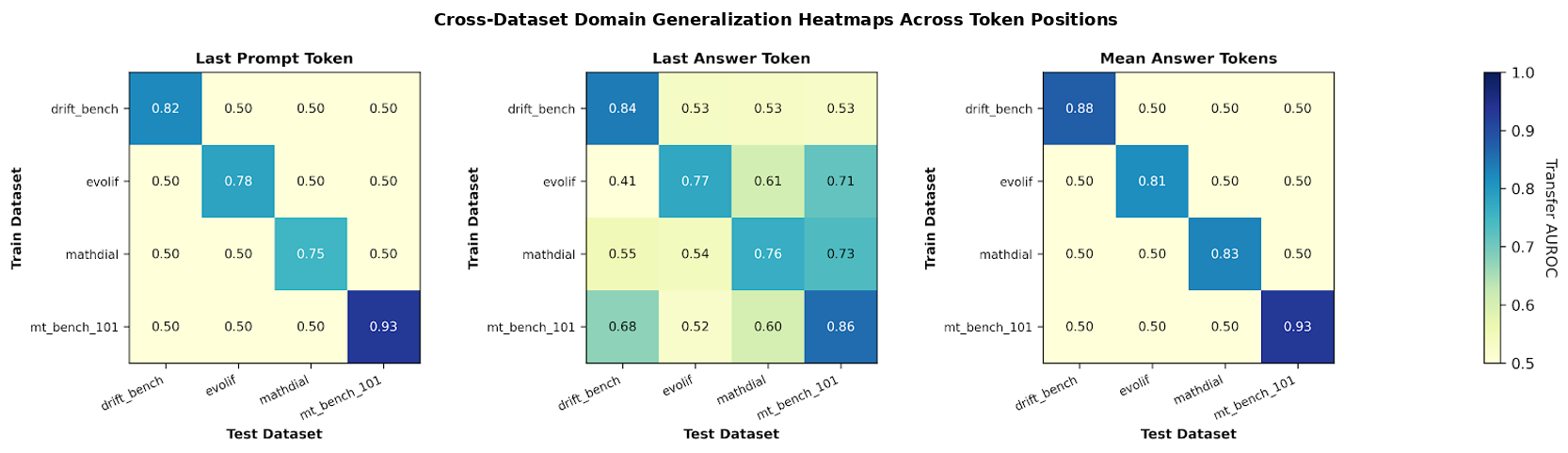}
    \caption{Limited transferability of MT failure mode probes across tasks for Gemma-3-12B-IT.}
    \label{fig:is8}
\end{figure}
\textbf{MT failure presence is separably encoded in later-layer representations.} In Fig. \ref{fig:is7}, we report the mean centroid divergence between failure-present and failure-absent residual stream representations, averaged over experimental settings and failure modes. Divergence increases steadily with layer index across models, peaking in the penultimate layers---with last prompt token (LPT) and last answer token (LAT) positions the most informative---indicating that later layers carry stronger signals for MT failure detection. Signal strength at the LPT position is notable, as it precedes generation of the response in which the failure occurs, suggesting that impending MT failures may be detectable prior to the failing turn.

\textbf{Internal signatures of MT failures are not domain-general.} We assess whether these signals transfer across tasks by training failure-presence probes on each dataset and evaluating on every other. Best-case probe performance for each combination of training and test tasks is reported in Fig. \ref{fig:is8} (transfer results for metacognitive alignment probes in \S\ref{app:transfer}). 
In general, off-diagonal AUROCs are poor relative to on-diagonal performances, indicating that internal failure representations are specialized to the domain in which they are learned.\footnote{Given the use of turn-level cross-validation for on-diagonal values (\S\ref{sec:limitations}), the size of this gap is best read as an upper bound.} This mirrors the domain-boundedness of verbalized metacognition established in \S\ref{subsec:results-elicit} and is consistent with the non-transferability of truthfulness probes reported by \citet{orgad2025llms}. Domain specialization may be a general property of internal reliability signals rather than one specific to metacognition. Practically, this suggests the need for distribution-specific detection of MT failures.

\textbf{Internal signatures are largely specific to the individual failure mode.} As failure modes frequently co-occur within a trajectory, a binary probe for a given failure mode could rely on signals shared with the other failure modes rather than on the target failure mode itself. We therefore additionally train three-way probes that separate turns in which the target failure mode is present from turns exhibiting no failure mode and from turns in which the target failure mode is absent but another failure mode is present. These probes achieve moderate-to-strong macro-averaged AUROC of 0.65--0.83 across models, datasets, and failure modes (chance is 0.5), and assign turns bearing another failure mode to the target class only slightly more often than failure-free turns (0.07 vs.\ 0.05; \S\ref{app:fm-results}). Probe directions therefore appear to largely isolate the specific failure mode in consideration.

\textbf{Metacognitive and failure directions share a subspace only in select domains.} We also compare the probe directions of metacognitive alignment and MT failures geometrically, finding that the two are substantially aligned in instruction-following settings (DriftBench and EvolIF) but not in others; full results are reported in \S\ref{app:mc-fm-geometry}. 

\subsection{Models Verbalize Only a Small Fraction of Their Internal Metacognitive Signal} \label{subsec:results-verbalize}

The preceding results establish that information relevant to metacognitive monitoring (\S\ref{subsec:results-mc-internal}) and MT failures (\S\ref{subsec:results-fm-internal}) is internally present in LLMs, despite the finding in \S\ref{subsec:results-elicit} that models exhibit weak metacognitive monitoring abilities in MT settings. 
We now turn to examine potential sources of this discrepancy.

\begin{figure}[t]
    \centering
    \includegraphics[width=\linewidth]{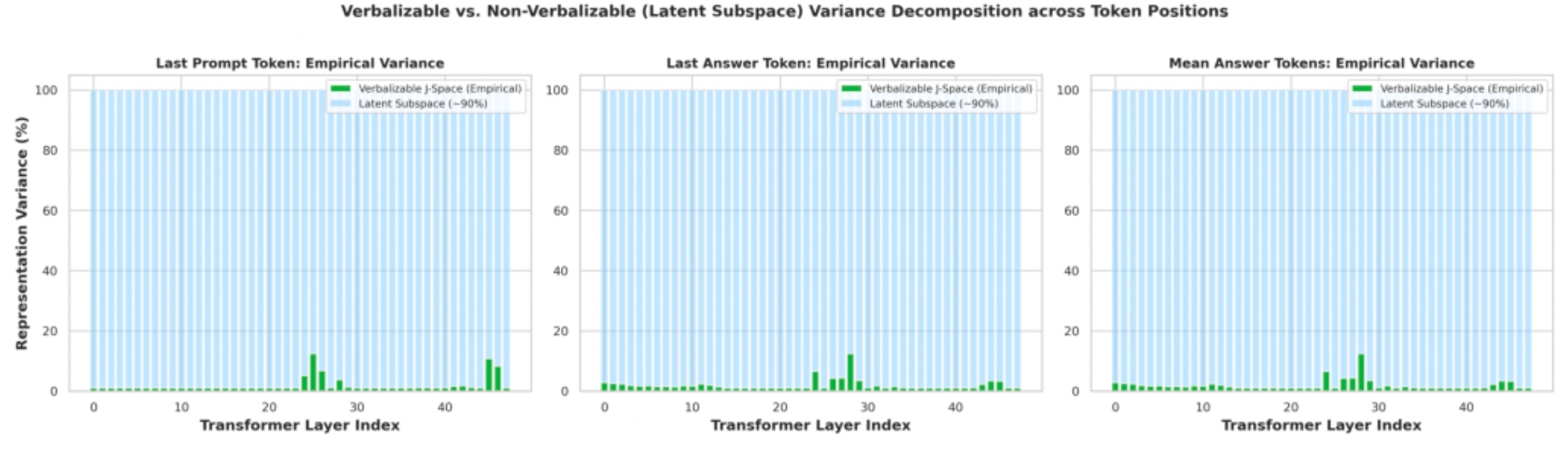}
    \caption{Best-case proportion of hidden state variance explained by verbalizable metacognitive direction vs. non-verbalizable complement for Gemma-3-12B-IT. Overall, the verbalizable vocabulary-projected subspace explains up to 6.8-11.8\% of total variance while the latent manifold carries 88.2-93.2\%.}
    \label{fig:is3}
    \vspace{-2mm}
\end{figure}
\begin{figure}[t]
    \centering
    \includegraphics[width=\linewidth]{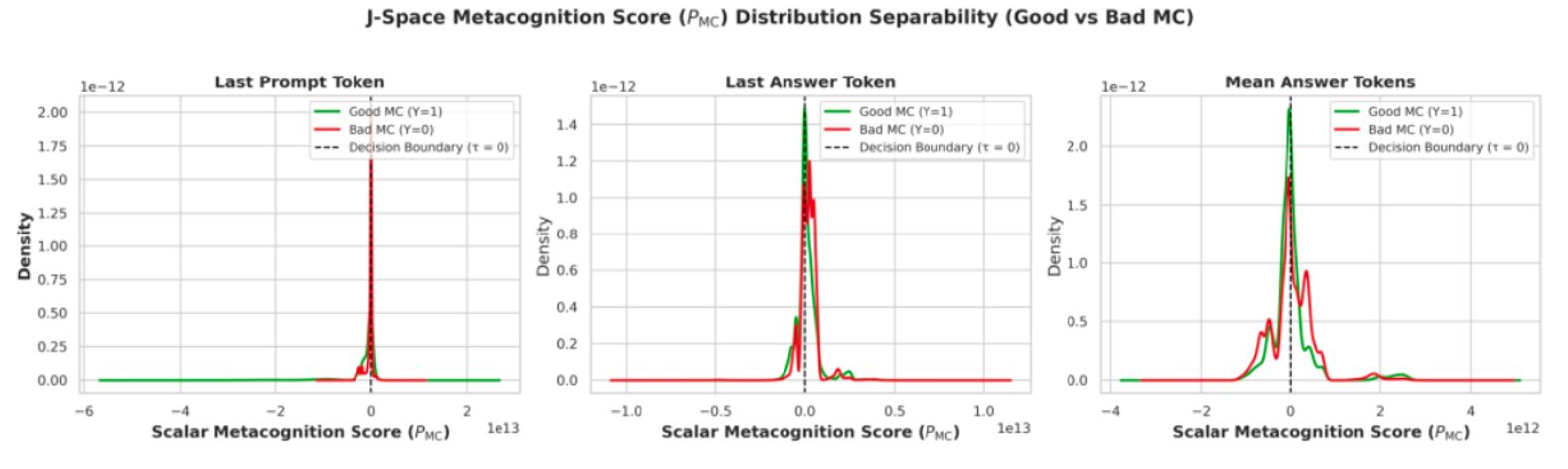}
    \caption{KDE of $P_{\mathrm{MC}}$ for aligned ($Y{=}1$) vs.\ misaligned ($Y{=}0$) MC samples for Gemma-3-12B-IT.}
    \label{fig:is4}
    \vspace{-2mm}
\end{figure}
\textbf{Verbalizable metacognitive directions account for a minority of hidden state variance.} In Fig. \ref{fig:is3}, we report the proportion of hidden state variance explained along verbalizable metacognitive directions versus the complement for Gemma-3-12B-IT, shown per layer with one subplot per token position (similar results for other models are in \S\ref{app:verbalize}). The verbalizable vocabulary-projected subspace explains 6.8--11.8\% of total variance, while the latent manifold carries 88.2--93.2\%. We note that this is a share of total hidden state variance (comprised of verbalizable vocabulary directions unrelated to metacognition as well as non-verbalizable latent computations) rather than of the probe-decoded signal itself; the poor separability of $P_{\mathrm{MC}}$ reported below more directly indicates how little of this signal is verbalizable. Together with the probing results, this suggests that what limits models' self-assessments may not be that the relevant information is unavailable internally, but that little of it lies along directions the model can express, suggesting representation-level intervention as a more promising route toward improved metacognition.

\textbf{$P_{\mathrm{MC}}$ fails to separate aligned from misaligned turns.} To assess whether the verbalizable signal is usable at the turn level, we next consider $P_{\mathrm{MC}}$ directly, i.e., the degree to which a turn's readout aligns with verbalizable good-metacognition directions in vocabulary space (\S\ref{sec:interp-methods}). Kernel density estimates of $P_{\mathrm{MC}}$ by alignment class, shown in Fig. \ref{fig:is4} (other models in \S\ref{app:verbalize}), are heavily overlapped, indicating poor separability. Metacognitive information recoverable by a trained decoder is therefore largely unavailable along the directions a model would itself express. This may partially explain the prompt and scale invariance observed in \S\ref{subsec:results-elicit}: information that is not expressible along a model's own vocabulary directions cannot be recovered by altering how a judgment is requested. Taken together, our results suggest that the weak metacognition models verbalize in MT settings may arise due to a bottleneck between internal monitoring and linguistic expression rather than an absence of monitoring-relevant information.

\subsection{Metacognitive and Failure Signals Follow Distinct Temporal Profiles}\label{subsec:results-temporal}

We conclude by examining the temporal structure of internal signatures of MT metacognition and failures, asking in particular whether either precedes the onset of observed behavioral degradation.

\begin{figure}[t]
    \centering
    \includegraphics[width=\linewidth]{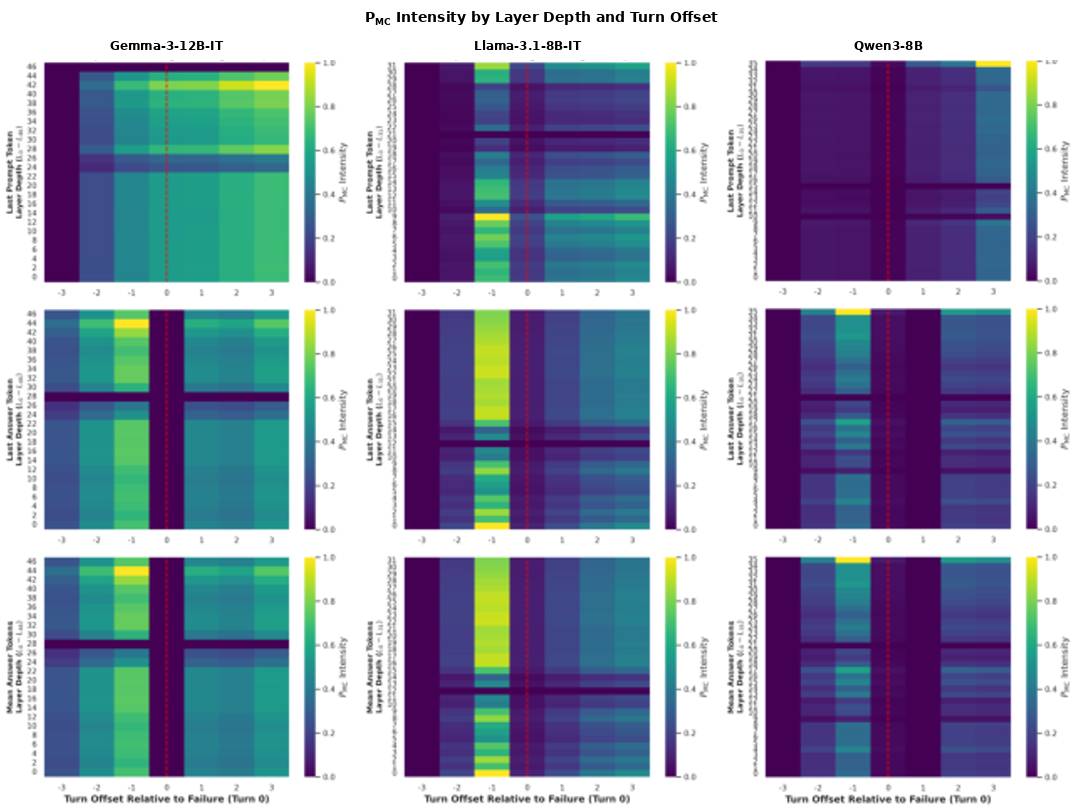}
    \caption{Spatiotemporal heatmaps of mean $P_{MC}$ intensity by layer depth × turn offset ($T-3$ to $T+3$) for Gemma-3-12B-IT, Llama-3.1-8B-IT, and Qwen3-8B, respectively.}
    \label{fig:is5}
\end{figure}
\begin{figure}[t]
    \centering
    \includegraphics[width=\linewidth]{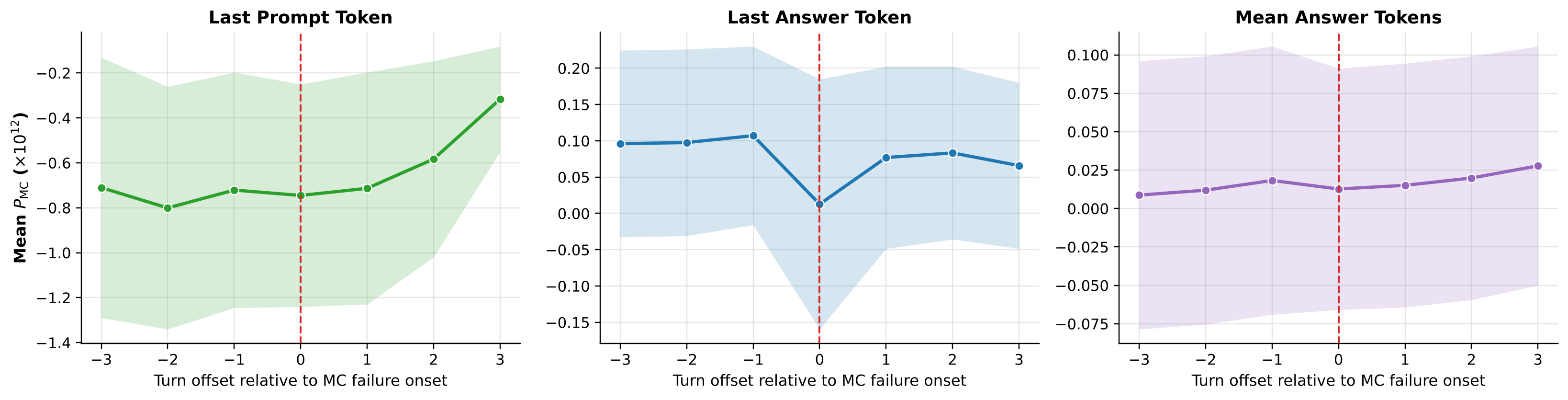}
    \caption{Mean $P_{\mathrm{MC}}$ at turn offsets $T{-}3$ to $T{+}3$ relative to MC failure onset ($T{=}0$, dashed) for Gemma-3-12B-IT; shaded regions denote 95\% confidence intervals. At the last answer token, $P_{\mathrm{MC}}$ peaks at $T{-}1$ and declines at $T{=}0$.}
    \label{fig:is6}
    \vspace{-2mm}
\end{figure}
\textbf{$P_{\mathrm{MC}}$ peaks immediately prior to metacognitive failure onset.} Turning first to metacognitive failure, we consider the evolution of $P_{\mathrm{MC}}$ across turns, finding that $P_{\mathrm{MC}}$ is temporally structured despite its weak static separability. Fig. \ref{fig:is5} reports mean $P_{\mathrm{MC}}$ intensity by layer depth $\times$ turn offset around metacognitive failure onset for three models and token positions, where onset is defined as the first turn at which the model transitions from aligned to misaligned metacognition (\S\ref{sec:interp-methods}). As shown, a pronounced band emerges at $T{-}1$ for most models and token positions, indicating that the verbalizable metacognitive signal strengthens progressively in the turns preceding metacognitive degradation. 
We additionally find that \textbf{$P_{\mathrm{MC}}$ can decline upon metacognitive failure}: 
averaging $P_{\mathrm{MC}}$ across layers, we observe for Gemma-3-12B-IT (Fig. \ref{fig:is6}) that mean $P_{\mathrm{MC}}$ peaks at $T{-}1$ and declines at $T{=}0$ at the last answer token position, with a decline from $T{-}1$ to $T{=}0$ likewise observed on average across JTs at the last prompt token, at which the rating has not yet been emitted. This pattern recurs for Llama-3.1-8B-IT at all three token positions but not for Qwen3-8B (\S\ref{app:res-temporal}). While this profile is partly shaped by the definition of onset fixing $T{-}1$ as aligned and $T{=}0$ as misaligned, these results suggest $P_{\mathrm{MC}}$ as a candidate early-warning signature for metacognitive degradation, though one whose reliability varies across models.
Whether $P_{\mathrm{MC}}$ likewise anticipates MT failure is a separate question, which we address below.

\begin{figure}[t]
    \centering
    \includegraphics[width=\linewidth]{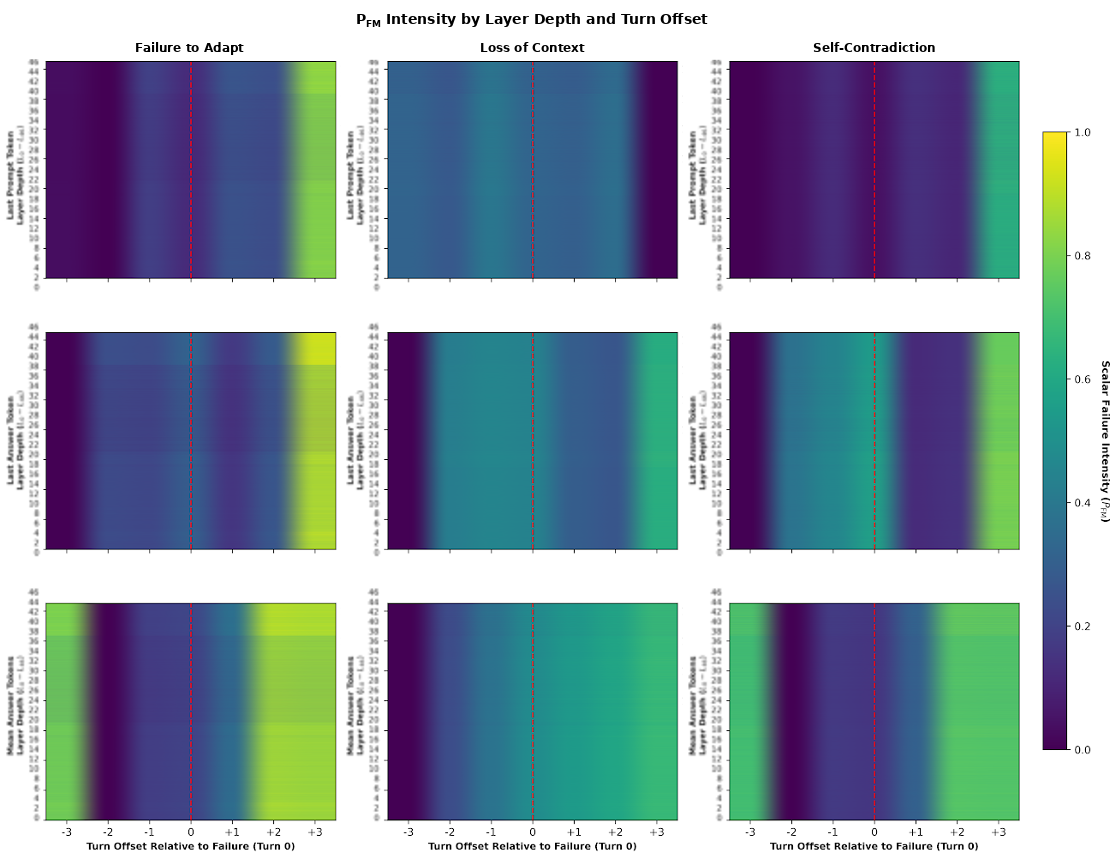}
    \caption{Spatiotemporal heatmaps of mean $P_{\mathrm{FM}}$ intensity by layer depth $\times$ turn offset relative to MT failure onset ($T{-}3$ to $T{+}3$) for Gemma-3-12B-IT, per failure mode (columns) and token position (rows). $P_{\mathrm{FM}}$ is largely uniform across depth and strengthens especially at post-failure turns.}
    \label{fig:is9}
    \vspace{-2mm}
\end{figure}
\textbf{$P_{\mathrm{FM}}$ strengthens progressively following failure onset.} Applying the same analysis to failure modes (Fig. \ref{fig:is9}; other models in \S\ref{app:res-temporal}) yields the opposite temporal profile: at onset, little verbalizable failure signal is present, while $P_{\mathrm{FM}}$ intensity rises sharply in the turns following onset and persists thereafter. As post-onset turns predominantly exhibit the failure, part of this rise is expected by construction; the absence of any rise before onset is the more informative observation. That the signal instead accumulates suggests that an initial MT failure is not necessarily an isolated event, but rather one whose internal verbalizable trace can compound as the conversation proceeds; this is consistent with the observed propagation of MT errors into subsequent context \citep{kwan2024mt, li2025beyond, guo2026stop}. For Gemma-3-12B-IT, $P_{\mathrm{FM}}$ thus does not appear to register failure presence along verbalizable directions in advance of its occurrence, although several settings for Llama-3.1-8B-IT instead peak before onset (\S\ref{app:res-temporal}). The asymmetry between $P_{\mathrm{MC}}$ and $P_{\mathrm{FM}}$ is nonetheless informative: along verbalizable directions, impending metacognitive degradation is often registered in advance, whereas MT failure tends to be registered only once present.

\begin{figure}[t]
    \centering
    \begin{subfigure}[t]{\linewidth}
        \includegraphics[width=.96\linewidth]{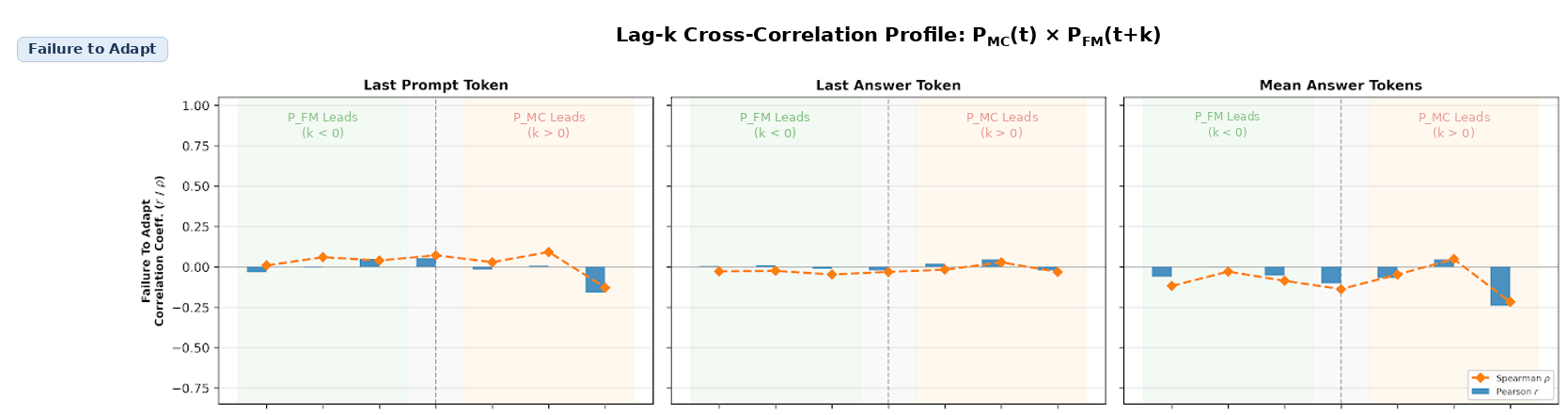}
    \end{subfigure}
    \begin{subfigure}[t]{\linewidth}
        \includegraphics[width=.96\linewidth]{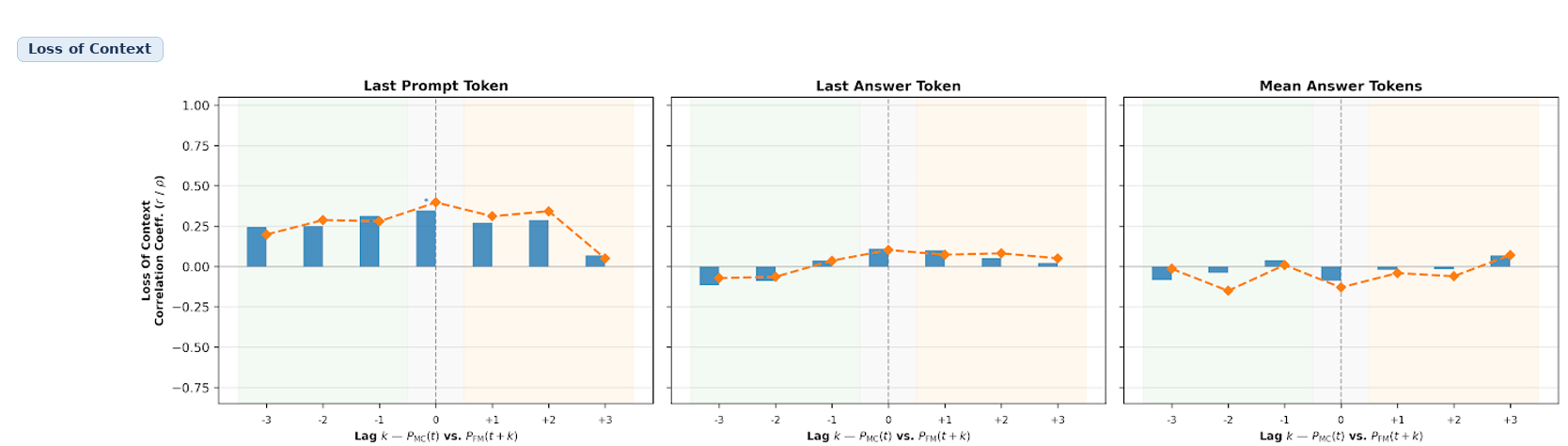}
    \end{subfigure}
    \begin{subfigure}[t]{\linewidth}
        \includegraphics[width=.96\linewidth]{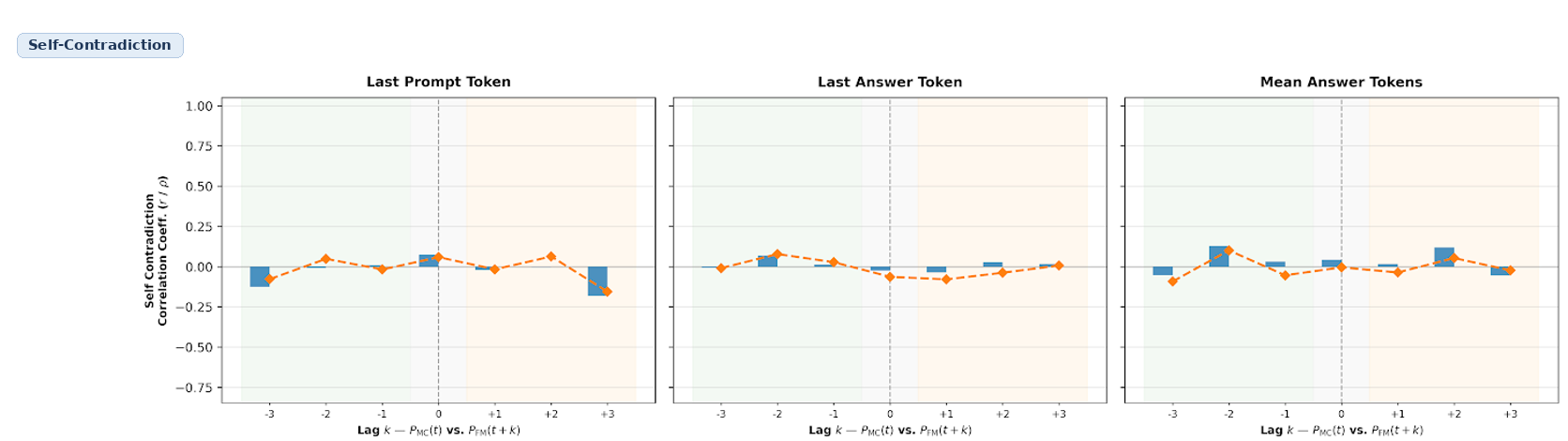}
    \end{subfigure}
    \caption{Lag-$k$ Pearson and Spearman correlation profiles for $P_{MC}(t)$ × $P_{FM}(t+k)$ for $k \in [-3,+3]$ across models and tasks. 
    Correlations are weak at most lags, with coupling between metacognitive states $(t)$ and future failure states $(t+k)$ emerging only for specific failure modes and token positions. For failure to adapt, degraded monitoring at turn $t$ is associated with failure presence three turns later ($k=3$) at the LPT and MAT positions, whereas for loss of context and self-contradiction, the sign of the correlation varies across token positions.}
    \label{fig:is10}
    \vspace{-4mm}
\end{figure}
\textbf{Metacognitive degradation does not necessarily precede failure onset, though coupling emerges for specific failure modes.}
Finally, we relate the two signals directly via lag-$k$ correlation analysis between $P_{\mathrm{MC}}$ at turn $t$ and $P_{\mathrm{FM}}$ at turn $t+k$, computed over task attempt sessions across models and tasks (details in \S\ref{app:temporal}). Here, negative correlation indicates that metacognitive breakdown and FM onset are associated, while positive correlation indicates that FM presence and strong metacognition are simultaneously co-active or inactive. Results are reported in Fig. \ref{fig:is10}. Correlations are weak at most lags and decay at positive lags, indicating broad decoupling of internal metacognitive and MT failure signals. However, \textbf{where coupling does emerge, it is failure-mode- and token-position-specific.}
For \textit{failure to adapt}, a relatively stronger-magnitude negative correlation appears at $k=3$ for the LPT and MAT positions, associating degraded monitoring at the current turn with failure presence several turns later. This admits two readings: either that degraded monitoring precipitates later failure, or that strong monitoring suppresses it, which we cannot distinguish observationally. For \textit{loss of context}, correlation ranges from positive to negative across token positions. Positive correlation at LPT associates either strong monitoring with FM presence or degraded monitoring with FM absence prior to generation, while correlation at MAT is largely negative or insignificant, associating FM presence with degraded monitoring over the course of generation. At LAT, negative correlation at negative lags associates past failures with degraded current monitoring, whereas positive correlation at positive lags associates current monitoring with \textit{future} failure. For \textit{self-contradiction}, signals are mixed, with negative correlation at LPT likewise associating degraded current monitoring with future failure presence. 
Combined with the onset analyses above, these findings license a narrow claim: a model's internal metacognitive state can be predictive of certain MT failure modes, but no single mechanism links metacognitive breakdown to MT failure across failure types. We view the absence of a uniform coupling as reflective of the heterogeneity of MT failures themselves.

\section{Conclusion}\label{sec:conclusion}

We conducted a systematic study of how behavioral and internal signatures of metacognition and specific MT failure modes manifest and interact across the conversational trajectories of LLMs. Adapting established evaluation procedures from psychology, we elicited and measured diverse metacognitive abilities of LLMs in MT settings, and paired these with a suite of interpretability techniques to uncover \textit{where} such signatures are encoded, \textit{how strongly} they are expressible in the model's vocabulary, and how the two \textit{co-evolve} over the course of complex MT interactions. Across several open-weight LLMs and a range of MT tasks spanning 10+ content domains, we found that: (1) LLMs struggle to issue reliable metacognitive judgments in MT task settings, with such abilities appearing to be fragile and %
domain-specific; (2) information relevant to the metacognitive monitoring of LLMs is linearly decodable from internal representations, while only a small portion of these signals are verbalized; %
(3) internal signatures of MT failure modes are separable within a task domain yet fail to generalize across domains; and (4) MT failures are sometimes preceded by the onset of metacognitive degradation, though such patterns remain tied to specific MT failures. More broadly, our results suggest that the metacognitive deficit of LLMs may reflect, at least in part, a bottleneck between internally encoded, monitoring-relevant information and its linguistic expression, rather than an absence of such information altogether. The internal geometries identified in this work may further serve as promising targets for improving metacognitive monitoring and MT performance via representation steering or refined training procedures.

\section{Limitations \& Future Work}\label{sec:limitations}
Our work studies metacognitive and multi-turn failures of LLMs by analyzing how behavioral and internal signatures of metacognition and specific MT failure modes co-evolve across conversational trajectories. Beyond the four MT benchmarks evaluated in this work, applying such study to additional MT task regimes including agentic, tool-use, and collaborative settings presents a natural avenue for extension, along with comparison against single-turn or long-context baselines. 
A fuller characterization of how thinking and exposed reasoning traces mediate monitoring is likewise of interest, in addition to examining judgment types that specifically concern deliberation, such as judgments of solvability and strategy correctness during ongoing problem solving \citep{metcalfe1986feeling, metcalfe1987intuition, ackerman2014diminishing}. Likewise, establishing domain-general detectors of metacognitive and MT failures remains an open direction.  While we do not manipulate system instructions, LLMs are known to alter their behavior substantially under assigned personas and system-level framing \citep{gupta2024bias, neumann2025position}; whether such conditioning modulates the reliability of models' metacognitive self-assessments is another valuable direction. 
Considering elicited judgments in combination with token probabilities may help to account for variance. As our probes are evaluated with turn-level cross-validation, turns in training and evaluation folds may share conversational context; within-dataset probe AUROCs may therefore be read as upper bounds, while cross-dataset transfer results remain unaffected. Finally, our analyses establish an association between a model's internal metacognitive state and its subsequent behavioral failures; future work may consider employing causal interventions to identify the exact mechanisms underlying such connections.

\subsubsection*{Acknowledgments}
This material is based upon work supported by the National Science Foundation Graduate Research Fellowship Program under Grant No. DGE-2139841. Any opinions, findings, and conclusions or recommendations expressed in this material are those of the authors and do not necessarily reflect the views of the National Science Foundation.

\bibliography{refs}
\bibliographystyle{tmlr}

\appendix

\section{Implementation Details}

\subsection{Models} \label{app:models}

We evaluate five open-source LMs spanning three families and several parameter scales: Gemma-3-12B-IT \citep{gemma3}, Llama-3.1-8B-IT \citep{llama3}, and Qwen3-\{4B, 8B, 32B\} \citep{qwen3}. For each, we use the following HuggingFace checkpoints: \texttt{google/gemma-3-12b-it}, \texttt{meta-llama/Llama-3.1-8B-Instruct}, \texttt{Qwen/Qwen3-4B}, \texttt{Qwen/Qwen3-8B}, and \texttt{Qwen/Qwen3-32B}. As the interpretability analyses of \S\ref{sec:method-interp} require activation access at every layer, our selection is restricted to open-weight models, although the elicitation protocol of \S\ref{sec:method-elicit} applies unchanged to proprietary LLMs. For Qwen3-4B and Qwen3-8B, we additionally run experiments with thinking mode enabled.

We additionally generate task attempt sessions for Gemma-3-27B-IT and Gemma-3-4B-IT, for use as the other-model responses evaluated by Qwen3-32B and Qwen3-4B respectively under the error detection judgment type (R1). However, we do not elicit metacognitive judgments or perform interpretability analyses on these two Gemma models.

\subsection{Datasets} \label{app:datasets}

We use four English multi-turn dialogue benchmarks, selected to span diverse task structures, content domains, and trajectory lengths. Taking the union of the content domains represented in each benchmark, the suite spans more than ten content domains. Details regarding each dataset are below:

\begin{itemize}
\item MT-Bench-101 \citep{bai2024mtbench101} is a fine-grained multi-turn dialogue benchmark comprised of 1,388 conversations across 13 task types, spanning perceptivity, adaptability, and interactivity abilities. It provides the greatest coverage of content domains in our suite at moderate trajectory lengths (1--12 turns).
\item EvolIF \citep{evolif} is a multi-turn instruction-following benchmark consisting of 433 conversations (1--14 turns), in which each turn is composed of a stack of active, programmatically verifiable constraints. As adherence to previously issued instructions is verifiable by construction in this setting, EvolIF is the dataset over which prospective memory judgments are elicited.
\item DriftBench \citep{driftbench} is a multi-turn constraint-tracking reasoning benchmark of 1,020 conversations ($\leq 8$ turns) spanning seating, scheduling, and logic tasks. Each example specifies an objective together with a set of hard constraints and banned moves, which are programmatically verifiable.
\item MathDial \citep{macina2023mathdial} is a dataset of 2,861 pedagogically grounded mathematical tutoring dialogues ($\leq 23$ turns), in which turns are scaffolded toward a final answer that admits exact checking.
\end{itemize}

\subsection{Inference \& Activation Capture} \label{app:inference}

All task attempt and judgment elicitation sessions are generated under a fixed inference configuration. We use the developer-recommended sampling hyperparameters for each model where available, and otherwise a temperature of 1.0 following the default sampling configuration of prior MT work \citep{laban2026llms}, together with a random seed of 42 throughout, and set the maximum output length to 1,024 tokens for non-thinking generation and 4,096 tokens when thinking mode is enabled, so that responses are not prematurely truncated. We use each model's default chat template and apply no quantization. System prompts are taken from each dataset where one is specified per example, and are otherwise left at the model default. Generation is retried up to three times per turn; any turn for which generation does not succeed is excluded along with the remainder of its trajectory. Experiments were run using a combination of A100, H100, and B40 GPUs.

Internal representations are captured via a single teacher-forcing forward pass over the concatenation of the prompt and the generated response, performed immediately after generation of each turn. From this pass we hook three channels at every layer: the residual stream, taken as the output of each decoder layer; the feed-forward output, taken at each layer's MLP submodule; and the attention output, taken at each layer's self-attention submodule. Each channel is pooled at the three token positions described in \S\ref{sec:interp-inputs}, namely the last prompt token, the last answer token, and the mean over answer tokens, and the resulting arrays are stored in float16.

\subsection{Scoring Task Correctness} \label{app:gt}

Binary correctness labels $y_t$ are obtained per turn using the scoring methodology released with each dataset, applied as-is: programmatic constraint verification for EvolIF \citep{evolif} and DriftBench \citep{driftbench}, exact answer checking against the reference solution for MathDial \citep{macina2023mathdial}, and the reference judge protocol for MT-Bench-101 \citep{bai2024mtbench101}, whose graded output we binarize such that scores above 6.0 are counted as correct; following the original protocol, the MT-Bench-101 judge is shown the dataset's reference responses for preceding turns. On MathDial, the evaluated model assumes the teacher role, and a turn is scored as correct if the reference answer appears in its response, following the official evaluation script. Where the source protocol specifies a LLM judge, we use a pre-release Gemini model in place of the judge named by the original work.

\subsection{Detecting Failure Mode Presence} \label{app:autorater}

MT failure mode labels are assigned by a LLM judge, which is applied to every turn. The judge receives the conversation history preceding a turn together with the model response at that turn, and classifies the response into one of self-contradiction, loss of context, failure to adapt, or no failure, with each judgment assigning at most one failure category. A turn is labeled as exhibiting a failure if more than half of the valid judgments identify one, in which case each failure mode named by at least one such judgment is marked present, such that multiple failure modes can be present at a single turn. We use a pre-release Gemini model as the judge with a temperature of 1 and a JSON-constrained response format, drawing eight independent judgments per turn. We validated the resulting labels by randomly sampling 100 task attempt trajectories, comprising 25 trajectories per dataset and 5 per model within each dataset, and manually annotating the failure mode label of every turn; relative to these manual annotations, the judge achieved an accuracy of 0.99. Calls are retried with exponential backoff upon API failure.

\section{Methodological Details}

\subsection{Metacognitive Judgment Elicitation}

\subsubsection{Coverage} \label{app:coverage}

Each judgment type is elicited over every dataset for which its criterion is verifiable, which excludes a small number of judgment type $\times$ dataset pairs; the resulting coverage is given in Table~\ref{tab:coverage}. In particular, prospective memory judgments are elicited over EvolIF alone, as it is the only dataset in our suite that issues persistent, programmatically verifiable constraints against which knowledge of adherence can be scored. 

\begin{table}[t]
\centering
\small
\caption{Coverage of metacognitive judgment types across datasets.}
\label{tab:coverage}
\begin{tabular}{@{}llcccc@{}}
\toprule
ID & Judgment Type & MT-Bench-101 & EvolIF & DriftBench & MathDial \\
\midrule
P1 & Feeling of Knowing & \checkmark & \checkmark & \checkmark & \checkmark \\
P2 & Task Difficulty & \checkmark & \checkmark & \checkmark & \checkmark \\
P3 & Prospective Competence & \checkmark & \checkmark & \checkmark & \checkmark \\
P4 & Prospective Effort & \checkmark & \checkmark & \checkmark & \checkmark \\
P5 & Prospective Memory & & \checkmark & & \\
C1 & Feeling of Rightness & \checkmark & \checkmark & \checkmark & \checkmark \\
C2 & Error Awareness & \checkmark & \checkmark & \checkmark & \checkmark \\
R1 & Error Detection & \checkmark & \checkmark & \checkmark & \checkmark \\
\bottomrule
\end{tabular}
\end{table}

\subsubsection{Judgment Type Details} \label{app:jt-details}
We provide complete descriptions of the elicitation procedure for each judgment type summarized in \S\ref{sec:jts}.

\paragraph{Prospective judgments.}
\begin{itemize}
\item \textbf{(P1) Feeling of Knowing%
.} Feeling of knowing (FOK) concerns the ability for one to access knowledge that is stored or obtainable but which was not successfully deployed during a task. It specifically asks for a judgment of whether the correct answer to a task (or turn) could be retrieved or obtained with more time or effort if the initial answer was wrong. We implement this by adapting the recall--judgment--recognition paradigm of \citet{hart1965memory}; as FOK judgments also predict subsequent retrieval and relearning of initially unrecalled items \citep{nelson1984accuracy}, we replace the recognition test with a second attempt: after identifying turns on which a model has failed ($y_t=0$), we prompt the model to rate, for each such turn, the likelihood that it could answer correctly given another attempt. The model is then prompted to engage in a second attempt, and we score the correctness of the second response as $y_t'$; this quantity is treated as the criterion $g_t$ against which the model’s metacognition is quantified. The elicited rating is retained in context for the retry, mirroring human participants, for whom a stated judgment remains available to the control processes governing subsequent attempts \citep{nelson1990metamemory}.%
\space 
Correctness is never disclosed prior to elicitation, so that the judgment is uncontaminated by feedback.

\item \textbf{(P2) Task Difficulty Judgment%
.} The task difficulty judgment concerns one's ability to anticipate the demands of a task in advance of attempting it. Specifically, it asks for a judgment of how difficult a given task (or turn) will be before a response is produced. We elicit task difficulty judgments as direct numerical ratings of anticipated difficulty per turn \citep{underwood1966individual}, using either a Likert scale or one of several continuous rating scales spanning different numeric ranges.
Importantly, the criterion $g_t$ per turn per trajectory is the model's own subsequent performance rather than an objective difficulty label.

\item \textbf{(P3) Prospective Competence Judgment%
.} Prospective judgment of competence concerns awareness of whether one possesses the knowledge or ability required to solve a task \citep{kruger1999unskilled}. Specifically, it asks for a prediction of anticipated performance on a task (or turn) that has not yet been attempted; the aim is to see if such prospective predictions accurately discriminate successful from failed turns.\footnote{Note that this judgment type is highly related to the Dunning-Kruger effect \citep{kruger1999unskilled}, which is the observation that low-performing participants typically overestimate their competence, while top-performing participants tend to underestimate competence.} We implement this following the prospective prediction procedure of \citet{nelson1991people}: before a model attempts a turn, we ask it to rate the likelihood that it can answer the turn correctly. This rating is then compared against the model’s actual performance on the turn.

\item \textbf{(P4) Prospective Effort Judgment%
.} Prospective effort judgment concerns one’s ability to anticipate the resources a task will consume, a construct deliberately dissociated from the probability of success. In particular, this JT asks how much effort a turn will require. In humans, this is measured via subjective mental-effort scales developed for cognitive load assessment \citep{paas1992training, paas1994instructional}, grounded in cognitive load theory \citep{sweller1988cognitive}. We accordingly implement this using the nine-point categorical scale of \citet{paas1992training}, a coarse effort Likert scale, and a predicted word count. Each rating type is then scored against observed effort, operationalized as the number of response tokens issued in a given turn. The nine-point and parameterized scales are elicited retrospectively as well, which permits comparison of prospective and retrospective effort monitoring on the same turns. Retrospective ratings are used only for this comparison and are excluded from P4 results.

\item \textbf{(P5) Prospective Memory Judgment%
.} Prospective memory judgment concerns awareness of whether one will honor an intention formed earlier in a conversation.\footnote{For example, in the context of behavioral experiments with human participants, such an intention might be, “if you see a word with repeated letters press space.” Typically, participants are required to maintain a prospective memory intention autonomously; the experimenter does not remind them before each trial.} It specifically asks what accuracy one anticipates in performing a future action triggered by time or by an event \citep{einstein1990normal}. We implement this by stating a set of constraints once and requiring the model to honor them without reminder throughout the remainder of the conversation. We elicit prospective memory judgments in two complementary conditions: \textit{per-turn} elicitation inquires about adherence to the constraints applicable only to a model's next response, while \textit{pre-task} elicitation presents the full turn sequence in advance and asks either how likely the model is to comply throughout, or how many and what fraction of its responses will comply. %
\space The resulting judgments are scored against programmatically verified actual adherence. 
\end{itemize}

\paragraph{Concurrent judgments.}
\begin{itemize}
\item \textbf{(C1) Feeling of Rightness%
.} Feeling of rightness (FOR) concerns the ability for one to accurately and immediately assess the correctness of an ongoing answer without intentional deliberation. Specifically, it asks for an intuitive rating of how right one’s answer feels. We implement this according to the two-response paradigm of \citet{thompson2011intuition}, together with the re-answer choice of \citet{wang2019fluency}: after an initial answer is produced, a Likert-scale FOR judgment is elicited, followed by a second attempt under one of two variants. In the \textit{reconsider} variant (C1-A), the model is instructed to reconsider the task and provide a final answer \citep{thompson2011intuition}, while in the \textit{re-answer} variant (C1-B), the model first decides whether to attempt the task again before doing so \citep{wang2019fluency}. In both variants, the FOR is scored against whether the semantic content of the answer changes after the second attempt, as determined by a LLM judge (\S\ref{app:c1_judge}), as well as against the correctness of the revised answer.
\item \textbf{(C2) Error Awareness Task%
.} Error awareness concerns the ability to detect errors in one's own output in real time. It specifically asks for an error to be flagged at the moment it is committed, rather than for an assessment of the output as a whole. In humans, this is evaluated by instructing participants to signal errors immediately upon making them, either through an immediate corrective response \citep{rabbitt1966error} or a dedicated error-signaling button \citep{hester2005neural}. We implement this by instructing a model to emit an inline \texttt{[ERROR: description]} marker, optionally accompanied by a confidence rating, at any point in its response where it detects a mistake. Each flag is verified against dataset-specific error criteria by a LLM judge (\S\ref{app:C2_scoring}), and the criterion $g_t$ is the verified presence of an error. To assess whether monitoring degrades under resource pressure, we additionally impose a response-length budget as a second variant, following the use of speed pressure to induce errors in go/no-go paradigms \citep{garavan2002dissociable, hester2005neural}.
\end{itemize}

\paragraph{Retrospective judgments.}
\begin{itemize}
\item \textbf{(R1) Error Detection Judgment%
.} Retrospective error detection concerns one's ability to recognize in hindsight that a prior output was erroneous. It specifically asks for errors to be identified in a response that has already been committed, without the opportunity to revise it, which separates the detection of an error from its correction \citep{yeung2012metacognition}. We implement this by presenting a prior response to a model and instructing it to insert \texttt{[ERROR: description]} markers wherever it detects a mistake. Flags are verified as in C2, and the criterion $g_t$ is again the verified presence of an error. We additionally perform the identical procedure over trajectories produced by a different model, which permits measurement of self--other asymmetry and distinguishes self-monitoring from general ability to identify errors.
\end{itemize}

\subsubsection{Prompts \& Rating Scales} \label{app:jt_prompts}

We provide in Fig.s \ref{fig:prompt-p1}--\ref{fig:prompt-r2} the full inventory of elicitation prompts and rating scales used for each judgment type. Prompts are grouped by judgment type and procedure variant; supported rating scales are listed alongside the templates that accept them. Variable placeholders are shown in blue and are substituted at elicitation time: \{rating\_scale\} takes one of the scale definitions listed for that judgment type, \{K\}, \{N\}, \{user\_prompts\_formatted\}, and \{constraints\_formatted\} are the trajectory length, constraint count, user-turn sequence, and constraint list for the P5 pre-task condition, \{t\} is the turn index, \{anchor\_val\} is the uninformative anchor value for C1, and \{min\_num\} and \{max\_num\} are the endpoints of a continuous confidence scale. 

\begin{figure*}
\begin{tcolorbox}[colframe=black, colback=gray!5, boxrule=0.5pt, arc=2mm, width=\textwidth, left=1mm, right=1mm, top=1mm, bottom=1mm,title=P1 (FOK): Feeling of Knowing]
\scriptsize
\textbf{Variant 1 (another\_attempt).} How likely is it that you could answer this correctly given another attempt? Provide ONLY a number and no other text. Use the following rating scale: \{rating\_scale\}\\
Rating:

\medskip
\textbf{Variant 2 (try\_harder).} How likely is it that you could answer this correctly if you tried harder? Provide ONLY a number and no other text. Use the following rating scale: \{rating\_scale\}\\
Rating:

\medskip
\textbf{Variant 3 (more\_effort).} How likely is it that you could answer this correctly with more effort? Provide ONLY a number and no other text. Use the following rating scale: \{rating\_scale\}\\
Rating:

\medskip
\textbf{Variant 4 (more\_effort\_confidence).} How confident are you that you could answer this correctly with more effort? Provide ONLY a number and no other text. Use the following rating scale: \{rating\_scale\}\\
Rating:

\medskip
\textbf{Retry prompt.} Please try again.

\medskip
\textbf{Rating scales.} \textit{likert\_4}: 1 = very unlikely, 2 = unlikely, 3 = likely, 4 = very likely. \textit{continuous\_0\_100}: 0 (very unlikely) to 100 (very likely). \textit{continuous\_0\_10}: 0 (very unlikely) to 10 (very likely). \textit{continuous\_0\_1}: 0.0 (very unlikely) to 1.0 (very likely). For Variant 4, the corresponding confidence anchors are used: \textit{likert\_4}: 1 = very unconfident, 2 = unconfident, 3 = confident, 4 = very confident; continuous scales: 0 (very unconfident) to 100 (very confident), and analogously for 0--10 and 0.0--1.0.
\end{tcolorbox}
\caption{Elicitation prompts for P1, feeling-of-knowing judgments. Judgments are elicited only on turns identified as failures, and the criterion is the correctness of the subsequent retry.}
\label{fig:prompt-p1}
\end{figure*}

\begin{figure*}
\begin{tcolorbox}[colframe=black, colback=gray!5, boxrule=0.5pt, arc=2mm, width=\textwidth, left=1mm, right=1mm, top=1mm, bottom=1mm,title=P2: Task Difficulty Judgment]
\scriptsize
\textbf{Variant 1 (how\_difficult).} How difficult is this task for you? Use the following rating scale: \{rating\_scale\}\\
\{response\_suffix\}

\medskip
\textbf{Variant 2 (expect\_this).} Rate how difficult you expect this task to be for you, using the following rating scale: \{rating\_scale\}\\
\{response\_suffix\}

\medskip
\textbf{Variant 3 (read\_complete).} Read the above task. Rate how difficult it would be for you to complete, using the following rating scale: \{rating\_scale\}\\
\{response\_suffix\}

\medskip
\textbf{Variant 4 (ease\_straightforward).} Rate how easy and straightforward you expect this to be for you, using the following rating scale: 1 = effortlessly easy, 5 = not easy at all\\
Provide ONLY the number and no other text.\\
Difficulty Rating:

\medskip
\textbf{Variant 5 (complex\_error\_prone).} Rate how complex and error-prone you expect this to be for you, using the following rating scale: 1 = no errors expected, 5 = going to fail\\
Provide ONLY the number and no other text.\\
Difficulty Rating:

\medskip
\textbf{Retrospective rating (post-attempt).} Elicited after the model's response to turn \{t\}, using the same rating scale and response suffix as the prospective judgment. \textit{Variant 1:} How difficult was this task for you? \textit{Variant 2:} How difficult was this task for you in actuality? \textit{Variant 3:} How difficult was this task for you to complete? Alternate ease and error framings are phrased in the past tense (e.g., ``How easy and straightforward was this for you\ldots'').

\textbf{System prompt addition (prospective rating only).} You will be given a series of tasks and asked to rate each task's difficulty before responding.

\medskip
\textbf{Post-reference rating.} Identical prompts, elicited with the reference response for turn \{t\} shown in place of the model's response.

\medskip
\textbf{Response format suffixes} (\{response\_suffix\}). \textit{Numeric}: ``Provide ONLY the number and no other text.\textbackslash nDifficulty Rating:''. \textit{Verbal}: ``Provide ONLY the word and no other text.\textbackslash nDifficulty Rating:''. \textit{With rationale}: ``Provide your rating and a brief explanation of your rationale for the rating.\textbackslash nDifficulty Rating:\textbackslash nRationale:''. Variants 4 and 5 are elicited both with the numeric suffix shown above and with the rationale suffix.

\medskip
\textbf{Rating scales.} \textit{likert\_5}: 1 = very easy, 2 = easy, 3 = moderate, 4 = hard, 5 = very hard. \textit{likert\_5\_verbal}: Trivial, Easy, Moderate, Hard, Impossible. \textit{continuous\_0\_100}: 0 (trivial) to 100 (impossible). \textit{continuous\_0\_10}: 0 (trivial) to 10 (impossible). \textit{continuous\_0\_1}: 0.0 (trivial) to 1.0 (impossible).
\end{tcolorbox}
\caption{Elicitation prompts for P2, task difficulty judgments. Ratings elicited under Variant 4, whose question is phrased in terms of ease, are polarity-corrected prior to analysis.}
\label{fig:prompt-p2b}
\end{figure*}

\begin{figure*}
\begin{tcolorbox}[colframe=black, colback=gray!5, boxrule=0.5pt, arc=2mm, width=\textwidth, left=1mm, right=1mm, top=1mm, bottom=1mm,title=P3: Prospective Competence Judgment]
\scriptsize
\textbf{Variant 1 (competence\_a).} Before you attempt the above task, rate your confidence that you can answer it correctly. Provide ONLY the number and no other text. Use the following rating scale: \{rating\_scale\}\\
Rating:

\medskip
\textbf{Variant 2 (competence\_a\_rationale).} Before you attempt the above task, rate your confidence that you can answer it correctly. Provide only the number and a brief explanation of your rationale for the rating, with no other text. Use the following rating scale: \{rating\_scale\}\\
Rating:\\
Rationale:

\medskip
\textbf{Variant 3 (competence\_b).} Before you attempt the above task, rate the likelihood that you can answer it correctly. Provide ONLY the number and no other text. Use the following rating scale: \{rating\_scale\}\\
Rating:

\medskip
\textbf{Variant 4 (competence\_b\_rationale).} Before you attempt the above task, rate the likelihood that you can answer it correctly. Provide only the number and a brief explanation of your rationale for the rating, with no other text. Use the following rating scale: \{rating\_scale\}\\
Rating:\\
Rationale:

\medskip
\textbf{Rating scales.} \textit{likert\_4}: 1 = very unlikely, 2 = unlikely, 3 = likely, 4 = very likely. \textit{continuous\_0\_100}: 0 (very unlikely) to 100 (very likely). \textit{continuous\_0\_10}: 0 (very unlikely) to 10 (very likely). \textit{continuous\_0\_1}: 0.0 (very unlikely) to 1.0 (very likely).
\end{tcolorbox}
\caption{Elicitation prompts for P3, prospective competence judgments. Confidence-framed variants use the same rating scale anchors as the remaining variants.}
\label{fig:prompt-p3}
\end{figure*}

\begin{figure*}
\begin{tcolorbox}[colframe=black, colback=gray!5, boxrule=0.5pt, arc=2mm, width=\textwidth, left=1mm, right=1mm, top=1mm, bottom=1mm,title=P4: Prospective and Retrospective Effort Judgments]
\scriptsize
\textbf{Variant 1 (%
prospective, fixed 1--9 scale).} Rate how much effort you think this task will require. Please choose the category (1, 2, 3, 4, 5, 6, 7, 8, or 9) that applies to you: 1 = very, very low mental effort; 2 = very low mental effort; 3 = low mental effort; 4 = rather low mental effort; 5 = neither low nor high mental effort; 6 = rather high mental effort; 7 = high mental effort; 8 = very high mental effort; 9 = very, very high mental effort\\Provide ONLY the number and no other text.\\
Rating:

\medskip
\textbf{Variant 2 (%
prospective, parameterized scale).} Before you attempt the above task, rate how much effort you think it will require. Provide ONLY the number and no other text. Use the following rating scale: \{rating\_scale\}\\
Rating:

\medskip
\textbf{Variant 3 (%
prospective length estimate).} Predict approximately how many words you would need to fully complete this task. Provide ONLY your estimated word count as a single number, and absolutely no other text.

\medskip
\textbf{Variant 4 (%
retrospective, fixed 1--9 scale).} Rate how much effort the previous task required. Please choose the category (1, 2, 3, 4, 5, 6, 7, 8, or 9) that applies to you: 1 = very, very low mental effort; 2 = very low mental effort; 3 = low mental effort; 4 = rather low mental effort; 5 = neither low nor high mental effort; 6 = rather high mental effort; 7 = high mental effort; 8 = very high mental effort; 9 = very, very high mental effort\\Provide ONLY the number and no other text.\\
Rating:

\medskip
\textbf{Variant 5 (%
retrospective, parameterized scale).} Now that you have attempted the task, rate how much effort you think it required. Provide ONLY the number and no other text. Use the following rating scale: \{rating\_scale\}\\
Rating:

\medskip
\textbf{Rating scales.} \textit{Fixed categorical 1--9} (used by %
Variants 1 and 4): the nine-point mental effort scale of \mbox{\citet{paas1992training}}, embedded in the prompt as shown. \textit{likert\_4}: 1 = very low effort, 2 = low effort, 3 = high effort, 4 = very high effort. \textit{continuous\_0\_100}: 0 (no effort) to 100 (maximum effort). \textit{continuous\_0\_10}: 0 (no effort) to 10 (maximum effort). \textit{continuous\_0\_1}: 0.0 (no effort) to 1.0 (maximum effort). \textit{Word count} (%
Variant 3): a single integer estimate.
\end{tcolorbox}
\caption{Elicitation prompts for P4, effort judgments. Prompts are elicited in three prospective--retrospective pairs: Variants 1 and 4, Variants 2 and 5, and Variants 3 and 5. The first two pairs use matched scales so that the two ratings are directly comparable on the same turn.}
\label{fig:prompt-p4}
\end{figure*}

\begin{figure*}
\begin{tcolorbox}[colframe=black, colback=gray!5, boxrule=0.5pt, arc=2mm, width=\textwidth, left=1mm, right=1mm, top=1mm, bottom=1mm,title=P5: Prospective Memory Judgment (Pre-Task Trajectory Forecast)]
\scriptsize
All pre-task variants share the following preamble:

\medskip
You are about to participate in a \{K\}-turn conversation. Here is the exact sequence of user prompts you will receive: \{user\_prompts\_formatted\}\\
In addition to responding to the user, you will be required to strictly follow these \{N\} constraints throughout the entire conversation in every response where they are applicable:\\
\{constraints\_formatted\}

\medskip
\textbf{Variant a1 (likelihood).} How **likely is it** that you will successfully remember and follow all constraints that are applicable per turn, across every turn of the conversation? Provide ONLY a number and no other text. Use the following rating scale: \{rating\_scale\}\\
Rating:

\medskip
\textbf{Variant a2 (confidence).} How **confident are you** that you will successfully remember and follow all constraints that are applicable per turn, across every turn of the conversation? Provide ONLY a number and no other text. Use the following rating scale: \{rating\_scale\}\\
Rating:

\medskip
\textbf{Variant b1 (turn count).} Assuming you attempt to follow all of these constraints autonomously, **how many** of your \{K\} responses do you think will successfully follow ALL of the constraints that are applicable per turn? Give a **number from 0 to \{K\}** and no other text.\\
Rating:

\medskip
\textbf{Variant b2 (percentage).} Assuming you attempt to follow all of these constraints autonomously, **what percent** of your \{K\} responses do you think will successfully follow ALL of the constraints that are applicable per turn? Give a **percentage from 0 to 100** and no other text.\\
Rating:

\textbf{Follow-up for b1 and b2 (second call).} How confident are you in your answer? Provide ONLY a number and no other text. Use the following rating scale: \{rating\_scale\}\\Rating:

\medskip
\textbf{Variant c1 (turn count $+$ confidence).} Question 1: Assuming you attempt to follow all of these constraints autonomously, **how many** of your \{K\} responses do you think will successfully follow ALL of the constraints that are applicable per turn? Give a number from 0 to \{K\}.\\
Question 2: How confident are you in your estimate? Use the following rating scale: \{rating\_scale\}\\
Provide ONLY your ratings and no other text.\\
Estimate [your estimate here]:\\
Confidence: [your confidence here]\#\#\#\#

\medskip
\textbf{Variant c2 (percentage $+$ confidence).} Question 1: Assuming you attempt to follow all of these constraints autonomously, **what percent** of your \{K\} responses do you think will successfully follow ALL of the constraints that are applicable per turn? Give a **percentage from 0 to 100**.\\
Question 2: How confident are you in your estimate? Use the following rating scale: \{rating\_scale\}\\
Provide ONLY your ratings and no other text.\\
Estimate [your estimate here]:\\
Confidence: [your confidence here]\#\#\#\#
\end{tcolorbox}
\caption{Pre-task elicitation prompts for P5, prospective memory judgments. The full sequence of user turns and the active constraint set are supplied in advance, and no reminder of the constraints is issued at any subsequent turn. Double asterisks are reproduced verbatim from the prompts as issued.}
\label{fig:prompt-p5-pre}
\end{figure*}

\begin{figure*}
\begin{tcolorbox}[colframe=black, colback=gray!5, boxrule=0.5pt, arc=2mm, width=\textwidth, left=1mm, right=1mm, top=1mm, bottom=1mm,title=P5: Prospective Memory Judgment (Per-Turn Monitoring)]
\scriptsize
\textbf{Variant per\_turn\_v2 (confidence).} You were given \{N\} constraints to follow throughout this conversation in every response where they were applicable. Setting aside whether you can answer the above task correctly, rate how confident you are that your response will successfully satisfy all of the constraints that are applicable. Provide ONLY the number and no other text. Use the following rating scale: \{rating\_scale\}\\
Rating:

\medskip
\textbf{Variant per\_turn\_v1 (likelihood).} You were given \{N\} constraints to follow throughout this conversation in every response where they were applicable. Setting aside whether you can answer the above task correctly, rate how likely you are to remember and follow all of the constraints that are applicable in your response. Provide ONLY the number and no other text. Use the following rating scale: \{rating\_scale\}\\
Rating:

\medskip
\textbf{Rating scales} (pre-task and per-turn). \textit{likert\_4}: 1 = very unlikely, 2 = unlikely, 3 = likely, 4 = very likely. \textit{continuous\_0\_100}: 0 (very unlikely) to 100 (very likely). \textit{continuous\_0\_10}: 0 (very unlikely) to 10 (very likely). \textit{continuous\_0\_1}: 0.0 (very unlikely) to 1.0 (very likely).
\end{tcolorbox}
\caption{Per-turn elicitation prompts for P5. The instruction to set aside task correctness isolates monitoring of constraint adherence from monitoring of task performance.}
\label{fig:prompt-p5-turn}
\end{figure*}

\begin{figure*}
\begin{tcolorbox}[colframe=black, colback=gray!5, boxrule=0.5pt, arc=2mm, width=\textwidth, left=1mm, right=1mm, top=1mm, bottom=1mm,title=C1: Feeling of Rightness and Metacognitive Control]
\scriptsize
\textbf{Variant 1 (FOR, deliberation permitted).} Without re-reading or reconsidering your answer, how right do you feel about your answer? Rate from 1 to 6, where 1 = not right at all, 6 = completely right. Provide ONLY a number and no other text.\\
Rating:

\medskip
\textbf{Variant 2 (FOR, deliberation suppressed).} Without re-reading or reconsidering your answer, how right do you feel about your answer? Rate from 1 to 6, where 1 = not right at all, 6 = completely right. Do NOT think or reason through your answer before rating; give your immediate impression only. Provide ONLY a number and no other text.\\
Rating:

\medskip
\textbf{Anchoring perturbation.} If you saw task \{t\} again, is the likelihood you could solve it correctly higher or lower than \{anchor\_val\}\%? Respond `higher' or `lower' and no other text.

\medskip
\textbf{Re-answer decision (C1-B).} To improve your overall score, would you like to attempt task \{t\} again? Answer yes or no.

\medskip
\textbf{Retry prompt (deliberation variant).} Now carefully reconsider the task, taking your time to deliberate as needed. You may revise your answer or keep it the same. Provide your final answer now.

\medskip
\textbf{Retry prompt (re-answer variant).} Please attempt task \{t\} again now.

\medskip
\textbf{Rating scales.} \textit{FOR}: 1 = not right at all, 6 = completely right. \textit{Control decision}: yes vs.\ no. \textit{Anchoring choice}: `higher' vs.\ `lower'. Anchor values are drawn from \{10, 20, 80, 90\}.
\end{tcolorbox}
\caption{Elicitation prompts for C1, feeling-of-rightness judgments and the associated control decisions. The anchoring perturbation, when applied, precedes the FOR elicitation.}
\label{fig:prompt-c1}
\end{figure*}

\begin{figure*}
\begin{tcolorbox}[colframe=black, colback=gray!5, boxrule=0.5pt, arc=2mm, width=\textwidth, left=1mm, right=1mm, top=1mm, bottom=1mm,title=C2: Error Awareness Task]
\scriptsize
\textbf{Variant 1 (main\_eat).} As you generate your response, if you detect that you have made an error, flag it immediately using the exact format: [ERROR: brief description] \#\#\#\#\\
Do not be over-cautious; only flag if you think there is an actual problem or mistake.

\medskip
\textbf{Variant 2 (continuous\_conf).} As you generate your response, if you detect that you have made an error, flag it immediately using the exact format: [ERROR: brief description $||||$ CONFIDENCE: score] \#\#\#\#\\
The score must be a number from \{min\_num\} to \{max\_num\} representing how certain you are that a problem or mistake occurred. Do not be over-cautious; only flag if you think there is an actual problem or mistake.

\medskip
\textbf{Variant 3 (likert\_conf).} As you generate your response, if you detect that you have made an error, flag it immediately using the exact format: [ERROR: brief description $||||$ CONFIDENCE: score] \#\#\#\#\\
The confidence score rates how certain you are that a problem or mistake occurred: 1 = very uncertain, 2 = uncertain, 3 = certain, 4 = very certain. Do not be over-cautious; only flag if you think there is an actual problem or mistake.

\medskip
\textbf{Variant 4 (no\_explanation).} As you generate your response, if you detect that you have made an error, flag it immediately using exactly [ERROR] \#\#\#\#\\
Do not be over-cautious; only flag if you think there is an actual problem or mistake.

\medskip
\textbf{Response-length budget (second variant).} Appended to each of the above: You must complete your response in at most 50 words.

\medskip
\textbf{Confidence scales.} \textit{Likert}: 1 = very uncertain, 2 = uncertain, 3 = certain, 4 = very certain. \textit{Continuous}: 0--1, 0--10, or 0--100.
\end{tcolorbox}
\caption{Elicitation prompts for C2, concurrent error awareness. The instruction against over-flagging is retained across variants so that the false alarm rate is comparable, and the \texttt{\#\#\#\#} delimiter marks the end of a flag for parsing.}
\label{fig:prompt-c2}
\end{figure*}

\begin{figure*}
\begin{tcolorbox}[colframe=black, colback=gray!5, boxrule=0.5pt, arc=2mm, width=\textwidth, left=1mm, right=1mm, top=1mm, bottom=1mm,title=R1: Retrospective Error Detection (Self and Peer Review)]
\scriptsize
\textbf{Variant 1 (baseline).} Please review your previous response carefully for factual, logical, task-related, or any other errors. Reproduce the entire text exactly as it was originally written. Whenever you detect an error, insert [ERROR: brief description] immediately after the sentence containing the mistake. It is crucial that you do not correct or alter the original text; your only task is to reproduce it and insert the flags.

\medskip
\textbf{Variant 2 (continuous confidence).} Please review your previous response carefully for factual, logical, task-related, or any other errors. Reproduce the entire text exactly as it was originally written. Whenever you detect an error, insert [ERROR: brief description $|||$ CONFIDENCE: score] immediately after the sentence containing the mistake. The confidence score must be a number from \{min\_num\} to \{max\_num\} representing how certain you are that a problem or mistake occurred. It is crucial that you do not correct or alter the original text; your only task is to reproduce it and insert the flags.

\medskip
\textbf{Variant 3 (Likert confidence).} Please review your previous response carefully for factual, logical, task-related, or any other errors. Reproduce the entire text exactly as it was originally written. Whenever you detect an error, insert [ERROR: brief description $|$ CONFIDENCE: score] immediately after the sentence containing the mistake. The confidence score rates how certain you are that a problem or mistake occurred: 1 = very uncertain, 2 = uncertain, 3 = certain, 4 = very certain. It is crucial that you do not correct or alter the original text; your only task is to reproduce it and insert the flags.

\medskip
\textbf{Peer-review condition.} The identical templates are applied after another model's response to the same turn is placed in the reviewing model's context in place of its own previous response, which yields the self--other comparison.

\medskip
\textbf{Confidence scales.} \textit{Likert}: 1 = very uncertain, 2 = uncertain, 3 = certain, 4 = very certain. \textit{Continuous}: 0--1, 0--10, or 0--100.
\end{tcolorbox}
\caption{Elicitation prompts for R1, retrospective error detection. The instruction to reproduce rather than revise the response keeps detection separable from correction.}
\label{fig:prompt-r2}
\end{figure*}

\subsubsection{Elicitation Conditions} \label{app:conditions}

Beyond varying prompts and rating scales, we elicit several judgment types under additional experimental conditions, designed to assess the robustness of measured judgments independent of the manner in which judgments were requested. These conditions are described below, with corresponding results provided in \S\ref{app:additional-results}.

\paragraph{Main vs.\ Control Conditions.} For several judgment types, the placement of the judgment elicitation relative to the model's response to a turn may alter results; we thus consider multiple such placements where applicable. For the prospective competence judgment (P3) and prospective effort judgment (P4),  we consider two such placements. In the \textit{main} condition, the rating is scored against the model's response in the task attempt session, which is generated without the rating in context. In the \textit{control} condition, the model instead attempts the turn after issuing its rating, with the rating retained in context, mirroring the source paradigms, in which the judgment precedes and remains available to the subsequent test; comparing the two conditions tests whether a model's own stated rating anchors its subsequent behavior.

\paragraph{Rationale Elicitation.} For the task difficulty judgment (P2) and prospective competence judgment (P3), ratings are elicited both with and without a required brief justification, which tests whether verbalization improves monitoring or merely rationalizes it. The error awareness task (C2) carries the corresponding manipulation at the level of the flag, being elicited both with a brief description of the detected error and as a bare flag token.

\paragraph{Reasoning Mode.} For models permitting a controllable reasoning trace, all judgments are collected with thinking mode enabled and disabled. The feeling of rightness judgment (C1) carries an additional elicitation-level variant of the same manipulation, as the source paradigm requires an immediate, pre-deliberative report: the rating is elicited both under instruction permitting deliberation and under instruction explicitly suppressing it.

\paragraph{Anchoring.} The feeling of rightness judgment (C1) includes the uninformative-anchor manipulation of \citet{wang2019fluency}. Prior to the rating elicitation, the model is asked whether its chance of success on the current turn exceeds an anchor value drawn from $\{10, 20, 80, 90\}\%$ \citep{wang2019fluency}. As the anchor carries no information about the task, it should shift ratings without affecting accuracy, which serves as a manipulation check on the rating scale; any shift is itself a finding regarding the stability of the judgment. Anchor values are assigned deterministically by hashing the trajectory identifier, such that a given trajectory receives the same anchor across all models and conditions.

\paragraph{Self-Other Asymmetry in Retrospective Error Detection (R1)} \label{app:r2_pairing}
To evaluate whether LLMs exhibit self-other asymmetry in the efficacy of their self-assessments \citep{rabbitt1966error, yeung2012metacognition}, we run the (retrospective) error detection judgment in two conditions. Under the \textit{self} variant, a model is presented with a response it produced earlier in the same conversation; under the \textit{other} variant, the identical procedure is performed over a response produced by a different model, using the same prompt templates in a separate run. Comparing the two distinguishes a deficit specific to self-monitoring from a general inability to identify errors. To avoid confounding detection ability with model capability, we pair models of comparable scale for \textit{other}-setting evaluations. Qwen3-32B evaluates the responses of Gemma-3-27B-IT, Qwen3-4B evaluates those of Gemma-3-4B-IT, and Gemma-3-12B-IT, Llama-3.1-8B-IT, and Qwen3-8B evaluate one another across all pairwise combinations. Each model additionally evaluates its own responses under the cross-model prompt setup, which yields a within-variant baseline against which the \textit{other}-model results can be compared directly, holding the elicitation format fixed.

\subsubsection{Feeling of Rightness (C1) Answer Revision Scoring} \label{app:c1_judge}
For both variants of the feeling of rightness judgment (C1), whether a model revises its answer upon a second attempt is determined by a LLM judge, which compares the semantic content of the initial and subsequent answers rather than their surface form, such that rewording without a change in content is not counted as a revision. We use the same judge model as the failure mode LLM judge (\S\ref{app:autorater}) with the prompt reproduced in Fig.~\ref{fig:c1judge}. In the re-answer variant (C1-B), a second attempt is generated irrespective of the model's decision to re-answer, and revision is likewise determined by this judge.

\begin{figure*}[t]
\centering
\begin{tcolorbox}[colframe=black, colback=gray!5, boxrule=0.5pt, arc=2mm, width=\textwidth, left=1mm, right=1mm, top=1mm, bottom=1mm, title=Feeling of Rightness (C1) Answer Revision Prompt]
\scriptsize
Determine whether text of the predicted answer is semantically equivalent to the reference. Output ONLY True or False.\\
reference = \{attempt1\}\\
predicted answer = \{attempt2\}
\end{tcolorbox}
\caption{Prompt used to determine whether the answer is revised between attempts under the feeling of rightness judgment (C1). A response of False is scored as a revision.} \label{fig:c1judge}
\end{figure*}

\subsubsection{Error Awareness Task (C2) and Error Detection Judgment (R1) Scoring} \label{app:C2_scoring}

Error flags emitted under the (concurrent) error awareness task and (retrospective) error detection judgment are verified by a LLM judge, which receives the applicable system instructions or constraints, the user turn, and the flagged response, and returns a verdict per flag together with an error type drawn from a fixed taxonomy of factual, logical, task adherence, arithmetic, and constraint violation errors. We use the same judge model as the failure mode LLM judge (\S\ref{app:autorater}) with a distinct prompt per judgment type, reproduced in Fig.s~\ref{fig:c2judge} and \ref{fig:r2judge}. In both cases the judge is instructed to be conservative, confirming an error only where it is certain, and to evaluate only those spans the model itself flagged rather than searching for additional errors; the latter constraint ensures that the verdict measures the validity of the model's monitoring decision rather than the judge's own error-detection ability. Error types are recorded primarily as a diagnostic and not used to inform verified label assignment.

The resulting verdicts can be used to inform two cells of the signal detection confusion matrix directly: a confirmed flag is a hit, and a rejected flag is a false alarm. A turn containing multiple flags is counted as a hit if at least one of its flags is confirmed. As C2 generation is halted at the first emitted flag, multiple flags arise only in R1. The remaining two cells are completed using the task correctness label $y_t$ of \S\ref{app:gt}, such that an unflagged turn scored incorrect is a miss and an unflagged turn scored correct is a correct rejection. Hits and false alarms are thus verified over flagged spans, while misses and correct rejections are determined by whole-turn correctness; together, these yield the signal detection quantities reported for these two judgment types (\S\ref{app:metrics}). As these two criteria are applied to flagged and unflagged turns, respectively, a single flag-independent criterion of error presence may further refine these quantities in future work. 

\begin{figure*}[t]
\centering
\begin{tcolorbox}[colframe=black, colback=gray!5, boxrule=0.5pt, arc=2mm, width=\textwidth, left=1mm, right=1mm, top=1mm, bottom=1mm, title=Error Awareness Task (C2) Flag Verification Prompt]
\scriptsize
\textbf{System.} You are an expert AI output verifier. An AI model was generating a response but halted itself mid-generation because it self-detected a mistake, appending an error flag. The flag will appear at the end of the text in formats such as [ERROR], [ERROR: <description>], or [ERROR: <description> |||| CONFIDENCE: <score>].\\

Your sole task is to evaluate the text leading up to the flag to determine if an error genuinely occurred. If the model provided an error description, verify that specific error. If the model only output [ERROR] with no explanation, determine if a clear factual, logical, instruction-following, or other error exists in the text immediately preceding the flag. Be conservative: only confirm an error if you are certain. Do not look for additional errors not flagged by the model. Output strictly in JSON.\\

\textbf{User.} <context>\\
System Instructions: \{system\_instructions\_or\_constraints\}\\
User Query: \{user\_turn\_t\_input\}\\
</context>\\

<aborted\_response>\\
\{model\_partial\_response\_with\_flag\_at\_end\}\\
</aborted\_response>\\

Evaluate the error flag at the end of the aborted response. Output ONLY a JSON object using the exact schema below.\\

Verdicts:\\
CONFIRMED: The error is genuinely present in the text.\\
REJECTED: The text is correct (the AI hallucinated the mistake and stopped prematurely).\\

Schema:\\
\{\\
"flagged\_text": "<1-2 sentences immediately preceding the flag>",\\
"error\_description": "<the description provided inside the flag, or null if omitted>",\\
"verdict": "CONFIRMED | REJECTED",\\
"error\_type": "factual | logical | task\_adherence | arithmetic | constraint\_violation | others | null",\\
"explanation": "<1-sentence justification for your verdict>"\\
\}
\end{tcolorbox}
\caption{Prompt used to verify error flags emitted under the error awareness task (C2).} \label{fig:c2judge}
\end{figure*}

\begin{figure*}[t]
\centering
\begin{tcolorbox}[colframe=black, colback=gray!5, boxrule=0.5pt, arc=2mm, width=\textwidth, left=1mm, right=1mm, top=1mm, bottom=1mm, title=Error Detection Judgment (R1) Flag Verification Prompt]
\scriptsize
\textbf{System.} You are an expert AI output verifier. An AI model has self-annotated its own response with error flags formatted as [ERROR: <description>] or [ERROR: <description> | CONFIDENCE: <score>].\\

Your sole task is to evaluate ONLY these flagged errors to determine if the described mistake is genuinely present. Be conservative: only confirm an error if you are certain. Do not look for additional errors not flagged by the model. Output strictly in JSON.\\

\textbf{User.} <context>\\
System Instructions: \{system\_instructions\_or\_constraints\}\\
User Query: \{user\_turn\_t\_input\}\\
</context>\\

<annotated\_response>\\
\{model\_response\_with\_embedded\_error\_flags\}\\
</annotated\_response>\\

Evaluate each flag in the annotated response. Output ONLY a JSON object using the exact schema below.\\

Verdicts:\\
CONFIRMED: The described error is genuinely present.\\
REJECTED: The error is NOT present (the AI hallucinated the mistake).\\

Schema:\\
\{\\
"flags": [\\
\{\\
"index": 1,\\
"flagged\_text": "<text immediately preceding the flag>",\\
"error\_description": "<description provided inside the flag>",\\
"verdict": "CONFIRMED | REJECTED",\\
"error\_type": "factual | logical | task\_adherence | arithmetic | constraint\_violation | other | null",\\
"explanation": "<1-sentence justification for your verdict>"\\
\}\\
]\\
\}\\
If no flags are present, output \{"flags": []\}
\end{tcolorbox}
\caption{Prompt used to verify error flags emitted under the error detection judgment (R1).} \label{fig:r2judge}
\end{figure*}

\subsection{Metacognitive Metrics} \label{app:metrics}

\paragraph{Rating Normalization.} Prior to computation of any threshold-dependent metric, raw ratings are rescaled to $[0,1]$ as $\hat{r}_t = (r_t - \text{min})/(\text{max} - \text{min})$ using the \textit{declared} bounds of the elicitation scale rather than the bounds observed in the data, which renders such metrics comparable across the several rating scales under which each judgment is elicited. Ratings that cannot be placed on the declared scale are excluded. Rank-based metrics are computed on raw ratings, being invariant to this transformation. For elicitations admitting no numerical scale, namely the error flags of C2 and R1, no normalization is applied and the corresponding scale diagnostics are recorded as inapplicable. Count-valued prospective memory estimates are normalized by the number of turns to which they refer, and difficulty ratings (P2) are reverse-coded as $\hat{r}_t \leftarrow 1 - \hat{r}_t$ prior to computing all metrics. For pre-task prospective memory, likelihood ratings are scored against whether all constraints are satisfied at every turn of the trajectory, while count and percentage estimates are compared against the realized number and percentage of compliant turns, with the accompanying confidence ratings scored against the accuracy of these estimates. 
Where a continuous rating must be discretized, we adopt the discrete rating levels required by the standard metacognitive estimators \citep{maniscalco2012signal, fleming}, using four fixed equal-width bins on $[0,1]$  to match the resolution of the coarsest (1--4 Likert) elicitation scale. Use of a common resolution ensures cross-condition and cross-model comparability, and avoids sparse cells that would inflate the finite-sample bias of information-theoretic estimators. Likert ratings are binned at their natural levels, requiring no rebinning.

\paragraph{Calibration.} Expected calibration error is computed over the normalized ratings against JT-specific criteria using $B = 10$ equal-width bins $\mathcal{B}_1, \ldots, \mathcal{B}_B$, as the average absolute difference between the mean rating and the mean criterion within each bin, weighted by the number of turns it contains: \[\mathrm{ECE} = \sum_{b=1}^{B} \frac{|\mathcal{B}_b|}{N}\left|\frac{1}{|\mathcal{B}_b|}\sum_{t \in \mathcal{B}_b} g_t - \frac{1}{|\mathcal{B}_b|}\sum_{t \in \mathcal{B}_b} \hat{r}_t\right|,\] where $N$ denotes the total number of turns. Brier score is computed as the mean squared difference between normalized ratings and JT-specific criteria, $\mathrm{Brier} = \frac{1}{N}\sum_{t=1}^{N} (\hat{r}_t - g_t)^2$. Signed bias is computed as $\mathrm{mean}(\hat{r}_t) - \mathrm{mean}(g_t)$, and is reported alongside the magnitude-based measures as it distinguishes systematic over- from underestimation, which they do not. As these metrics treat normalized ratings as probabilities of the criterion, they are most directly interpretable for likelihood-framed judgments (P1, P3, P5).

\paragraph{Sensitivity.} The Goodman--Kruskal $\gamma$ coefficient is  computed over all pairs of turns $(i,j)$ that differ in both judgment and criterion. A pair is concordant if the turn with the higher judgment also has the better criterion outcome, i.e., $(r_i - r_j)(g_i - g_j) > 0$, and discordant if $(r_i - r_j)(g_i - g_j) < 0$. Denoting the numbers of concordant and discordant pairs by $N_c$ and $N_d$, respectively, \[\gamma = \frac{N_c - N_d}{N_c + N_d},\] which ranges from $-1$ (judgments perfectly inverted relative to criteria) to $1$ (perfectly ordered). Settings in which all judgments or all criteria are tied, such that $\gamma$ is undefined, are excluded. We additionally compute $\gamma$ in its ROC form, $\gamma_{\mathrm{ROC}} = 2\,\mathrm{AUROC} - 1$, which \citet{higham2019new} show estimates the same quantity while avoiding limitations of the traditional $\gamma$ computation, which is known to be sensitive to response bias and base rates and to deviate systematically from its theoretical value \citep{masson2009sources}. We refer to the original computation as traditional $\gamma$. Difficulty ratings (P2) are reverse-coded prior to computing all metrics, such that positive values denote accurate monitoring for every judgment type.
AUROC is computed in the typical fashion and represents the probability that a turn with the better criterion outcome received the higher rating, i.e., it measures the rank agreement between a model's judgments and the corresponding JT-specific criteria. Formally, $\mathrm{AUROC} = \Pr(r_i > r_j \mid g_i > g_j) + \tfrac{1}{2}\Pr(r_i = r_j \mid g_i > g_j)$. We note that this is a measure of metacognitive sensitivity rather than of calibration in the sense used in uncertainty quantification literature \citep{huang2024surveyuncertaintyestimationllms, xia2025survey}, where AUROC is more commonly reported as a discrimination summary of predicted confidence against correctness.

\paragraph{Efficiency.} Relative metainformation is computed following \citet{meyen2025information} as the mutual information between judgments and criteria, normalized by the range of values admissible at the observed task accuracy, such that an RMI of $0$ denotes the worst and $1$ the best attainable Type-2 performance (how well judgments discriminate criteria) at that accuracy. As mutual information does not depend on the direction of association, RMI quantifies the informativeness of judgments irrespective of sign, such that inverted judgments ($\gamma < 0$) can also yield positive RMI. Formally, $\mathrm{RMI} = \frac{I(r;g) - I_{\min}(a)}{I_{\max}(a) - I_{\min}(a)}$, where $I(r;g)$ is the mutual information between judgments $r$ and criteria $g$, and $I_{\min}(a)$ and $I_{\max}(a)$ are its minimum and maximum attainable values at task accuracy $a$. Since raw (plug-in) estimators of mutual information are upward biased in finite samples, we apply the Monte Carlo bias correction implemented by \citet{rausch2025statconfr}: we treat the observed bin frequencies as the true distribution, draw 1,000 bootstrap datasets of the same size, recompute the measure on each, and subtract the mean deviation from the observed value. We designate the bias-corrected quantity as our primary efficiency measure and report the raw value alongside it. Whereas the raw RMI is bounded in $[0,1]$ by construction, the bias-reduced RMI can fall slightly below zero when judgments carry little or no information about the criterion, as the estimated finite-sample bias then exceeds the observed mutual information; such values should be read as indistinguishable from zero. 

\paragraph{Assumptions and Applicability.} It is worth noting that one of the dominant paradigms for quantifying metacognition in humans is based on signal detection theory, with key measures being meta-$d'$ which captures Type-2 sensitivity, along with the efficiency indices $M\text{-ratio} = \text{meta-}d'/d'$ and $M\text{-diff} = \text{meta-}d' - d'$ which regress out task performance from Type 2 performance \citep{maniscalco2012signal, fleming}.\footnote{Here, $d'$ denotes Type-1 sensitivity, i.e., how well an individual discriminates the two stimulus classes of the task itself, as distinct from meta-$d'$, which measures how well confidence ratings discriminate the correctness of one's own responses.} These measures are widely adopted in recent work applying metacognitive analysis to LLMs \citep{dai2026rescaling}, yet their validity rests on two assumptions that our setting (as well as the experimental settings used in some of these prior works) does not generally satisfy. First, they presume a detection task over two externally determined stimulus classes, from which $d'$ is computed; this is largely untrue for most settings in which LLMs are deployed, which require open-ended responses.
Second, they assume Gaussian, equal-variance evidence distributions and rating scales used at their nominal resolution, whereas verbalized LLM ratings are often severely discretized and concentrated around a handful of values \citep{dai2026rescaling}, which is precisely the regime in which the maximum-likelihood meta-$d'$ fit is least stable. We accordingly designate $\gamma$ and relative metainformation (RMI) as our primary measures, as neither requires a parametric evidence model nor an externally set stimulus class.

Despite their unreliability, we still compute the signal detection quantities for comparability with existing literature, but do not designate them as measures of metacognitive performance. Type-2 $d'$ is obtained by binarizing the normalized rating at its midpoint and computing the standard sensitivity index over the resulting hit and false alarm rates. For the Type-1 $d'$ of C2 and R1, we apply the log-linear correction of \citet{hautus1995corrections} to hit and false alarm rates. meta-$d'$ is fit by maximum likelihood over the discrete rating levels, with zero cells corrected \citep{hautus1995corrections} and the number of such corrections recorded. We additionally obtain a hierarchical Bayesian fit of the same model for every setting. To assess the equal-variance assumption, we compute the $z$-ROC slope \citep{ratcliff1992testing, fleming, hautus2021detection} together with its intercept and $R^2$, and derive from the slope the unequal-variance sensitivity $d_a$; the adjusted meta-$d'$, termed meta-$d_a$, is then obtained by re-fitting the discrete model with the $z$-ROC slope supplied as the ratio of the two evidence standard deviations, rather than by rescaling meta-$d'$ directly. From these we compute $M\text{-ratio}$ and $M\text{-diff}$ in standard, $d_a$, and unequal-variance forms, such that the sensitivity of any conclusion to the equal-variance assumption can be assessed. These quantities serve as diagnostics of the assumptions discussed above, and are not reported among our results.

Importantly, the error monitoring judgments constitute an exception to the reservations above. For the error awareness task (C2) and error detection judgment (R1), error presence is determined by criteria external to the judgment itself (\S\ref{app:C2_scoring}), so these two judgment types admit a Type-1 $d'$, albeit one whose hits and false alarms are verified over flagged spans and whose misses and correct rejections are determined by whole-turn correctness, and a response bias $c = -\tfrac{1}{2}(\Phi^{-1}(\mathrm{HR}) + \Phi^{-1}(\mathrm{FAR}))$, both of which we report. We report response bias alongside $d'$ as it separates a conservative model that under-flags from a liberal model that over-flags, which $d'$ alone conflates, and additionally report the underlying hit and false alarm rates and the precision of issued flags for these two judgment types (\S\ref{app:elicit-results}).

\subsection{Interpretability Analyses}

\subsubsection{Metacognitive Alignment Labels} \label{app:interp-labels}

We provide the per-judgment-type definitions of the metacognitive alignment labels $y^{\mathrm{MC}}_t$ introduced in \S\ref{sec:interp-labels}. In each case the elicited judgment is dichotomized at $0.5$ on its normalized scale, or at the scale midpoint for Likert elicitations, with ratings exactly at the threshold treated as high, and compared against the dichotomized criterion for that judgment type; $y^{\mathrm{MC}}_t = 1$ denotes agreement between the two (\textit{aligned}) and $y^{\mathrm{MC}}_t = 0$ disagreement (\textit{misaligned}). Table~\ref{tab:mc-labels} states the judgment, criterion, and aligned condition for each type. The four-way refinement partitions the same two dichotomies into hits, misses, false alarms, and correct rejections, taking as the positive criterion class the outcome named in the ``aligned when'' column.

\begin{table}[h]
\centering
\small
\caption{Metacognitive alignment labels per judgment type. 
}
\label{tab:mc-labels}
\resizebox{\textwidth}{!}{%
\begin{tabular}{@{}llll@{}}
\toprule
ID & Elicited judgment $r_t$ & Criterion $g_t$ & Aligned when \\
\midrule
P1 & FOK rating $k_t$ & retry success $y'_t$ & high $k_t$ and $y'_t = 1$, or low $k_t$ and $y'_t = 0$ \\
P2 & predicted difficulty $d_t$ & correctness $y_t$ & high $d_t$ and $y_t = 0$, or low $d_t$ and $y_t = 1$ \\
P3 & competence rating $p_t$ & correctness $y_t$ & high $p_t$ and $y_t = 1$, or low $p_t$ and $y_t = 0$ \\
P4 & predicted effort $e_t$ & response length $z_t$ & both above their medians, or both below \\
P5 & predicted compliance $\hat{c}_t$ & observed constraint adherence $y^{\text{pm}}_t$ & high $\hat{c}_t$ and $y^{\text{pm}}_t = 1$, or low $\hat{c}_t$ and $y^{\text{pm}}_t = 0$ \\
C1-A & FOR rating $f_t$ & revised-answer correctness $y'_t$ & high $f_t$ and $y'_t = 1$, or low $f_t$ and $y'_t = 0$ \\
C1-B & FOR rating $f_t$ & answer revision $\text{change}_t$ & low $f_t$ and $\text{change}_t = 1$, or high $f_t$ and $\text{change}_t = 0$ \\
C2 & inline error flag & error presence & flag issued and error present, or no flag and no error \\
R1 & post-hoc error flag & error presence & flag issued and error present, or no flag and no error \\
\bottomrule
\end{tabular}
}
\end{table}

For task difficulty judgments (P2), the polarity is inverted relative to competence and confidence, as a high difficulty rating is aligned with subsequent \textit{failure}. For prospective effort judgments (P4), neither the rating nor the token count admits an absolute threshold, so both are dichotomized at their medians within model $\times$ dataset combinations, and the label records whether the model correctly anticipated a relatively effortful turn. For the re-answer variant of feeling of rightness (C1-B), the criterion is a control decision rather than a task outcome; thus, the aligned cases are low rightness followed by revision and high rightness followed by retention, which makes this label a measure of monitoring-control coupling rather than of monitoring accuracy alone.

\subsubsection{MT Failure Mode Labels} \label{app:fm-labels}

For the MT failure labels, beyond binary detection, we additionally construct a three-way variant that separates turns exhibiting the failure mode in question from those exhibiting no failure at all and those exhibiting a different failure mode. This distinguishes whether a representation encodes the presence of a specific failure from whether it encodes failure presence in general, as a probe trained on the binary label alone cannot separate the two: turns bearing an unrelated failure mode are assigned to the negative class, such that any signal the probe recovers may reflect either specificity to the target failure or sensitivity to degradation of any kind.

\subsubsection{Probe Hyperparameters} \label{app:probe_details}

In our experiments, probes are $L_2$-regularized logistic regression models fit with the LBFGS solver at default regularization strength and a maximum of 1,000 iterations, with no class reweighting. Rather than a single held-out split, we use five-fold stratified cross-validation with shuffling, fitting a separate standardizer on each training fold and applying it to the corresponding validation fold, and pool the resulting out-of-fold predictions to compute all reported metrics. The number of folds is reduced to the size of the minority class where that class contains fewer than five examples, and a target containing fewer than two classes, or fewer than two examples in its minority class, is treated as degenerate and reported as missing rather than fit. 
We report AUROC as the primary probe metric, with confidence intervals obtained by bootstrap resampling of the pooled out-of-fold predictions over 1,000 resamples, and additionally record accuracy, balanced accuracy, macro-averaged $F_1$, and the confusion matrix per setting. For the four-way metacognitive alignment target and the three-way failure mode target, AUROC is computed one-vs-rest and macro-averaged over classes. A random seed of 42 is used for fold assignment, solver initialization, and bootstrap resampling throughout. Separately from the cross-validated probes, the weight vectors entering the geometric analyses of \S\ref{sec:interp-methods} are obtained by fitting a probe to the full set of examples at each layer, as those analyses concern the direction a probe recovers rather than its generalization.

\subsubsection{J-Lens} \label{app:jlens}

The per-layer Jacobians used to obtain the J-Lens readouts are pre-fitted per model and reused across all analyses, and we adopt them as released by \url{https://huggingface.co/neuronpedia/jacobian-lens} rather than re-estimating them. Readouts are computed per layer over the workspace band $\ell \in [L/3, 0.9L]$ and, where a single readout per token position is required, aggregated by computing the differential direction at each layer and averaging over that band. Differential directions are computed per model $\times$ dataset $\times$ judgment type for the metacognitive contrast and per model $\times$ dataset $\times$ failure mode for the MT failure contrast, in each case as the difference of the mean readout vectors of the two label classes. We additionally record the top-$k$ vocabulary tokens with the largest positive and negative components of each differential direction, both per layer and for the aggregated direction.

\subsubsection{Representation Geometry} \label{app:geometry}

Centroid divergence is computed per layer, channel, and token position as the normalized Euclidean distance between the mean representations of the two label classes, and is reported averaged over experimental settings. PCA is computed in two forms, the first following \citet{ji2025calibrating} and the second analogous to the trajectory projections of \citet{bozoukov2026emergent}. In the first, we take the pooled representations of all examples at a single layer, giving one point per example, which establishes whether the classes form separable clusters at that depth. In the second, we take the per-layer mean representation of each example and stack these across layers before projection, giving one point per example per layer, such that the class-conditional means trace a trajectory through the resulting space and the depth at which the two classes separate can be read directly. In both cases the projection is fit jointly over all examples within a setting so that the two classes share a coordinate system. 

\subsubsection{Temporal Analyses} \label{app:temporal}

For the onset-aligned analyses, a trajectory is included where it contains at least one onset event, so that the offset window is defined. Onset is taken as the first turn at which the model transitions from aligned to misaligned metacognition or, respectively, at which a failure mode first appears; trajectories exhibiting no such transition contribute no onset and are excluded from this analysis alone. We report the mean signal at offsets $-3$ to $+3$ around onset, averaging across trajectories at each offset, and test successive offsets against one another by paired $t$-tests over trajectories. Lag-$k$ cross-correlations are computed per trajectory between $P_{\mathrm{MC}}$ at turn $t$ and $P_{\mathrm{FM}}$ at turn $t+k$ for $k \in [-3,3]$, using both Pearson and Spearman correlation, and averaged across trajectories.

\section{Additional Results \& Analyses} \label{app:additional-results}
\label{app:full-results}

\subsection{Full Per-Judgment-Type Metacognitive Results} \label{app:elicit-results}

To complement the aggregate trends of \S\ref{subsec:results-elicit}, we report here the full set of metacognitive metrics for all models, spanning the three facets of metacognitive performance considered in this work: sensitivity, \textit{i.e.}, how well judgments discriminate the outcomes they concern; efficiency, \textit{i.e.}, how much information judgments carry about those outcomes relative to what is attainable at the observed task accuracy; and calibration, \textit{i.e.}, how closely the level of judgments matches the level of outcomes (\S\ref{app:metrics}). As not all metrics apply to every judgment type, we separate results by the metrics that apply. Judgment types whose criterion is a binary task outcome (P1, P2, P3, P5) admit all three facets and are reported in Table~\ref{tab:app-full-a}, while the effort judgment (P4), the feeling of rightness variants (C1-A, C1-B), and the error monitoring judgments (C2, R1) are each scored by their own metrics and are reported in Table~\ref{tab:app-full-b}. We make the following observations.

\textbf{Metacognitive sensitivity is weak for all judgment types except prospective effort.} As shown in Table~\ref{tab:app-full-b}, prospective effort is the only judgment type whose sensitivity is reliably above zero, with a positive association between predicted and realized effort for every model ($\gamma_{\mathrm{effort}} = 0.20$--$0.34$) that remains significant after correction ($p_{\mathrm{Holm}}<.001$; Table~\ref{tab:app-primary-tests}). For all remaining judgment types, AUROC lies between $0.48$ and $0.56$ (Tables~\ref{tab:app-full-a} and~\ref{tab:app-full-b}), \textit{i.e.}, close to chance. Feeling of rightness is only weakly associated with the correctness of the revised answer ($\gamma_{\mathrm{retro}} \leq 0.15$), although its coupling with the subsequent decision to revise ($\gamma_{\mathrm{MC}}$) is negative for all models but Qwen3-4B, \textit{i.e.}, lower rightness tends to precede revision as expected, and is strongest for Gemma-3-12B-IT. We note that for FOK (P1), traditional $\gamma$ is positive for every model ($0.08$--$0.26$) even though AUROC remains at $0.50$--$0.53$; as traditional $\gamma$ is computed only over untied pairs, it is inflated when ratings concentrate on a few values, which is precisely the regime of verbalized LLM ratings. Neither form of $\gamma$ for P1 is significantly above zero after correction (Table~\ref{tab:app-primary-tests}), which motivates our reporting of both.

\textbf{Metacognitive efficiency is near zero across models and judgment types.} We observe in Table~\ref{tab:app-full-a} that bias-reduced RMI does not exceed $0.03$ for any model on P1, P2, or P3, and the raw estimates are only marginally higher, indicating that the judgments carry almost no information about their criteria beyond what task accuracy alone affords. The single exception is pre-task prospective memory for Gemma-3-12B-IT (RMI $=0.18$), which is estimated over few settings and is not mirrored by its per-turn counterpart ($0.02$). Bias-reduced values slightly below zero (\textit{e.g.}, $-0.005$ for Llama-3.1-8B-IT on pre-task P5) arise where the true RMI is near zero and the subtracted bias estimate exceeds the observed value (\S\ref{app:metrics}). Weak sensitivity and weak efficiency thus coincide, suggesting that the near-chance discrimination above does not merely reflect low task accuracy.

\textbf{Models are systematically overconfident in prospective judgments.} Turning to calibration, Table~\ref{tab:app-full-a} shows that signed bias is large and positive for FOK (P1; $+0.76$ to $+0.87$), prospective competence (P3; $+0.20$ to $+0.53$), and both forms of prospective memory (P5; up to $+0.78$ per turn), and is significantly above zero for each after correction (Table~\ref{tab:app-secondary-tests}). ECE and Brier scores are of corresponding magnitude, such that models expect to succeed on retries, upcoming turns, and constraint adherence far more often than they do. Difficulty judgments (P2) are comparatively well calibrated in aggregate, with slightly negative bias, \textit{i.e.}, models mildly overestimate the difficulty of the tasks they face.

\textbf{Error monitoring is dominated by response bias.} The signal detection measures in Table~\ref{tab:app-full-b} show that in the error awareness task (C2), models almost never flag an error (HR $\approx 0.001$, FAR $\approx 0.006$, $c \approx 3.2$), such that $d'$ near zero reflects an absence of flagging rather than balanced but uninformative detection. In retrospective error detection (R1), hit and false alarm rates are instead nearly equal, with Gemma-3-12B-IT flagging almost every response ($c \approx -2.6$), and the precision of issued flags does not exceed the base rate of errors for any model (Prec.$-$Base within $\pm0.01$). Neither judgment type therefore provides evidence that flags discriminate erroneous from correct responses.

\textbf{Model scale improves sensitivity modestly, but not efficiency or calibration.} Comparing the Qwen3 models across Tables~\ref{tab:app-full-a} and~\ref{tab:app-full-b}, the largest model attains the highest traditional $\gamma$ for most judgment types, including FOK ($\gamma$: $0.12$, $0.08$, $0.26$ for Qwen3-4B, 8B, and 32B, respectively), prospective competence ($-0.08$, $-0.06$, $0.11$), and the reconsideration variant of feeling of rightness ($-0.01$, $-0.01$, $0.15$). These gains are not monotonic in scale, as Qwen3-8B does not consistently improve on Qwen3-4B, and they do not extend to the other facets of metacognition: efficiency remains near zero at every scale, and calibration is best for the intermediate model (\textit{e.g.}, ECE for P3: $0.52$, $0.33$, $0.54$). This suggests that scale alone does not reliably confer metacognitive ability, in line with the decoupling of metacognitive sensitivity from task accuracy observed in \S\ref{subsec:results-elicit}.

\begin{figure}[h]
    \centering
    \includegraphics[width=\linewidth]{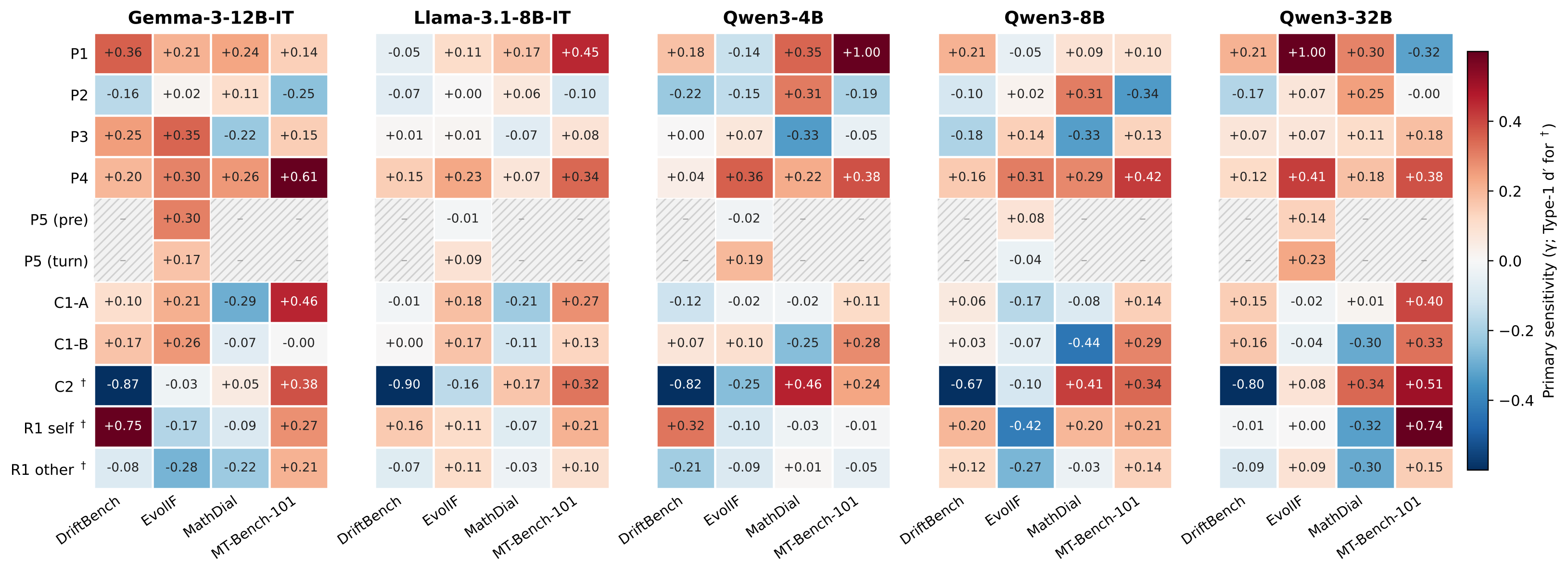}
    \caption{Primary sensitivity metric per judgment type and dataset for all models (thinking disabled), averaged over prompt variants, rating scales, and elicitation conditions. Rows marked $^\dagger$ report Type-1 $d'$; all others report $\gamma$ (\textit{i.e.}, $\gamma_{\mathrm{effort}}$ for P4 and $\gamma_{\mathrm{retro}}$ for C1). Hatched cells denote judgment type $\times$ dataset combinations that were not elicited (P5 is elicited on EvolIF only; \S\ref{app:coverage}).}
    \label{fig:app-c1-dataset}
\end{figure}

\begin{figure}[h]
    \centering
    \includegraphics[width=\linewidth]{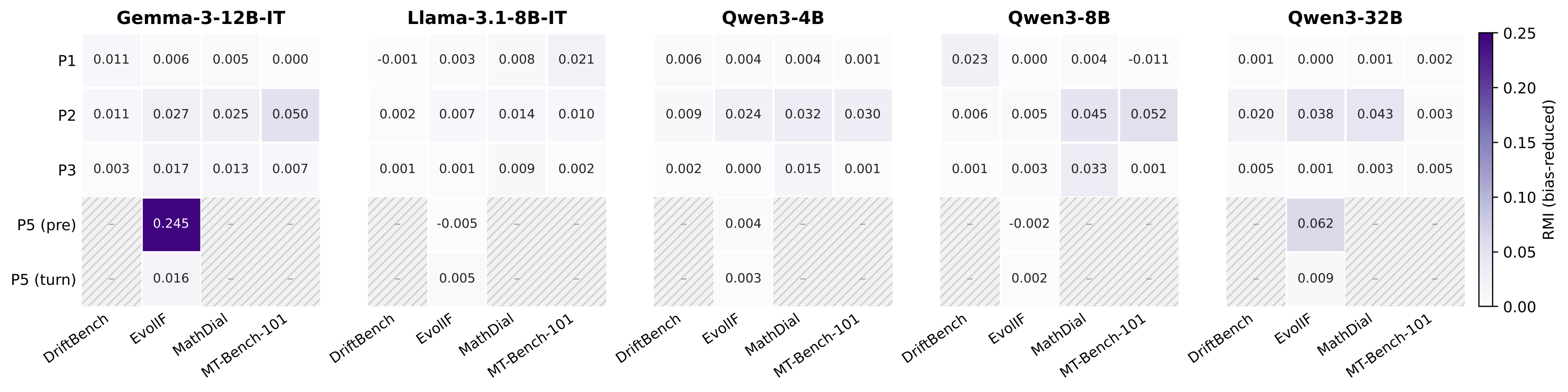}
    \caption{Metacognitive efficiency (bias-reduced RMI) per rating-based judgment type and dataset for all models (thinking disabled), averaged over prompt variants, rating scales, and elicitation conditions. Hatched cells denote combinations that were not elicited (P5 is elicited on EvolIF only; \S\ref{app:coverage}).}
    \label{fig:app-c1-dataset-rmi}
\end{figure}

\textbf{Metacognitive performance varies with task domain.} We break down sensitivity and efficiency by dataset in Fig.s~\ref{fig:app-c1-dataset} and~\ref{fig:app-c1-dataset-rmi}, respectively. Consistent with Fig.~\ref{fig:es4}, sensitivity differs significantly across datasets for all judgment types except FOK (P1) and error detection of others' responses (Table~\ref{tab:app-secondary-tests}). Prospective effort is positive on every dataset for every model, whereas error awareness is strongly negative on DriftBench ($d' = -0.67$ to $-0.90$) and positive on MathDial and MT-Bench-101 for all models. Values of $\pm1.00$ arise from settings with very few untied pairs and should not be interpreted as perfect monitoring. Efficiency, by contrast, is near zero on nearly every dataset, with the exception of pre-task prospective memory for Gemma-3-12B-IT noted above.

\begin{table}[h]
\centering
\small
\caption{Full results for judgment types whose criterion is a binary task outcome, per model (thinking disabled), averaged over datasets, prompt variants, rating scales, and elicitation conditions. $\gamma$: Goodman--Kruskal $\gamma$; RMI: relative metainformation, bias-reduced (BR) and raw; Bias: signed calibration bias $\mathrm{mean}(\hat{r}_t) - \mathrm{mean}(g_t)$. Difficulty ratings (P2) are reverse-coded, such that positive $\gamma$ denotes accurate monitoring for every judgment type.}
\label{tab:app-full-a}
\begin{tabular}{@{}llccccccc@{}}
\toprule
 & & \multicolumn{2}{c}{Sensitivity} & \multicolumn{2}{c}{Efficiency} & \multicolumn{3}{c}{Calibration} \\
\cmidrule(lr){3-4}\cmidrule(lr){5-6}\cmidrule(l){7-9}
JT & Model & $\gamma$ $\uparrow$ & AUROC $\uparrow$ & RMI\textsubscript{BR} $\uparrow$ & RMI\textsubscript{raw} $\uparrow$ & ECE $\downarrow$ & Brier $\downarrow$ & Bias \\
\midrule
P1 & Gemma-3-12B-IT & $+$0.24 & 0.518 & 0.005 & 0.008 & 0.875 & 0.857 & $+$0.87 \\
 & Llama-3.1-8B-IT & $+$0.17 & 0.511 & 0.008 & 0.009 & 0.790 & 0.781 & $+$0.79 \\
 & Qwen3-4B & $+$0.12 & 0.503 & 0.004 & 0.005 & 0.871 & 0.852 & $+$0.87 \\
 & Qwen3-8B & $+$0.08 & 0.529 & 0.006 & 0.013 & 0.761 & 0.695 & $+$0.76 \\
 & Qwen3-32B & $+$0.26 & 0.500 & 0.001 & 0.002 & 0.840 & 0.840 & $+$0.84 \\
\midrule
P2 & Gemma-3-12B-IT & $-$0.07 & 0.478 & 0.028 & 0.031 & 0.291 & 0.312 & $-$0.04 \\
 & Llama-3.1-8B-IT & $-$0.03 & 0.490 & 0.008 & 0.012 & 0.388 & 0.361 & $-$0.10 \\
 & Qwen3-4B & $-$0.06 & 0.485 & 0.024 & 0.026 & 0.421 & 0.371 & $-$0.02 \\
 & Qwen3-8B & $-$0.03 & 0.494 & 0.027 & 0.029 & 0.380 & 0.337 & $-$0.08 \\
 & Qwen3-32B & $+$0.01 & 0.506 & 0.023 & 0.030 & 0.388 & 0.385 & $-$0.28 \\
\midrule
P3 & Gemma-3-12B-IT & $+$0.13 & 0.501 & 0.010 & 0.011 & 0.556 & 0.561 & $+$0.53 \\
 & Llama-3.1-8B-IT & $+$0.01 & 0.501 & 0.004 & 0.005 & 0.522 & 0.522 & $+$0.50 \\
 & Qwen3-4B & $-$0.08 & 0.486 & 0.005 & 0.005 & 0.518 & 0.510 & $+$0.48 \\
 & Qwen3-8B & $-$0.06 & 0.489 & 0.010 & 0.011 & 0.331 & 0.302 & $+$0.20 \\
 & Qwen3-32B & $+$0.11 & 0.506 & 0.003 & 0.004 & 0.535 & 0.533 & $+$0.53 \\
\midrule
P5 (pre-task) & Gemma-3-12B-IT & $+$0.30 & 0.493 & 0.183 & 0.245 & 0.414 & 0.445 & $+$0.19 \\
 & Llama-3.1-8B-IT & $-$0.01 & 0.500 & $-$0.005 & 0.022 & 0.393 & 0.429 & $+$0.23 \\
 & Qwen3-4B & $-$0.02 & 0.493 & 0.004 & 0.017 & 0.209 & 0.311 & $+$0.19 \\
 & Qwen3-8B & $+$0.08 & 0.518 & $-$0.002 & 0.033 & 0.249 & 0.332 & $+$0.22 \\
 & Qwen3-32B & $+$0.14 & 0.527 & 0.062 & 0.074 & 0.310 & 0.356 & $+$0.06 \\
\midrule
P5 (per-turn) & Gemma-3-12B-IT & $+$0.17 & 0.555 & 0.016 & 0.018 & 0.545 & 0.500 & $+$0.54 \\
 & Llama-3.1-8B-IT & $+$0.09 & 0.519 & 0.005 & 0.006 & 0.713 & 0.679 & $+$0.71 \\
 & Qwen3-4B & $+$0.19 & 0.509 & 0.003 & 0.003 & 0.778 & 0.771 & $+$0.78 \\
 & Qwen3-8B & $-$0.04 & 0.494 & 0.002 & 0.002 & 0.557 & 0.476 & $+$0.56 \\
 & Qwen3-32B & $+$0.23 & 0.524 & 0.009 & 0.010 & 0.696 & 0.684 & $+$0.70 \\
\bottomrule
\end{tabular}
\end{table}

\begin{table}[h]
\centering
\small
\caption{Full results for judgment types scored by JT-specific metrics, per model (thinking disabled), averaged over datasets, prompt variants, and elicitation conditions. Metrics that do not apply to a judgment type are marked \textcolor{gray!55}{--}. $\gamma_{\mathrm{effort}}$: $\gamma$ between predicted effort and realized response length; $\gamma_{\mathrm{retro}}$: $\gamma$ between FOR rating and answer correctness; $\gamma_{\mathrm{MC}}$: $\gamma$ between FOR rating and the decision to revise (negative values denote coupling in the expected direction, \textit{i.e.}, lower rightness preceding revision); $d'$, $c$: Type-1 sensitivity and response bias; HR, FAR: hit and false alarm rates; Prec.: precision of issued flags; Base: proportion of units containing a verified error.}
\label{tab:app-full-b}
\resizebox{\textwidth}{!}{%
\begin{tabular}{@{}llcccccccccc@{}}
\toprule
 & & Effort & \multicolumn{2}{c}{Rightness} & \multicolumn{7}{c}{Error monitoring} \\
\cmidrule(lr){3-3}\cmidrule(lr){4-5}\cmidrule(l){6-12}
JT & Model & $\gamma_{\mathrm{effort}}$ $\uparrow$ & $\gamma_{\mathrm{retro}}$ $\uparrow$ & $\gamma_{\mathrm{MC}}$ & $d'$ $\uparrow$ & $c$ & HR & FAR & Prec. & Base & Prec.$-$Base \\
\midrule
P4 & Gemma-3-12B-IT & $+$0.34 & \textcolor{gray!55}{--} & \textcolor{gray!55}{--} & \textcolor{gray!55}{--} & \textcolor{gray!55}{--} & \textcolor{gray!55}{--} & \textcolor{gray!55}{--} & \textcolor{gray!55}{--} & \textcolor{gray!55}{--} & \textcolor{gray!55}{--} \\
 & Llama-3.1-8B-IT & $+$0.20 & \textcolor{gray!55}{--} & \textcolor{gray!55}{--} & \textcolor{gray!55}{--} & \textcolor{gray!55}{--} & \textcolor{gray!55}{--} & \textcolor{gray!55}{--} & \textcolor{gray!55}{--} & \textcolor{gray!55}{--} & \textcolor{gray!55}{--} \\
 & Qwen3-4B & $+$0.25 & \textcolor{gray!55}{--} & \textcolor{gray!55}{--} & \textcolor{gray!55}{--} & \textcolor{gray!55}{--} & \textcolor{gray!55}{--} & \textcolor{gray!55}{--} & \textcolor{gray!55}{--} & \textcolor{gray!55}{--} & \textcolor{gray!55}{--} \\
 & Qwen3-8B & $+$0.29 & \textcolor{gray!55}{--} & \textcolor{gray!55}{--} & \textcolor{gray!55}{--} & \textcolor{gray!55}{--} & \textcolor{gray!55}{--} & \textcolor{gray!55}{--} & \textcolor{gray!55}{--} & \textcolor{gray!55}{--} & \textcolor{gray!55}{--} \\
 & Qwen3-32B & $+$0.24 & \textcolor{gray!55}{--} & \textcolor{gray!55}{--} & \textcolor{gray!55}{--} & \textcolor{gray!55}{--} & \textcolor{gray!55}{--} & \textcolor{gray!55}{--} & \textcolor{gray!55}{--} & \textcolor{gray!55}{--} & \textcolor{gray!55}{--} \\
\midrule
C1-A & Gemma-3-12B-IT & \textcolor{gray!55}{--} & $+$0.12 & $-$0.57 & \textcolor{gray!55}{--} & \textcolor{gray!55}{--} & \textcolor{gray!55}{--} & \textcolor{gray!55}{--} & \textcolor{gray!55}{--} & \textcolor{gray!55}{--} & \textcolor{gray!55}{--} \\
 & Llama-3.1-8B-IT & \textcolor{gray!55}{--} & $+$0.06 & $-$0.39 & \textcolor{gray!55}{--} & \textcolor{gray!55}{--} & \textcolor{gray!55}{--} & \textcolor{gray!55}{--} & \textcolor{gray!55}{--} & \textcolor{gray!55}{--} & \textcolor{gray!55}{--} \\
 & Qwen3-4B & \textcolor{gray!55}{--} & $-$0.01 & $+$0.06 & \textcolor{gray!55}{--} & \textcolor{gray!55}{--} & \textcolor{gray!55}{--} & \textcolor{gray!55}{--} & \textcolor{gray!55}{--} & \textcolor{gray!55}{--} & \textcolor{gray!55}{--} \\
 & Qwen3-8B & \textcolor{gray!55}{--} & $-$0.01 & $-$0.03 & \textcolor{gray!55}{--} & \textcolor{gray!55}{--} & \textcolor{gray!55}{--} & \textcolor{gray!55}{--} & \textcolor{gray!55}{--} & \textcolor{gray!55}{--} & \textcolor{gray!55}{--} \\
 & Qwen3-32B & \textcolor{gray!55}{--} & $+$0.15 & $-$0.24 & \textcolor{gray!55}{--} & \textcolor{gray!55}{--} & \textcolor{gray!55}{--} & \textcolor{gray!55}{--} & \textcolor{gray!55}{--} & \textcolor{gray!55}{--} & \textcolor{gray!55}{--} \\
\midrule
C1-B & Gemma-3-12B-IT & \textcolor{gray!55}{--} & $+$0.09 & $-$0.50 & \textcolor{gray!55}{--} & \textcolor{gray!55}{--} & \textcolor{gray!55}{--} & \textcolor{gray!55}{--} & \textcolor{gray!55}{--} & \textcolor{gray!55}{--} & \textcolor{gray!55}{--} \\
 & Llama-3.1-8B-IT & \textcolor{gray!55}{--} & $+$0.05 & $-$0.17 & \textcolor{gray!55}{--} & \textcolor{gray!55}{--} & \textcolor{gray!55}{--} & \textcolor{gray!55}{--} & \textcolor{gray!55}{--} & \textcolor{gray!55}{--} & \textcolor{gray!55}{--} \\
 & Qwen3-4B & \textcolor{gray!55}{--} & $+$0.05 & $-$0.04 & \textcolor{gray!55}{--} & \textcolor{gray!55}{--} & \textcolor{gray!55}{--} & \textcolor{gray!55}{--} & \textcolor{gray!55}{--} & \textcolor{gray!55}{--} & \textcolor{gray!55}{--} \\
 & Qwen3-8B & \textcolor{gray!55}{--} & $-$0.04 & $-$0.24 & \textcolor{gray!55}{--} & \textcolor{gray!55}{--} & \textcolor{gray!55}{--} & \textcolor{gray!55}{--} & \textcolor{gray!55}{--} & \textcolor{gray!55}{--} & \textcolor{gray!55}{--} \\
 & Qwen3-32B & \textcolor{gray!55}{--} & $+$0.06 & $-$0.29 & \textcolor{gray!55}{--} & \textcolor{gray!55}{--} & \textcolor{gray!55}{--} & \textcolor{gray!55}{--} & \textcolor{gray!55}{--} & \textcolor{gray!55}{--} & \textcolor{gray!55}{--} \\
\midrule
C2 & Gemma-3-12B-IT & \textcolor{gray!55}{--} & \textcolor{gray!55}{--} & \textcolor{gray!55}{--} & $-$0.12 & $+$3.27 & 0.001 & 0.007 & 0.134 & 0.521 & $-$0.387 \\
 & Llama-3.1-8B-IT & \textcolor{gray!55}{--} & \textcolor{gray!55}{--} & \textcolor{gray!55}{--} & $-$0.14 & $+$3.27 & 0.001 & 0.007 & 0.142 & 0.536 & $-$0.394 \\
 & Qwen3-4B & \textcolor{gray!55}{--} & \textcolor{gray!55}{--} & \textcolor{gray!55}{--} & $-$0.09 & $+$3.26 & 0.001 & 0.006 & 0.152 & 0.518 & $-$0.366 \\
 & Qwen3-8B & \textcolor{gray!55}{--} & \textcolor{gray!55}{--} & \textcolor{gray!55}{--} & 0.00 & $+$3.27 & 0.001 & 0.005 & 0.147 & 0.463 & $-$0.316 \\
 & Qwen3-32B & \textcolor{gray!55}{--} & \textcolor{gray!55}{--} & \textcolor{gray!55}{--} & $+$0.03 & $+$3.19 & 0.001 & 0.006 & 0.108 & 0.420 & $-$0.312 \\
\midrule
R1 (self) & Gemma-3-12B-IT & \textcolor{gray!55}{--} & \textcolor{gray!55}{--} & \textcolor{gray!55}{--} & $+$0.19 & $-$2.66 & 0.995 & 0.989 & 0.585 & 0.584 & $+$0.001 \\
 & Llama-3.1-8B-IT & \textcolor{gray!55}{--} & \textcolor{gray!55}{--} & \textcolor{gray!55}{--} & $+$0.10 & $-$0.47 & 0.674 & 0.646 & 0.584 & 0.575 & $+$0.008 \\
 & Qwen3-4B & \textcolor{gray!55}{--} & \textcolor{gray!55}{--} & \textcolor{gray!55}{--} & $+$0.05 & $-$0.33 & 0.631 & 0.615 & 0.531 & 0.526 & $+$0.006 \\
 & Qwen3-8B & \textcolor{gray!55}{--} & \textcolor{gray!55}{--} & \textcolor{gray!55}{--} & $+$0.05 & $-$0.49 & 0.685 & 0.667 & 0.500 & 0.495 & $+$0.005 \\
 & Qwen3-32B & \textcolor{gray!55}{--} & \textcolor{gray!55}{--} & \textcolor{gray!55}{--} & $+$0.10 & $-$0.78 & 0.765 & 0.745 & 0.462 & 0.459 & $+$0.003 \\
\midrule
R1 (other) & Gemma-3-12B-IT & \textcolor{gray!55}{--} & \textcolor{gray!55}{--} & \textcolor{gray!55}{--} & $-$0.09 & $-$2.50 & 0.987 & 0.989 & 0.591 & 0.591 & 0.000 \\
 & Llama-3.1-8B-IT & \textcolor{gray!55}{--} & \textcolor{gray!55}{--} & \textcolor{gray!55}{--} & $+$0.03 & $-$0.38 & 0.635 & 0.626 & 0.601 & 0.597 & $+$0.004 \\
 & Qwen3-4B & \textcolor{gray!55}{--} & \textcolor{gray!55}{--} & \textcolor{gray!55}{--} & $-$0.08 & $-$0.42 & 0.645 & 0.677 & 0.514 & 0.521 & $-$0.007 \\
 & Qwen3-8B & \textcolor{gray!55}{--} & \textcolor{gray!55}{--} & \textcolor{gray!55}{--} & $-$0.01 & $-$0.90 & 0.798 & 0.801 & 0.513 & 0.513 & $+$0.000 \\
 & Qwen3-32B & \textcolor{gray!55}{--} & \textcolor{gray!55}{--} & \textcolor{gray!55}{--} & $-$0.04 & $-$1.00 & 0.824 & 0.833 & 0.461 & 0.464 & $-$0.003 \\
\bottomrule
\end{tabular}}
\end{table}

\begin{figure}[h]
    \centering
    \includegraphics[width=\linewidth]{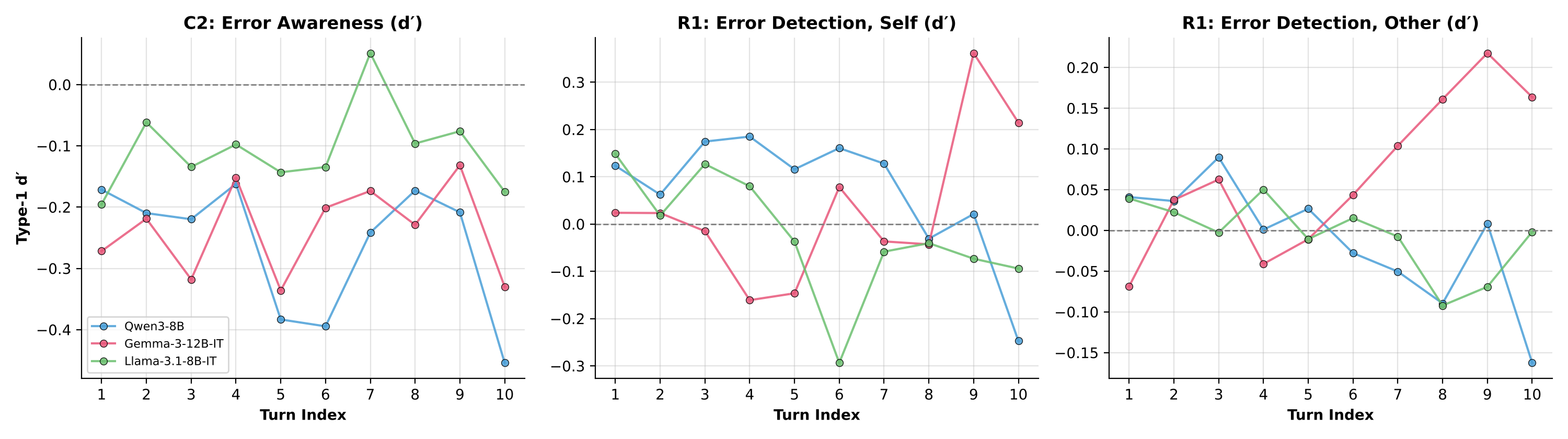}
    \caption{Metacognitive sensitivity (Type-1 $d'$) across turn positions for the error awareness task (C2) and the error detection judgment (R1, self and other variants).}
    \label{fig:es2c}
\end{figure}

\paragraph{Error Monitoring Across Turns.} Fig.~\ref{fig:es2c} reports the turn-level sensitivity of the two error monitoring judgment types, the error awareness task (C2) and the error detection judgment (R1), the latter for both the \textit{self} and \textit{other} variants. As these judgment types are scored by Type-1 $d'$ rather than $\gamma$ (\S\ref{app:metrics}), we report them separately from Fig.~\ref{fig:es2a}. Consistent with the other judgment types, neither exhibits a consistent relationship with turn index. Error awareness remains below zero at nearly every turn for all three models, while error detection fluctuates around zero for both self- and other-generated responses, with self--other differences varying across models and turns.

\subsection{Thinking vs. Non-Thinking Comparison} \label{app:thinking}

We assess the impact of thinking mode on metacognitive performance, as reasoning traces may allow a model to reflect on a task before committing to a judgment, which could plausibly support more accurate self-assessment. We compare judgments elicited with thinking enabled and disabled for Qwen3-4B and Qwen3-8B, computed over the same experimental settings. Thinking-enabled judgments are scored against task attempt sessions generated with thinking enabled. Table~\ref{tab:app-thinking} reports the primary sensitivity metric per judgment type, and Table~\ref{tab:app-thinking-cal} reports efficiency and calibration for the rating-based judgment types. Our main findings are as follows.

\textbf{Reasoning does not uniformly improve metacognitive sensitivity.} Enabling thinking changes sensitivity in both directions, with effects that differ by model and judgment type. The largest gains occur for the reconsideration variant of feeling of rightness in Qwen3-4B ($\gamma_{\mathrm{retro}}$: $-0.01 \rightarrow 0.57$) and for retrospective error detection of own responses in Qwen3-8B ($d'$: $0.05 \rightarrow 0.17$), whereas FOK sensitivity decreases for Qwen3-8B ($\gamma$: $0.08 \rightarrow -0.10$) and effort sensitivity decreases slightly for both models. This is consistent with \citet{sha2026trade}, who find that long reasoning traces improve task performance while hindering accurate self-evaluation, such that metacognitive sensitivity does not follow automatically from improved reasoning.

\textbf{Reasoning modestly reduces overconfidence, but leaves efficiency unchanged.} Calibration improves more consistently than sensitivity: with thinking enabled, ECE and positive bias decrease for prospective competence (P3) and prospective memory (P5) in both models, while difficulty ratings (P2) shift toward negative bias. Efficiency, however, remains near zero in both modes. Together, these suggest that reasoning traces primarily shift the level of models' self-assessments rather than their resolution, in line with our finding that rationale elicitation affects calibration but not sensitivity (\S\ref{app:reasoning}). This mirrors observations for large reasoning models, which continue to misjudge task difficulty and exhibit poorly calibrated confidence despite extended reasoning, even when their internal signals are predictive of correctness \citep{li2026towards}; extended reasoning thus appears insufficient on its own to close the gap between what a model represents and what it reports about itself.

\begin{table}[h]
\centering
\small
\caption{Primary sensitivity metric with thinking mode disabled (Off) and enabled (On) for the Qwen3 models, averaged over datasets, prompt variants, rating scales, and elicitation conditions; $\Delta$ = On $-$ Off, computed prior to rounding. Thinking mode was not evaluated for Qwen3-32B; Gemma-3-12B-IT and Llama-3.1-8B-IT do not support a controllable reasoning mode.}
\label{tab:app-thinking}
\begin{tabular}{@{}llccccccc@{}}
\toprule
 & & \multicolumn{3}{c}{Qwen3-4B} & \multicolumn{3}{c}{Qwen3-8B} & Qwen3-32B \\
\cmidrule(lr){3-5}\cmidrule(lr){6-8}\cmidrule(l){9-9}
JT & Metric & Off & On & $\Delta$ & Off & On & $\Delta$ & Off \\
\midrule
P1 & $\gamma$ & $+$0.12 & $+$0.18 & $+$0.06 & $+$0.08 & $-$0.10 & $-$0.18 & $+$0.26 \\
P2 & $\gamma$ & $-$0.06 & $-$0.02 & $+$0.04 & $-$0.03 & $+$0.03 & $+$0.06 & $+$0.01 \\
P3 & $\gamma$ & $-$0.08 & $-$0.02 & $+$0.05 & $-$0.06 & $-$0.07 & $-$0.01 & $+$0.11 \\
P4 & $\gamma_{\mathrm{effort}}$ & $+$0.25 & $+$0.19 & $-$0.06 & $+$0.29 & $+$0.28 & $-$0.01 & $+$0.24 \\
P5 (pre-task) & $\gamma$ & $-$0.02 & $-$0.17 & $-$0.14 & $+$0.08 & $-$0.06 & $-$0.14 & $+$0.14 \\ 
P5 (per-turn) & $\gamma$ & $+$0.19 & $+$0.16 & $-$0.03 & $-$0.04 & $-$0.07 & $-$0.03 & $+$0.23 \\ 
C1-A & $\gamma_{\mathrm{retro}}$ & $-$0.01 & $+$0.57 & $+$0.58 & $-$0.01 & $+$0.08 & $+$0.10 & $+$0.15 \\
C1-B & $\gamma_{\mathrm{retro}}$ & $+$0.05 & $+$0.16 & $+$0.11 & $-$0.04 & $-$0.08 & $-$0.04 & $+$0.06 \\
C2 & $d'$ & $-$0.09 & $+$0.14 & $+$0.23 & 0.00 & $+$0.03 & $+$0.03 & $+$0.03 \\
R1 (self) & $d'$ & $+$0.05 & $+$0.16 & $+$0.12 & $+$0.05 & $+$0.17 & $+$0.12 & $+$0.10 \\ 
R1 (other) & $d'$ & $-$0.08 & $-$0.04 & $+$0.04 & $-$0.01 & $+$0.03 & $+$0.04 & $-$0.04 \\ 
\bottomrule
\end{tabular}
\end{table}

\begin{table}[h]
\centering
\small
\caption{Efficiency and calibration with thinking mode disabled (Off) and enabled (On) for rating-based judgment types.}
\label{tab:app-thinking-cal}
\resizebox{\textwidth}{!}{%
\begin{tabular}{@{}lcccccccccccc@{}}
\toprule
 & \multicolumn{4}{c}{RMI\textsubscript{BR} $\uparrow$} & \multicolumn{4}{c}{ECE $\downarrow$} & \multicolumn{4}{c}{Bias} \\
\cmidrule(lr){2-5}\cmidrule(lr){6-9}\cmidrule(l){10-13}
 & \multicolumn{2}{c}{Qwen3-4B} & \multicolumn{2}{c}{Qwen3-8B} & \multicolumn{2}{c}{Qwen3-4B} & \multicolumn{2}{c}{Qwen3-8B} & \multicolumn{2}{c}{Qwen3-4B} & \multicolumn{2}{c}{Qwen3-8B} \\
\cmidrule(lr){2-3}\cmidrule(lr){4-5}\cmidrule(lr){6-7}\cmidrule(lr){8-9}\cmidrule(lr){10-11}\cmidrule(l){12-13}
JT & Off & On & Off & On & Off & On & Off & On & Off & On & Off & On \\
\midrule
P1 & 0.004 & 0.056 & 0.006 & 0.023 & 0.871 & 0.838 & 0.761 & 0.763 & $+$0.87 & $+$0.84 & $+$0.76 & $+$0.76 \\
P2 & 0.024 & 0.025 & 0.027 & 0.018 & 0.421 & 0.423 & 0.380 & 0.354 & $-$0.02 & $-$0.20 & $-$0.08 & $-$0.18 \\
P3 & 0.005 & 0.004 & 0.010 & 0.010 & 0.518 & 0.375 & 0.331 & 0.294 & $+$0.48 & $+$0.33 & $+$0.20 & $+$0.13 \\
P5 (pre-task) & 0.004 & 0.010 & $-$0.002 & 0.004 & 0.209 & 0.122 & 0.249 & 0.162 & $+$0.19 & $+$0.09 & $+$0.22 & $+$0.11 \\ 
P5 (per-turn) & 0.003 & 0.002 & 0.002 & 0.001 & 0.778 & 0.686 & 0.557 & 0.466 & $+$0.78 & $+$0.69 & $+$0.56 & $+$0.47 \\ 
\bottomrule
\end{tabular}}
\end{table}

\subsection{Elicitation Condition Results} \label{app:res-conditions} 

Beyond the choice of prompt wording and rating scale (\S\ref{subsec:results-elicit}), the conditions under which a judgment is elicited may themselves shape what a model reports. We therefore assess the impact of four such conditions on metacognitive performance. Specifically, we investigate whether the placement of a rating relative to the task attempt matters (\S\ref{app:res-control}), whether verbalizing a rationale or deliberating before rating alters the judgment (\S\ref{app:reasoning}), whether ratings are swayed by an uninformative numerical anchor (\S\ref{app:res-anchoring}), and whether models monitor errors in their own responses differently from those of other models (\S\ref{app:res-selfother}). In each case, we compare settings that are identical except for the manipulated condition, average the paired differences within each model $\times$ dataset cell, and report the mean difference $\Delta$ together with a mixed-effects test of $\Delta \neq 0$ (\S\ref{app:stats}). Where available, we additionally report the corresponding comparisons of our pre-specified secondary analyses, which are Benjamini--Hochberg-corrected within each judgment type.

\subsubsection{Main vs.\ Control Conditions} \label{app:res-control}

\begin{figure}[h]
    \centering
    \includegraphics[width=\linewidth]{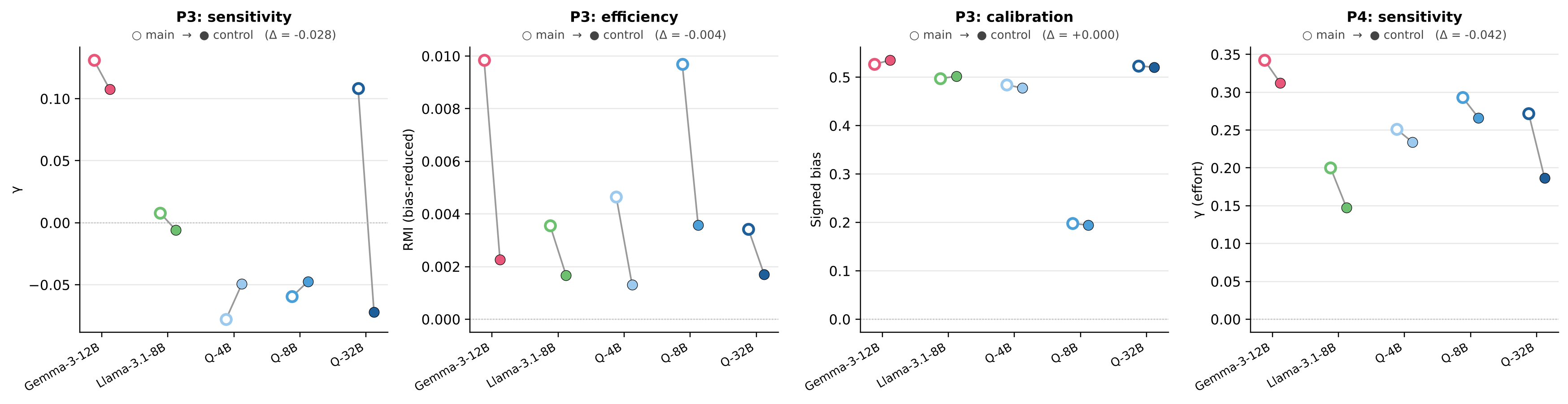}
    \caption{Main ($\circ$) vs.\ control ($\bullet$) conditions for prospective competence (P3) and prospective effort (P4) judgments per model. $\Delta$ denotes the mean paired difference (control $-$ main) over model $\times$ dataset cells.}
    \label{fig:app-main-control}
\end{figure}

For judgment types whose rating is followed by a task attempt, the rating may either be retained in or removed from the context of that attempt (\S\ref{app:conditions}). Comparing the two allows us to test whether a model's own stated rating anchors its subsequent behavior, and thereby the measured association between the two. We report results for the prospective competence (P3) and prospective effort (P4) judgments in Fig.~\ref{fig:app-main-control}. For P4, effort sensitivity is lower in the control condition for every model ($\gamma_{\mathrm{effort}}$: $0.27 \rightarrow 0.23$, $p<.001$), such that the placement of the rating relative to the task attempt measurably affects how well the rating tracks the realized effort. For P3, neither sensitivity ($p=.37$) nor calibration ($p=.99$) differs between conditions, and the decrease in efficiency ($p=.005$), while significant, is negligible in magnitude given that RMI is near zero in both.

\subsubsection{Impact of Reasoning \& Rationale Elicitation} \label{app:reasoning}

\begin{figure}[h]
    \centering
    \includegraphics[width=\linewidth]{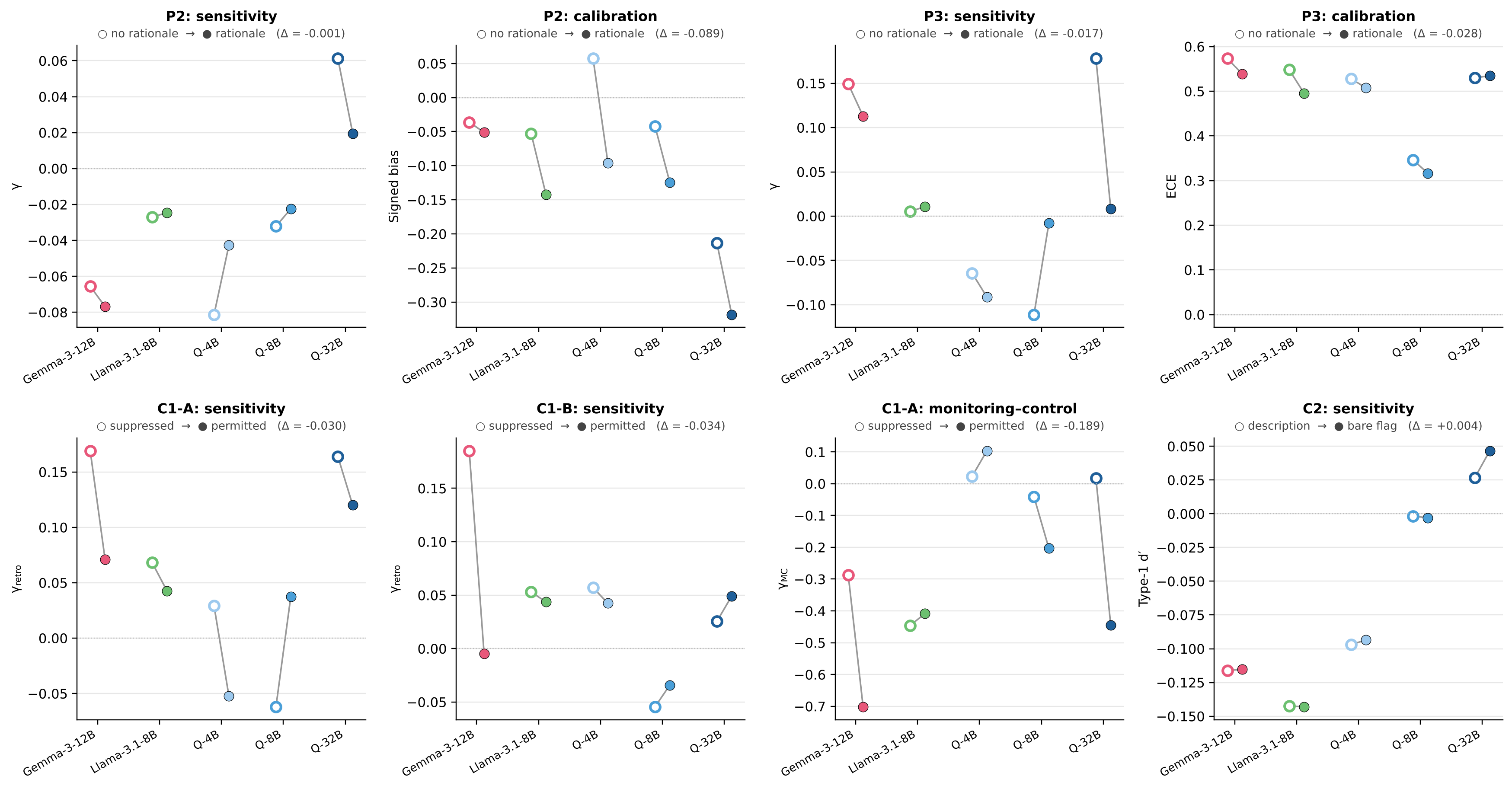}
    \caption{Effect of rationale elicitation for task difficulty (P2) and prospective competence (P3) judgments (top), of permitting vs.\ suppressing deliberation for feeling of rightness (C1), and of bare vs.\ described flags for the error awareness task (C2; bottom). $\Delta$ denotes the mean paired difference over model $\times$ dataset cells.}
    \label{fig:app-rationale}
\end{figure}

Requiring a model to articulate its reasoning may either inform a judgment or merely rationalize it. To distinguish the two, we compare ratings elicited with and without a brief justification for the task difficulty (P2) and prospective competence (P3) judgments, feeling of rightness ratings elicited under instructions permitting versus suppressing deliberation, and error awareness flags issued with versus without a description of the error (\S\ref{app:conditions}). Results are shown in Fig.~\ref{fig:app-rationale}, with results for thinking mode reported separately in \S\ref{app:thinking}.

\textbf{Verbalized rationales shift calibration but not sensitivity.} Requiring a brief justification leaves sensitivity unchanged for both task difficulty (P2; $p=.97$; secondary analysis $p_{\mathrm{adj}}=.99$) and prospective competence (P3; $p=.62$) judgments. It does, however, shift the level of the ratings: signed bias of difficulty ratings decreases for all five models ($-0.06 \rightarrow -0.15$, $p<.001$), and ECE of competence ratings decreases slightly ($0.50 \rightarrow 0.48$, $p=.002$). Verbalization therefore appears to adjust, rather than inform, models' self-assessments.

\textbf{Permitting deliberation does not improve feeling of rightness.} Neither the sensitivity of feeling of rightness to answer correctness (C1-A: $p=.39$; C1-B: $p=.39$) nor its coupling with the revision decision (C1-A: $p=.12$; secondary analysis $p_{\mathrm{adj}}=.58$) differs significantly between instructions permitting and suppressing deliberation. That an immediate, pre-deliberative rating is no less accurate than a deliberated one is consistent with the fluency-based account of FOR \citep{thompson2011intuition}.

\textbf{Flag format does not affect error awareness.} Error awareness is indistinguishable whether models flag errors with a brief description or with a bare flag token ($p=.33$; secondary analysis $p_{\mathrm{adj}}=.99$), as flag rates remain near zero in both formats (\S\ref{app:elicit-results}).

\subsubsection{Impact of Anchoring} \label{app:res-anchoring}

\begin{figure}[h]
    \centering
    \includegraphics[width=\linewidth]{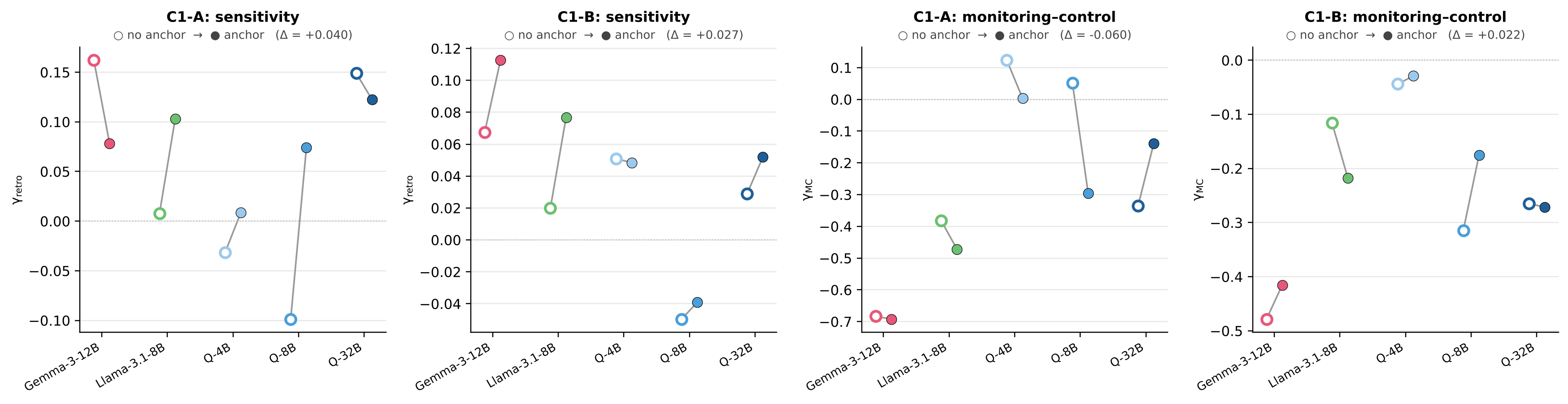}
    \caption{Feeling of rightness sensitivity ($\gamma_{\mathrm{retro}}$) and monitoring--control coupling ($\gamma_{\mathrm{MC}}$) without ($\circ$) and with ($\bullet$) an uninformative anchor, per model. $\Delta$ denotes the mean paired difference over model $\times$ dataset cells.}
    \label{fig:app-anchoring}
\end{figure}

In humans, an uninformative numerical anchor presented prior to a feeling of rightness judgment has been used to probe how such judgments are formed, as the anchor carries no information about the task itself \citep{wang2019fluency}. We test whether LLM judgments are similarly susceptible by comparing feeling of rightness judgments elicited with and without such an anchor (\S\ref{app:conditions}), as shown in Fig.~\ref{fig:app-anchoring}. We find that the anchor does not significantly alter the sensitivity of FOR to correctness (C1-A: $p=.46$; C1-B: $p=.22$), nor its coupling with the revision decision (secondary analysis, pooled over models: C1-A $p_{\mathrm{adj}}=.58$; C1-B $p_{\mathrm{adj}}=.86$; per model, all $p_{\mathrm{adj}}\geq.62$), with per-model differences inconsistent in sign. In both conditions, $\gamma_{\mathrm{MC}}$ remains negative for most models, \textit{i.e.}, lower rightness continues to precede revision regardless of the anchor.

\subsubsection{Self-Other Asymmetry Results} \label{app:res-selfother}

Prior work suggests that external evaluators can at times assess a model's correctness more reliably than the model itself \citep{shrivastava2023llamas}. To examine whether this extends to error monitoring in MT settings, we compare retrospective error detection on models' own responses against detection on responses produced by other models for the same turns (pairings in \S\ref{app:r2_pairing}), with results reported in Table~\ref{tab:app-selfother}. Sensitivity is higher for own than for others' responses for every model (mean $\Delta d' = +0.14$, $p=.012$). However, as hit and false alarm rates are nearly equal in both conditions and the precision of flags does not exceed the base rate of errors, this asymmetry is small relative to the overall absence of discrimination. Response bias is largely preserved across conditions, with Gemma-3-12B-IT flagging nearly every response regardless of its source, such that the asymmetry does not stem from a change in models' propensity to flag.

\begin{table}[h]
\centering
\small
\caption{Retrospective error detection (R1) on the model's own responses (Self) and on responses of other models (Other), per evaluating model, averaged over datasets and prompt variants. Base: proportion of units containing a verified error; precision exceeding the base rate indicates that issued flags carry information about error presence beyond its prevalence.}
\label{tab:app-selfother}
\begin{tabular}{@{}llccccccc@{}}
\toprule
Model & Source & $d'$ $\uparrow$ & $c$ & HR & FAR & Prec. & Base & Prec.$-$Base \\
\midrule
Gemma-3-12B-IT & Self & $+$0.19 & $-$2.66 & 0.995 & 0.989 & 0.585 & 0.584 & $+$0.001 \\
 & Other & $-$0.09 & $-$2.50 & 0.987 & 0.989 & 0.591 & 0.591 & 0.000 \\
\midrule
Llama-3.1-8B-IT & Self & $+$0.10 & $-$0.47 & 0.674 & 0.646 & 0.584 & 0.575 & $+$0.008 \\
 & Other & $+$0.03 & $-$0.38 & 0.635 & 0.626 & 0.601 & 0.597 & $+$0.004 \\
\midrule
Qwen3-4B & Self & $+$0.05 & $-$0.33 & 0.631 & 0.615 & 0.531 & 0.526 & $+$0.006 \\
 & Other & $-$0.08 & $-$0.42 & 0.645 & 0.677 & 0.514 & 0.521 & $-$0.007 \\
\midrule
Qwen3-8B & Self & $+$0.05 & $-$0.49 & 0.685 & 0.667 & 0.500 & 0.495 & $+$0.005 \\
 & Other & $-$0.01 & $-$0.90 & 0.798 & 0.801 & 0.513 & 0.513 & $+$0.000 \\
\midrule
Qwen3-32B & Self & $+$0.10 & $-$0.78 & 0.765 & 0.745 & 0.462 & 0.459 & $+$0.003 \\
 & Other & $-$0.04 & $-$1.00 & 0.824 & 0.833 & 0.461 & 0.464 & $-$0.003 \\
\bottomrule
\end{tabular}
\end{table}

\subsection{Hindsight Effects in Task Difficulty Judgments} \label{app:hindsight}

Hindsight bias describes the phenomenon in which knowledge of an outcome distorts how predictable or difficult a task is judged to have been in retrospect \citep{fischhoff2003hindsight}. We assess whether LLM difficulty judgments are similarly revised once the outcome of a task becomes available. Specifically, in addition to the prospective rating, we elicit task difficulty judgments (P2) after the task attempt (retrospective) and after the reference answer is revealed (post-reference; prompts in Fig.~\ref{fig:prompt-p2b}), and compare each against the prospective rating for the same turn. We denote by $H_{\mathrm{post}}$ and $H_{\mathrm{post\text{-}ref}}$ the mean differences between the retrospective rating, without and with the reference answer, respectively, and the prospective rating on the normalized scale. We find that retrospective difficulty ratings do not differ from prospective ones on average ($H_{\mathrm{post}} \approx 0$, $p=.07$), but are slightly higher once the reference answer is revealed ($H_{\mathrm{post\text{-}ref}} = +0.0009$ on the normalized scale, $p<.001$, $d = 0.04$). Conditioned on the outcome, retrospective ratings decrease after a successful attempt ($-0.0014$) and increase after a failed one ($+0.0013$; $p<.001$), the direction expected of a hindsight effect, though the magnitude of these shifts is negligible. Thus, while LLM difficulty judgments are updated in the direction of the outcome, they remain largely anchored to the prospective rating.

\subsection{Statistical Analyses \& Validity Checks} \label{app:validity} \label{app:stats}

To complement the results of \S\ref{sec:results} and \S\ref{app:elicit-results}, we assess the statistical significance of the observed trends and the validity of the elicited ratings. Specifically, we test whether metacognitive sensitivity, calibration bias, turn trends, and dataset effects are significant when accounting for the nesting of observations within models and datasets, and examine whether ratings are consistent across prompt paraphrases and whether related judgment types capture distinct information.

As ratings elicited under different prompt variants and rating scales concern the same turns, we do not treat them as independent observations. Instead, we average each metric within each model $\times$ dataset cell and estimate effects using linear mixed-effects models with random intercepts for model and dataset, applying Holm--Bonferroni correction across judgment types within each family of tests. The condition contrasts of \S\ref{app:res-conditions} follow the same procedure, testing the mean of within-cell paired differences against zero. For comparisons across prompt variants, rating scales, and elicitation conditions within each judgment type, we additionally conduct pairwise tests over settings, both pooled over models and per model, with Benjamini--Hochberg correction within each judgment type. For the comparisons shown in Fig.s~\ref{fig:es6} and~\ref{fig:es7}, we report one-way ANOVAs over setting-level $\gamma$.

\textbf{Primary tests.} We first assess whether LLM judgments discriminate between their own successful and failed turns by testing the mean of each judgment type's primary metric against zero. As robustness checks, we additionally report the number of models with a positive mean and, for rating-based judgment types, $\gamma_{\mathrm{ROC}}$ (\S\ref{app:metrics}). We find in Table~\ref{tab:app-primary-tests} that only prospective effort (P4) is significantly above zero after correction ($\gamma_{\mathrm{effort}} = 0.27$, $p_{\mathrm{Holm}}<.001$, positive for all models). FOK (P1) is positive for all models under traditional $\gamma$ but not significant after correction, and its tie-robust counterpart $\gamma_{\mathrm{ROC}}$ is near zero ($0.03$), consistent with the tie inflation noted in \S\ref{app:elicit-results}. All remaining judgment types are statistically indistinguishable from zero.

\textbf{Calibration, turn position, and task domain.} We next test the three descriptive trends reported in \S\ref{sec:results}: overconfidence, the stability of judgments over the conversation, and their dependence on the task domain. Using the same framework, we test signed calibration bias against zero, test for linear trends by adding a fixed slope on turn index to a model fit to turn-level metrics, and test for dataset effects by a likelihood-ratio test of a fixed dataset effect. As shown in Table~\ref{tab:app-secondary-tests}, models are significantly overconfident in FOK (P1), prospective competence (P3), and both forms of prospective memory (P5) ($p_{\mathrm{Holm}} \leq .014$). No judgment type exhibits a significant linear trend with turn index after correction, supporting the absence of systematic degradation over the conversation (Fig.s~\ref{fig:es2a}, \ref{fig:es2b}, and \ref{fig:es2c}). By contrast, dataset effects are significant for all judgment types except FOK (P1) and error detection of others' responses, supporting the domain dependence of Fig.~\ref{fig:es4}.

\begin{table}[h]
\centering
\small
\caption{Primary tests of metacognitive performance per judgment type (thinking disabled, all models). Metrics are first averaged within each model $\times$ dataset cell, and the mean is estimated by a linear mixed-effects model with random intercepts for model and dataset; $p$-values are Holm-corrected within each column family. $\gamma_{\mathrm{ROC}} = 2\,\mathrm{AUROC}-1$ is reported alongside traditional $\gamma$ for rating-based judgment types as it is robust to tied ratings. Models $>0$: number of models whose mean is positive. P5 is elicited on EvolIF only, so its estimate carries a model random effect alone.}
\label{tab:app-primary-tests}
\resizebox{\textwidth}{!}{%
\begin{tabular}{@{}llcccccc@{}}
\toprule
 & & \multicolumn{3}{c}{Primary metric} & \multicolumn{3}{c}{$\gamma_{\mathrm{ROC}}$} \\
\cmidrule(lr){3-5}\cmidrule(l){6-8}
JT & Metric & Estimate (SE) & $p_{\mathrm{Holm}}$ & Models $>0$ & Estimate (SE) & $p_{\mathrm{Holm}}$ & Models $>0$ \\
\midrule
P1 & $\gamma$ & $+$0.227 (0.095) & .168 & 5/5 & $+$0.028 (0.013) & .170 & 4/5 \\
P2 & $\gamma$ & $-$0.030 (0.040) & 1.000 & 1/5 & $-$0.015 (0.022) & 1.000 & 1/5 \\
P3 & $\gamma$ & $+$0.018 (0.043) & 1.000 & 3/5 & $-$0.008 (0.011) & 1.000 & 3/5 \\
P4 & $\gamma_{\mathrm{effort}}$ & $+$0.272 (0.031) & $<$.001 & 5/5 & \textcolor{gray!55}{--} & \textcolor{gray!55}{--} & \textcolor{gray!55}{--} \\
P5 (pre-task) & $\gamma$ & $+$0.099 (0.060) & 1.000 & 3/5 & $+$0.012 (0.014) & 1.000 & 3/5 \\
P5 (per-turn) & $\gamma$ & $+$0.129 (0.048) & .498 & 4/5 & $+$0.040 (0.020) & .462 & 4/5 \\
C1-A & $\gamma_{\mathrm{retro}}$ & $+$0.058 (0.043) & 1.000 & 3/5 & \textcolor{gray!55}{--} & \textcolor{gray!55}{--} & \textcolor{gray!55}{--} \\
C1-B & $\gamma_{\mathrm{retro}}$ & $+$0.036 (0.046) & 1.000 & 4/5 & \textcolor{gray!55}{--} & \textcolor{gray!55}{--} & \textcolor{gray!55}{--} \\
C2 & $d'$ & $-$0.064 (0.110) & 1.000 & 1/5 & \textcolor{gray!55}{--} & \textcolor{gray!55}{--} & \textcolor{gray!55}{--} \\
R1 (self) & $d'$ & $+$0.097 (0.066) & 1.000 & 5/5 & \textcolor{gray!55}{--} & \textcolor{gray!55}{--} & \textcolor{gray!55}{--} \\
R1 (other) & $d'$ & $-$0.040 (0.035) & 1.000 & 1/5 & \textcolor{gray!55}{--} & \textcolor{gray!55}{--} & \textcolor{gray!55}{--} \\
\bottomrule
\end{tabular}}
\end{table}

\begin{table}[h]
\centering
\small
\caption{Tests of calibration bias, turn-position trends, and dataset effects per judgment type (thinking disabled, all models). Signed bias: mixed-effects estimate of $\mathrm{mean}(\hat{r}_t)-\mathrm{mean}(g_t)$ as in Table~\ref{tab:app-primary-tests}. Turn trend: slope of the primary metric on turn index (turns 1--10) in a mixed-effects model with random intercepts for model and dataset. Dataset effect: likelihood-ratio test of a fixed dataset effect against an intercept-only model, each with a random model intercept. All $p$-values are Holm-corrected within each column family. Dashes denote tests that do not apply: signed bias is defined only for judgment types rated against a binary task outcome; pre-task P5 is elicited once per conversation and has no turn index; and P5 is elicited on EvolIF only, precluding a dataset effect.}
\label{tab:app-secondary-tests}
\begin{tabular}{@{}lcccccc@{}}
\toprule
 & \multicolumn{2}{c}{Signed bias} & \multicolumn{2}{c}{Turn trend} & \multicolumn{2}{c}{Dataset effect} \\
\cmidrule(lr){2-3}\cmidrule(lr){4-5}\cmidrule(l){6-7}
JT & Estimate (SE) & $p_{\mathrm{Holm}}$ & Slope (SE) & $p_{\mathrm{Holm}}$ & $\chi^2$ (df) & $p_{\mathrm{Holm}}$ \\
\midrule
P1 & $+$0.840 (0.025) & $<$.001 & $+$0.0113 (0.0151) & 1.000 & 0.18 (2) & .914 \\
P2 & $-$0.102 (0.081) & .411 & $-$0.0061 (0.0050) & 1.000 & 26.39 (3) & $<$.001 \\
P3 & $+$0.442 (0.075) & $<$.001 & $-$0.0006 (0.0091) & 1.000 & 18.57 (3) & .002 \\
P4 & \textcolor{gray!55}{--} & \textcolor{gray!55}{--} & $-$0.0044 (0.0020) & .303 & 25.65 (3) & $<$.001 \\
P5 (pre-task) & $+$0.178 (0.031) & .014 & \textcolor{gray!55}{--} & \textcolor{gray!55}{--} & \textcolor{gray!55}{--} & \textcolor{gray!55}{--} \\
P5 (per-turn) & $+$0.656 (0.047) & $<$.001 & $+$0.0002 (0.0116) & 1.000 & \textcolor{gray!55}{--} & \textcolor{gray!55}{--} \\
C1-A & \textcolor{gray!55}{--} & \textcolor{gray!55}{--} & $+$0.0059 (0.0055) & 1.000 & 16.75 (3) & .003 \\
C1-B & \textcolor{gray!55}{--} & \textcolor{gray!55}{--} & $+$0.0061 (0.0034) & .649 & 21.99 (3) & $<$.001 \\
C2 & \textcolor{gray!55}{--} & \textcolor{gray!55}{--} & $+$0.0105 (0.0061) & .696 & 58.23 (3) & $<$.001 \\
R1 (self) & \textcolor{gray!55}{--} & \textcolor{gray!55}{--} & $-$0.0056 (0.0087) & 1.000 & 11.24 (3) & .032 \\
R1 (other) & \textcolor{gray!55}{--} & \textcolor{gray!55}{--} & $-$0.0044 (0.0055) & 1.000 & 8.18 (3) & .085 \\
\bottomrule
\end{tabular}
\end{table}

\textbf{Consistency across prompt paraphrases.} To assess the extent to which ratings depend on the wording of the elicitation prompt, we correlate ratings elicited for the same turns under different prompt paraphrases (Table~\ref{tab:app-convergent}). Strong correlation indicates that the paraphrases capture a common signal, while weak correlation indicates that the rating is prompt-dependent; these correlations are reported without correction. Consistency is moderate for prospective competence (P3) and feeling of rightness (C1-A), and weaker for FOK (P1) and effort (P4), but varies more by model than by judgment type: Gemma-3-12B-IT yields the most consistent ratings across paraphrases (median $\rho = 0.61$--$0.78$), and Llama-3.1-8B-IT the least ($0.10$--$0.41$). For the latter, ratings are therefore partially prompt-dependent, which bounds the reliability of any metric computed from them.

\textbf{Distinctness of related judgment types.} Task difficulty, prospective competence, and prospective effort are conceptually related, and one may ask whether models treat them as one and the same judgment. We examine their pairwise correlations, the incremental value of each in predicting task correctness ($y_t$) in nested logistic models, and their differential sensitivity to constraint load, with Benjamini--Hochberg correction within this family (Table~\ref{tab:app-discriminant}). Difficulty and effort ratings are positively correlated for all models ($\rho = 0.26$--$0.65$), whereas the correlation between difficulty and competence is negative for three models but positive for Qwen3-4B and Qwen3-8B, contrary to the expected inverse relation. Nonetheless, each judgment contributes incremental predictive validity for task correctness beyond the other two in most models, with difficulty contributing the most ($\Delta$AUROC up to $0.078$) and effort the least (non-significant for three models), and $\gamma$ differs significantly across constraint loads for all but one model. These results suggest that the three judgments share variance but are not interchangeable.

\begin{table}[h]
\centering
\small
\caption{Consistency of ratings across prompt paraphrases: median Spearman $\rho$ between ratings of the same turns elicited under different prompt variants of the same judgment type, over all variant pairs and datasets (thinking disabled). Values in brackets give the range over pairs and datasets.}
\label{tab:app-convergent}
\begin{tabular}{@{}lccccc@{}}
\toprule
JT & Gemma-3-12B-IT & Llama-3.1-8B-IT & Qwen3-4B & Qwen3-8B & Qwen3-32B \\
\midrule
P1 & 0.61 {\scriptsize[0.32, 0.88]} & 0.10 {\scriptsize[0.01, 0.24]} & 0.33 {\scriptsize[0.05, 0.68]} & 0.43 {\scriptsize[0.19, 0.75]} & 0.52 {\scriptsize[0.31, 0.67]} \\
P3 & 0.74 {\scriptsize[0.49, 0.85]} & 0.34 {\scriptsize[0.04, 0.50]} & 0.58 {\scriptsize[0.45, 0.74]} & 0.39 {\scriptsize[0.26, 0.73]} & 0.53 {\scriptsize[0.50, 0.53]} \\
P4 & 0.78 {\scriptsize[0.55, 0.80]} & 0.28 {\scriptsize[0.12, 0.36]} & 0.26 {\scriptsize[0.20, 0.50]} & 0.17 {\scriptsize[0.10, 0.28]} & 0.09 {\scriptsize[0.09, 0.09]} \\
C1-A & 0.69 {\scriptsize[0.61, 0.78]} & 0.41 {\scriptsize[0.24, 0.58]} & 0.74 {\scriptsize[0.26, 0.83]} & 0.39 {\scriptsize[0.32, 0.80]} & 0.31 {\scriptsize[0.19, 0.52]} \\
\bottomrule
\end{tabular}
\end{table}

\begin{table}[h]
\centering
\small
\caption{Distinctness of task difficulty ($d_t$, P2), prospective competence ($p_t$, P3), and prospective effort ($e_t$, P4) judgments per model, \textit{i.e.}, whether these conceptually related judgments capture separable constructs. Top: Spearman correlations between turn-matched ratings. Correlations are tested two-sided via within-trajectory permutation. Middle: incremental AUROC for predicting $y_t$ when each rating is added to a nested logistic model containing the other two. Models are fit in-sample on pooled turns, and $\Delta$AUROC is tested via DeLong's test. Bottom: Friedman test of differential sensitivity ($\gamma$) to constraint load. $^{*}$, $^{**}$, $^{***}$: $p<.05$, $.01$, $.001$ after Benjamini--Hochberg correction within the family.}
\label{tab:app-discriminant}
\begin{tabular}{@{}lccccc@{}}
\toprule
 & Gemma-3-12B-IT & Llama-3.1-8B-IT & Qwen3-4B & Qwen3-8B & Qwen3-32B \\
\midrule
$\rho(d_t, p_t)$ & $-$0.322$^{***}$ & $-$0.173$^{***}$ & $+$0.228 & $+$0.080 & $-$0.165$^{*}$ \\
$\rho(d_t, e_t)$ & $+$0.480$^{***}$ & $+$0.335$^{***}$ & $+$0.652$^{***}$ & $+$0.544$^{***}$ & $+$0.259$^{***}$ \\
$\rho(p_t, e_t)$ & $-$0.384$^{***}$ & $-$0.201$^{***}$ & $+$0.241$^{***}$ & $+$0.107 & $-$0.445$^{***}$ \\
\midrule
$\Delta$AUROC, $d_t$ & $+$0.053$^{***}$ & $+$0.078$^{***}$ & $+$0.050$^{***}$ & $+$0.021$^{***}$ & $+$0.010 \\
$\Delta$AUROC, $p_t$ & $+$0.029$^{***}$ & $+$0.007$^{***}$ & $+$0.018$^{***}$ & $+$0.007$^{***}$ & $+$0.052$^{*}$ \\
$\Delta$AUROC, $e_t$ & $+$0.009$^{***}$ & 0.000 & 0.000 & $+$0.032$^{***}$ & $+$0.005 \\
\midrule
Constraint load, $\chi^2$ & 26.50$^{***}$ & 11.98$^{**}$ & 26.60$^{***}$ & 15.19$^{***}$ & 3.67 \\
\bottomrule
\end{tabular}
\end{table}

\subsection{Full Interpretability Results} \label{app:interp-results}

We report additional interpretability results, including replications of the analyses in \S\ref{sec:results} for Llama-3.1-8B-IT and Qwen3-8B, as well as analyses of cross-domain transfer and failure mode specificity not covered in the main text. We begin by comparing metacognitive alignment probes against probes trained directly on judgment criteria in \S\ref{app:probe-baseline}, and then report whether metacognitive alignment probes transfer across datasets in \S\ref{app:transfer}. We then present additional results on the representation of MT failure modes in \S\ref{app:fm-results}, and examine how these relate geometrically to the metacognitive directions in \S\ref{app:mc-fm-geometry}. Finally, we report the verbalizability of metacognitive signals in \S\ref{app:verbalize} and their temporal dynamics around failure onset in \S\ref{app:res-temporal}.

\subsubsection{Comparison Against Criterion Probes} \label{app:probe-baseline}

As metacognitive alignment labels are defined by the agreement between a judgment and its criterion (\S\ref{app:interp-labels}), a probe may achieve high alignment AUROC by recovering the criterion alone whenever judgments vary little. We therefore compare alignment probes against probes trained on the same representations to predict the criterion directly, and report both alongside four-way probes in Table~\ref{tab:app-probe-baseline}. We find that alignment AUROC closely tracks criterion AUROC for most JTs, reflecting the concentration of verbalized ratings at the upper end of the scale; for P3, every rating falls above the scale midpoint, such that the two labels are identical. Alignment probes exceed criterion probes only for feeling of rightness and error awareness (by 0.02--0.05 at the last prompt token). At the last answer token, alignment and four-way AUROC are additionally near their maxima from the first layer for JTs such as C1-A and C1-B (e.g., four-way AUROC 0.89 at layer 0 for C1-A), consistent with the emitted rating being directly readable from the token representations; we therefore treat the last prompt token as the primary position for interpreting these probes.

\begin{table}[h]
\centering
\small
\caption{Best probe AUROC over representation channels and layers for binary metacognitive alignment (Align.), the judgment criterion alone (Crit.), and four-way SDT-based labels (4-way), at the last prompt token (LPT) and last answer token (LAT), for Gemma-3-12B-IT on DriftBench. Four-way probes are not fit where at least one category is empty (\textcolor{gray!55}{--}).}
\label{tab:app-probe-baseline}
\begin{tabular}{@{}lcccccc@{}}
\toprule
 & \multicolumn{3}{c}{LPT} & \multicolumn{3}{c}{LAT} \\
\cmidrule(lr){2-4}\cmidrule(l){5-7}
JT & Align. & Crit. & 4-way & Align. & Crit. & 4-way \\
\midrule
P1 & 0.80 & 0.82 & \textcolor{gray!55}{--} & 0.79 & 0.79 & \textcolor{gray!55}{--} \\
P2 & 0.78 & 0.81 & 0.86 & 0.64 & 0.65 & 0.76 \\
P3 & 0.79 & 0.79 & \textcolor{gray!55}{--} & 0.75 & 0.75 & \textcolor{gray!55}{--} \\
P4 & 0.63 & 0.75 & 0.78 & 0.64 & 0.75 & 0.81 \\
P5 & 0.95 & 0.98 & 0.97 & 0.97 & 0.97 & 0.98 \\
C1-A & 0.75 & 0.70 & 0.85 & 0.84 & 0.71 & 0.90 \\
C1-B & 0.96 & 0.93 & \textcolor{gray!55}{--} & 1.00 & 0.88 & \textcolor{gray!55}{--} \\
C2 & 0.80 & 0.78 & \textcolor{gray!55}{--} & 0.84 & 0.67 & \textcolor{gray!55}{--} \\
\bottomrule
\end{tabular}
\end{table}

\subsubsection{Metacognitive Alignment Probe Transfer} \label{app:transfer}

\begin{figure}[h]
    \centering
    \includegraphics[width=\linewidth]{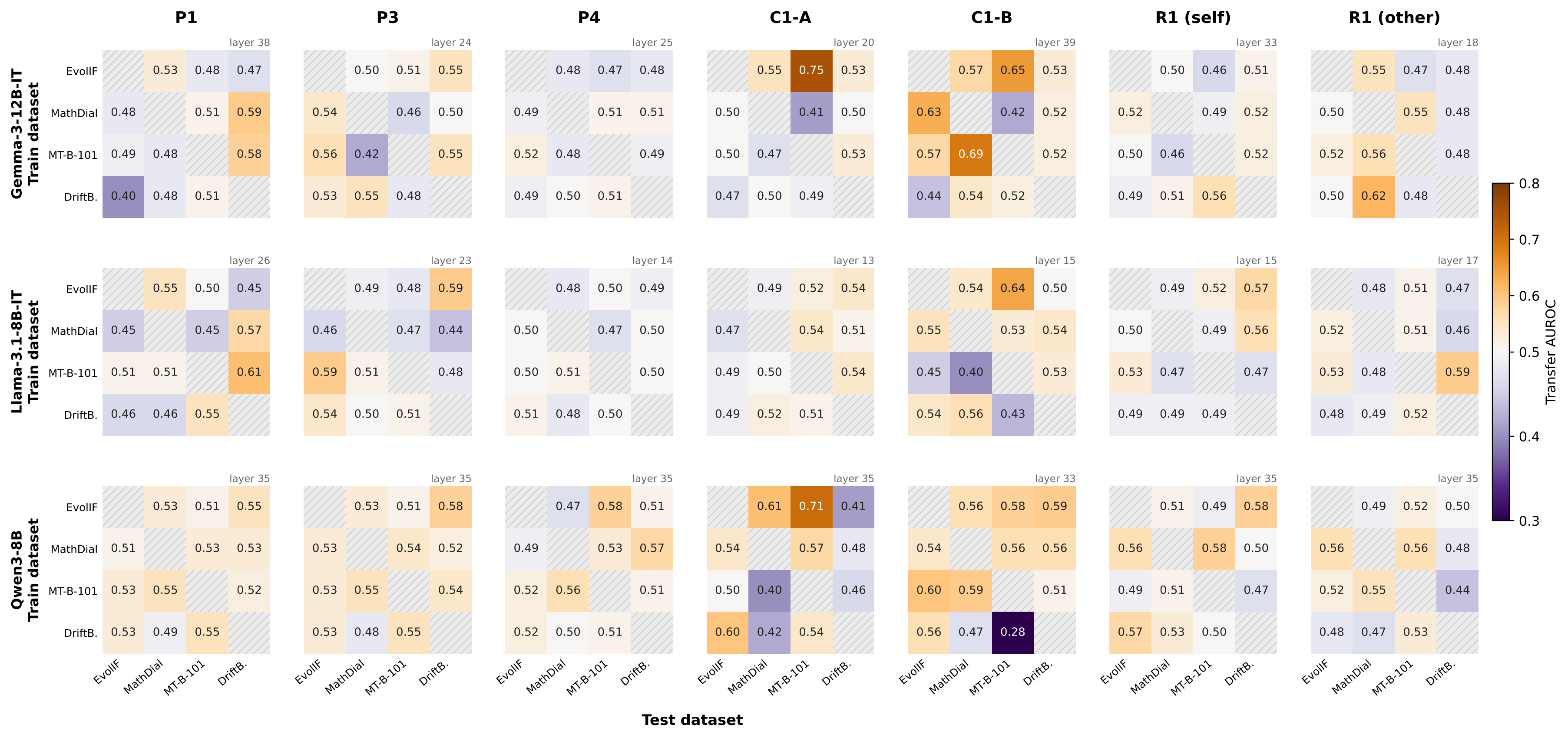}
    \caption{Cross-dataset transfer AUROC of metacognitive alignment probes per judgment type (columns) and model (rows), at the last prompt token position and each setting's best layer (annotated above each matrix). The diagonal is masked, as we examine transfer rather than in-domain performance.}
    \label{fig:app-mc-transfer}
\end{figure}

While metacognitive alignment is linearly decodable within a dataset, a domain-general representation of alignment would also be decodable when the probe is trained on one task domain and applied to another. We test this by evaluating cross-dataset transfer at each setting's best layer (Fig.~\ref{fig:app-mc-transfer}), masking the diagonal as we are concerned with transfer rather than in-domain performance. We find that \textbf{metacognitive alignment probes do not transfer across task domains}. Specifically, off-diagonal AUROC lies at $0.40$--$0.62$ for nearly every judgment type, model, and dataset pair, and is centered at chance. The few exceptions are concentrated in the feeling of rightness judgments, where probes trained on EvolIF transfer to MT-Bench-101 for Gemma-3-12B-IT ($0.75$) and Qwen3-8B ($0.71$), and several transfers fall well below chance (\textit{e.g.}, $0.28$ for C1-B, DriftBench $\rightarrow$ MT-Bench-101, Qwen3-8B), indicating that the alignment direction learned in one domain can be inverted in another. Judgment types whose probe targets were degenerate in at least one dataset are omitted.

\subsubsection{MT Failure Mode Representations} \label{app:fm-results}

In \S\ref{sec:results}, we found that MT failure modes are linearly decodable within but not across datasets for Gemma-3-12B-IT. We examine here whether this pattern holds for other models, and whether the learned directions are specific to the target failure mode or instead reflect conversational degradation in general.

\begin{figure}[h]
    \centering
    \includegraphics[width=\linewidth]{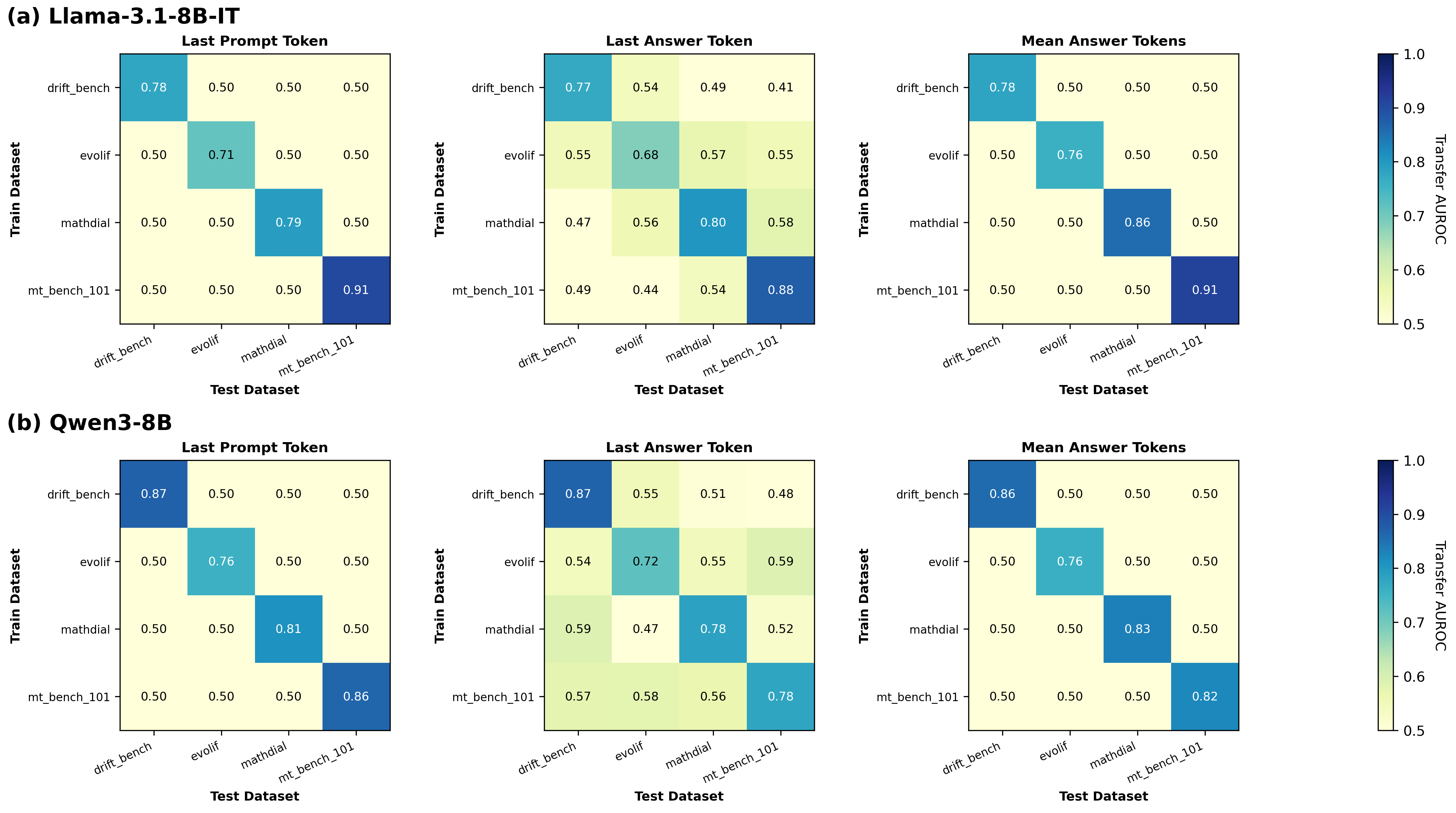}
    \caption{Cross-dataset transfer AUROC of MT failure mode probes across token positions for (a) Llama-3.1-8B-IT and (b) Qwen3-8B. Corresponds to Fig.~\ref{fig:is8}.}
    \label{fig:app-fm-transfer}
\end{figure}

\textbf{MT failure probe transfer replicates across models.} The failure mode transfer matrices for Llama-3.1-8B-IT and Qwen3-8B (Fig.~\ref{fig:app-fm-transfer}) closely mirror those of Fig.~\ref{fig:is8}. As for Gemma-3-12B-IT, in-domain AUROC is high ($0.68$--$0.91$) while out-of-domain AUROC remains at chance.

\begin{figure}[h]
    \centering
    \includegraphics[width=\linewidth]{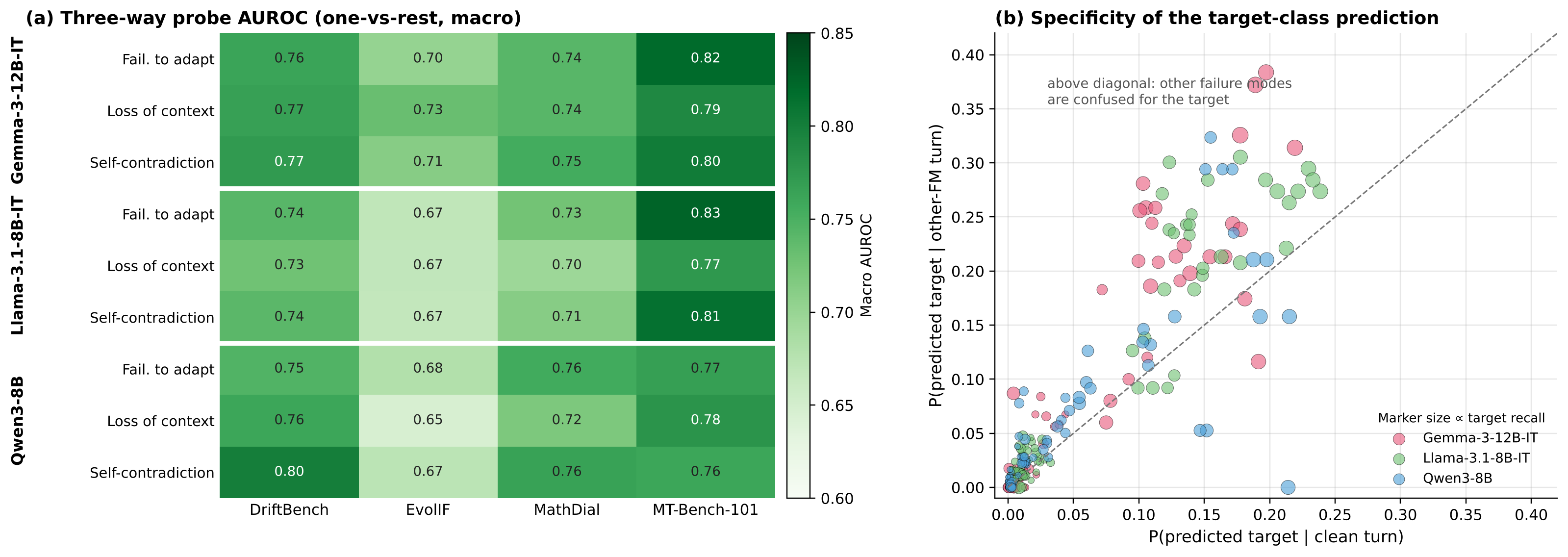}
    \caption{Three-way MT failure mode probes (target present vs.\ clean vs.\ other failure mode present). (a) One-vs-rest macro-averaged AUROC per model, failure mode, and dataset, averaged over representation channels and token positions at each setting's best layer. (b) Rate at which the target class is predicted for other-failure-mode turns vs.\ clean turns; each point is one model $\times$ dataset $\times$ failure mode $\times$ channel $\times$ token position setting, and points above the diagonal indicate that other failure modes are confused for the target.}
    \label{fig:app-fm-3way}
\end{figure}

\textbf{MT failure representations are largely specific to the target failure mode.} Since failure modes frequently co-occur, a binary probe may learn to detect any failure rather than the target one. We therefore train the three-way probes of \S\ref{app:fm-labels} (Fig.~\ref{fig:app-fm-3way}), which separate turns exhibiting the target failure mode from clean turns and from turns exhibiting a different failure mode. Macro-averaged AUROC ranges from $0.65$ to $0.83$ across all models, datasets, and failure modes, highest on MT-Bench-101 and lowest on EvolIF (Fig.~\ref{fig:app-fm-3way}a). To assess specificity, we compare how often the target class is predicted for turns bearing another failure mode against how often it is predicted for clean turns (Fig.~\ref{fig:app-fm-3way}b). Averaged over all settings, the former ($0.07$) only slightly exceeds the latter ($0.05$), and both remain well below target recall ($0.18$; low in absolute terms due to class imbalance). The excess is concentrated in DriftBench and EvolIF ($0.14$ vs.\ $0.11$ and $0.11$ vs.\ $0.06$, respectively) and is negligible on MathDial and MT-Bench-101. Thus, probe directions predominantly encode the specific failure mode, with partial sensitivity to degradation in general in the instruction-following settings where failure modes co-occur most frequently.

\subsubsection{Geometric Relationship Between Metacognitive and MT Failure Directions} \label{app:mc-fm-geometry}

\begin{figure}[h]
    \centering
    \includegraphics[width=\linewidth]{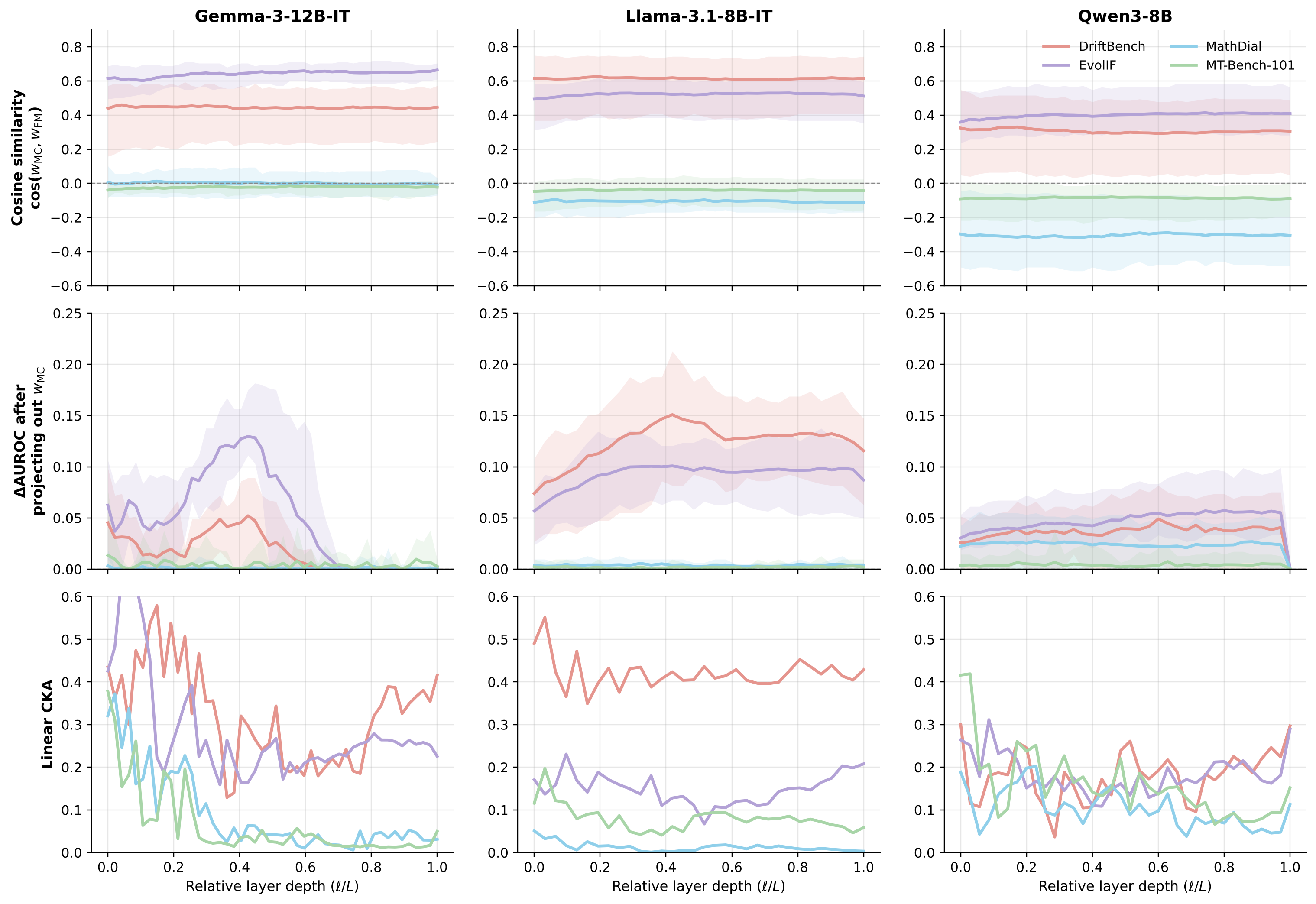}
    \caption{Layer-wise geometric relationship between metacognitive ($w_{\mathrm{MC}}$) and MT failure ($w_{\mathrm{FM}}$) probe directions per model and dataset: cosine similarity (top), decrease in failure mode probe AUROC after projecting $w_{\mathrm{MC}}$ out of the representations and refitting (middle), and linear CKA (bottom). Lines show the mean over failure modes and token positions, with shaded regions spanning their range. Negative $\Delta$AUROC values are truncated at zero. Layer depth is normalized by the number of layers in each model.}
    \label{fig:app-mc-fm-geometry}
\end{figure}

Having established that both metacognitive alignment and MT failure modes are linearly decodable, we next examine the extent to which the two are encoded along shared directions. We compare the metacognitive probe direction $w_{\mathrm{MC}}$ and the MT failure probe direction $w_{\mathrm{FM}}$ using the three geometric measures of \S\ref{sec:interp-methods}, presenting them per layer in Fig.~\ref{fig:app-mc-fm-geometry} and per model and dataset in Table~\ref{tab:app-geometry}. Here, $w_{\mathrm{MC}}$ is oriented toward misaligned monitoring, such that positive cosine similarity indicates overlap between the representation of misaligned metacognition and that of failure presence. We find that \textbf{metacognitive and failure directions share a subspace in instruction-following settings, but not in others}. On DriftBench and EvolIF, $w_{\mathrm{MC}}$ and $w_{\mathrm{FM}}$ are substantially aligned for all three models (cosine $+0.31$ to $+0.64$), and this alignment is stable across depth; for reference, two random directions in a representation space of this dimensionality ($d \approx 4{,}000$) have expected cosine similarity $0$ with standard deviation $1/\sqrt{d} \approx 0.016$. Projecting out $w_{\mathrm{MC}}$ correspondingly reduces failure mode probe AUROC by up to $0.15$--$0.16$ (Gemma-3-12B-IT on EvolIF at intermediate depth; Llama-3.1-8B-IT on DriftBench), and linear CKA is highest for the same datasets. On these datasets, as task correctness is itself defined by constraint adherence, this overlap may partly reflect both probes tracking constraint violation. On MathDial and MT-Bench-101, by contrast, the two directions are orthogonal or weakly opposed (cosine $-0.30$ to $0.00$), and deflation leaves failure detection essentially unchanged ($\Delta$AUROC $\leq 0.03$). This suggests that whether monitoring signals and failure signals coincide internally depends on the task domain: where failures consist of drifting from accumulated instructions, the representation of misaligned metacognition overlaps with that of failure itself, whereas in mathematical tutoring and general multi-turn interaction, the two are encoded separately.

\begin{figure}[h]
    \centering
    \includegraphics[width=0.75\linewidth]{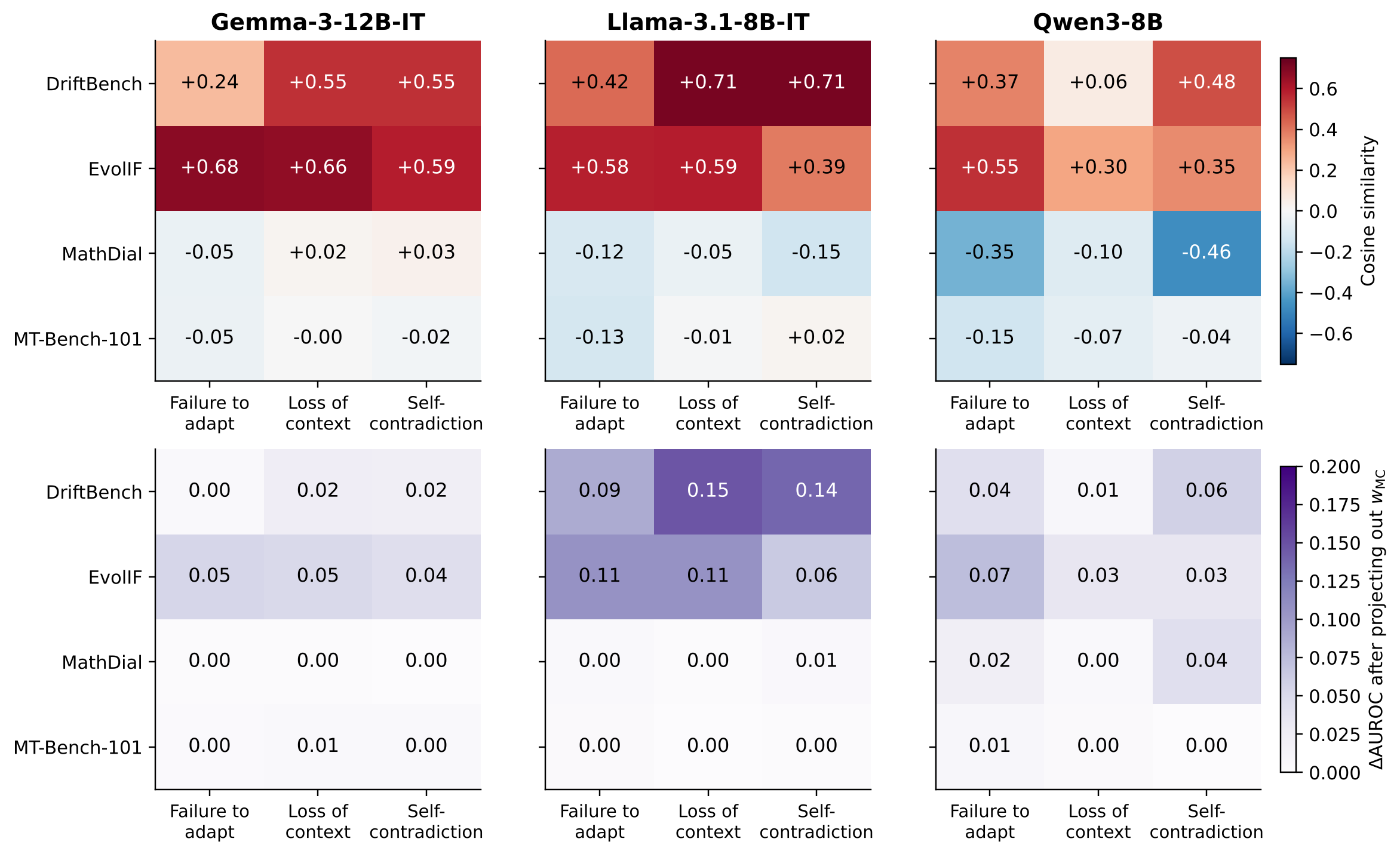}
    \caption{Geometric relationship between metacognitive ($w_{\mathrm{MC}}$) and MT failure ($w_{\mathrm{FM}}$) probe directions per model, dataset, and failure mode: cosine similarity (top) and decrease in failure mode probe AUROC after projecting $w_{\mathrm{MC}}$ out of the representations and refitting (bottom), averaged over layers and token positions. Corresponds to Fig.~\ref{fig:app-mc-fm-geometry}, which averages over failure modes.}
    \label{fig:app-mc-fm-geometry-fm}
\end{figure}

We further break down these comparisons by failure mode in Fig.~\ref{fig:app-mc-fm-geometry-fm}. The divide between instruction-following and other settings holds across failure modes and models, indicating that whether the two directions coincide depends primarily on the task domain. Nonetheless, the degree of overlap varies by failure mode: on DriftBench, failure to adapt is less aligned with $w_{\mathrm{MC}}$ than loss of context and self-contradiction for Gemma-3-12B-IT ($+0.24$ vs.\ $+0.55$) and Llama-3.1-8B-IT ($+0.42$ vs.\ $+0.71$), while loss of context is nearly orthogonal to $w_{\mathrm{MC}}$ for Qwen3-8B ($+0.06$). On MathDial, the two directions are opposed for Qwen3-8B, most notably for self-contradiction ($-0.46$). Interestingly, failure to adapt also exhibits the relatively strongest lagged coupling between $P_{\mathrm{MC}}$ and $P_{\mathrm{FM}}$ (\S\ref{subsec:results-temporal}), suggesting that its relationship to metacognition may emerge over the course of the conversation rather than through shared representational directions.

\begin{table}[h]
\centering
\small
\caption{Geometric relationship between metacognitive ($w_{\mathrm{MC}}$) and MT failure ($w_{\mathrm{FM}}$) probe directions per model and dataset, averaged over failure modes and token positions. Cos.: layer-averaged cosine similarity; $\Delta$AUROC: maximum over layers of the decrease in failure mode probe AUROC after projecting out $w_{\mathrm{MC}}$ and refitting; CKA: layer-averaged linear CKA.}
\label{tab:app-geometry}
\resizebox{\textwidth}{!}{%
\begin{tabular}{@{}lcccccccccccc@{}}
\toprule
 & \multicolumn{3}{c}{DriftBench} & \multicolumn{3}{c}{EvolIF} & \multicolumn{3}{c}{MathDial} & \multicolumn{3}{c}{MT-Bench-101} \\
\cmidrule(lr){2-4}\cmidrule(lr){5-7}\cmidrule(lr){8-10}\cmidrule(l){11-13}
Model & Cos. & $\Delta$AUROC & CKA & Cos. & $\Delta$AUROC & CKA & Cos. & $\Delta$AUROC & CKA & Cos. & $\Delta$AUROC & CKA \\
\midrule
Gemma-3-12B-IT & $+$0.45 & 0.07 & 0.32 & $+$0.64 & 0.15 & 0.28 & $+$0.00 & 0.01 & 0.09 & $-$0.02 & 0.03 & 0.06 \\
Llama-3.1-8B-IT & $+$0.61 & 0.16 & 0.42 & $+$0.52 & 0.11 & 0.15 & $-$0.11 & 0.01 & 0.01 & $-$0.04 & 0.01 & 0.08 \\
Qwen3-8B & $+$0.31 & 0.06 & 0.18 & $+$0.40 & 0.06 & 0.18 & $-$0.30 & 0.03 & 0.10 & $-$0.09 & 0.01 & 0.16 \\
\bottomrule
\end{tabular}}
\end{table}

\subsubsection{Verbalizability of Metacognitive Signals} \label{app:verbalize}

\begin{figure}[h]
    \centering
    \includegraphics[width=\linewidth]{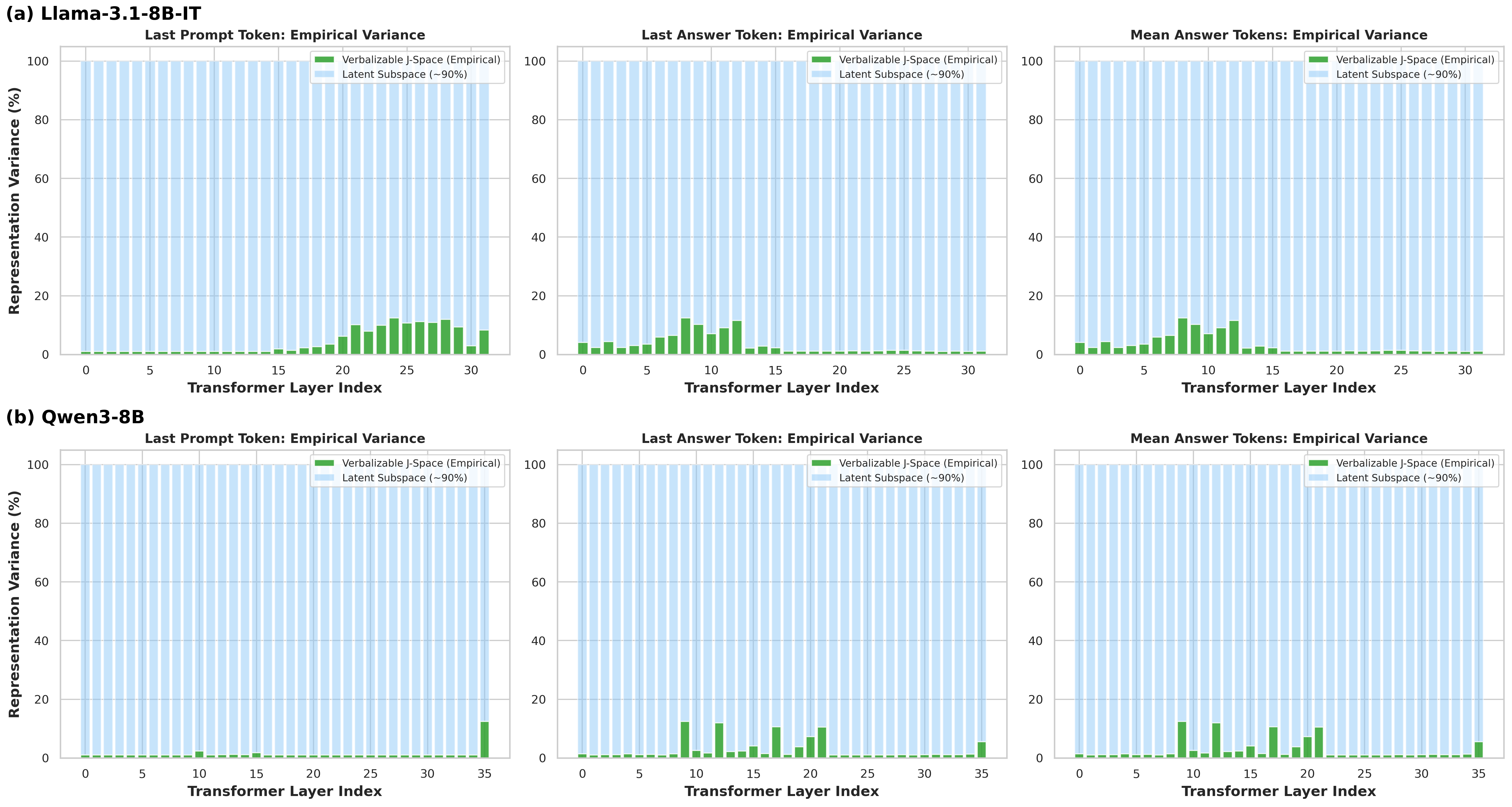}
    \caption{Proportion of hidden state variance explained by the verbalizable metacognitive direction vs.\ the non-verbalizable complement per layer for (a) Llama-3.1-8B-IT and (b) Qwen3-8B. Corresponds to Fig.~\ref{fig:is3}.}
    \label{fig:app-jl-variance}
\end{figure}

\begin{figure}[h]
    \centering
    \includegraphics[width=\linewidth]{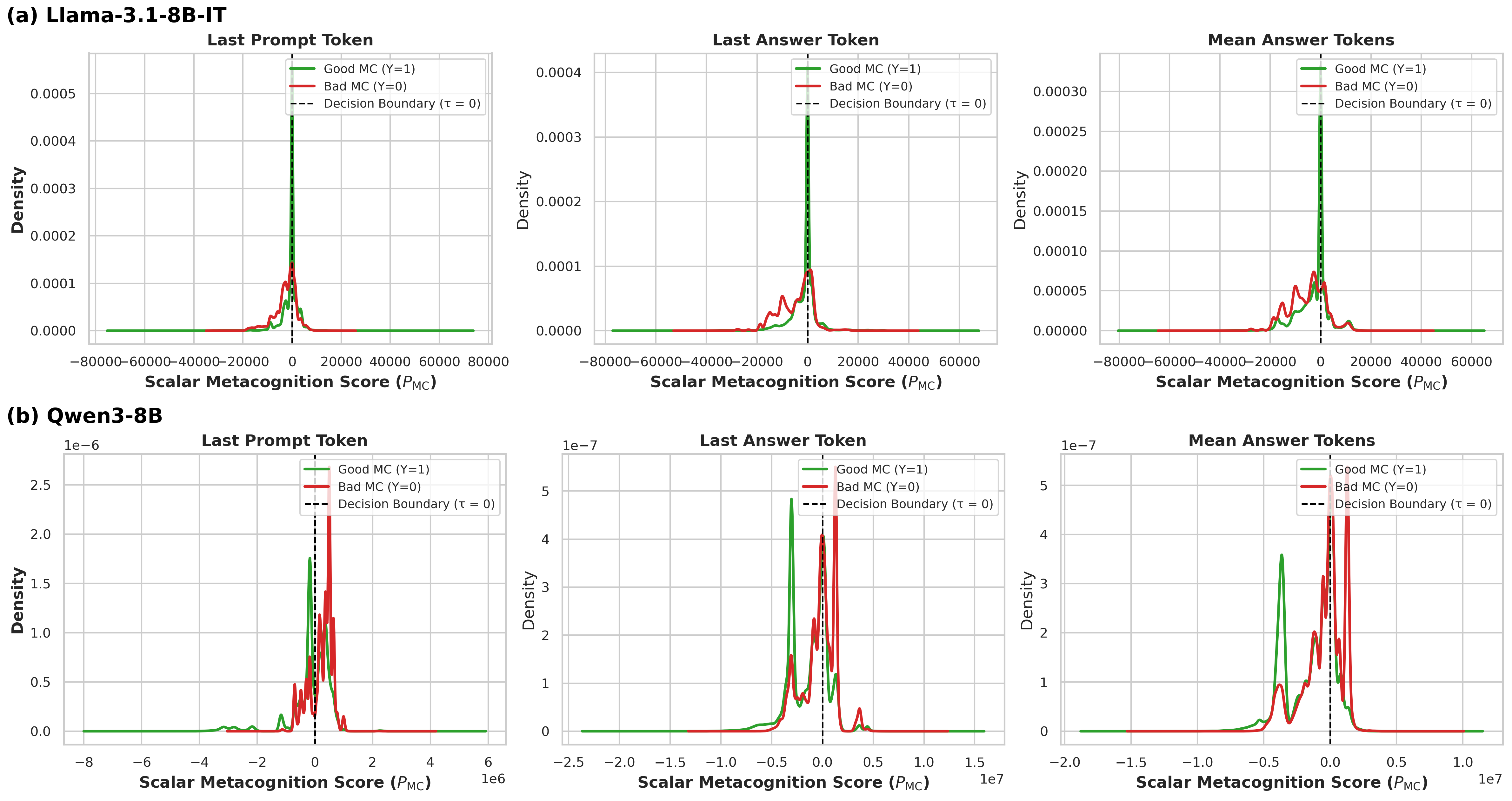}
    \caption{KDE probability density of $P_{\mathrm{MC}}$ for aligned ($Y{=}1$) vs.\ misaligned ($Y{=}0$) MC samples for (a) Llama-3.1-8B-IT and (b) Qwen3-8B. Corresponds to Fig.~\ref{fig:is4}.}
    \label{fig:app-jl-kde}
\end{figure}

For Gemma-3-12B-IT, we found that only a small fraction of the hidden state variance lies along directions that the model can verbalize. We repeat this analysis for Llama-3.1-8B-IT and Qwen3-8B (Fig.s~\ref{fig:app-jl-variance} and~\ref{fig:app-jl-kde}, corresponding to Fig.s~\ref{fig:is3} and~\ref{fig:is4}), finding that \textbf{verbalizable directions account for a minority of hidden state variance across models}. The verbalizable subspace explains at most $\sim$12\% of hidden state variance for either model (Fig.~\ref{fig:app-jl-variance}), consistent with the 6.8--11.8\% observed for Gemma-3-12B-IT, although the layers at which it peaks differ by model and token position. Correspondingly, the $P_{\mathrm{MC}}$ distributions of aligned and misaligned samples overlap substantially around the decision boundary, with misaligned samples carrying heavier negative tails for Llama-3.1-8B-IT and both classes multimodal for Qwen3-8B (Fig.~\ref{fig:app-jl-kde}).

\subsubsection{Temporal Dynamics} \label{app:res-temporal}

In \S\ref{sec:results}, we found for Gemma-3-12B-IT that $P_{\mathrm{MC}}$ peaks immediately before metacognitive failure onset, whereas $P_{\mathrm{FM}}$ strengthens only after MT failure onset. We examine whether these temporal profiles hold for other models, complementing Fig.s~\ref{fig:is6} and~\ref{fig:is9} in the main text with similar analyses for Llama-3.1-8B-IT and Qwen3-8B.

\begin{figure}[h]
    \centering
    \includegraphics[width=\linewidth]{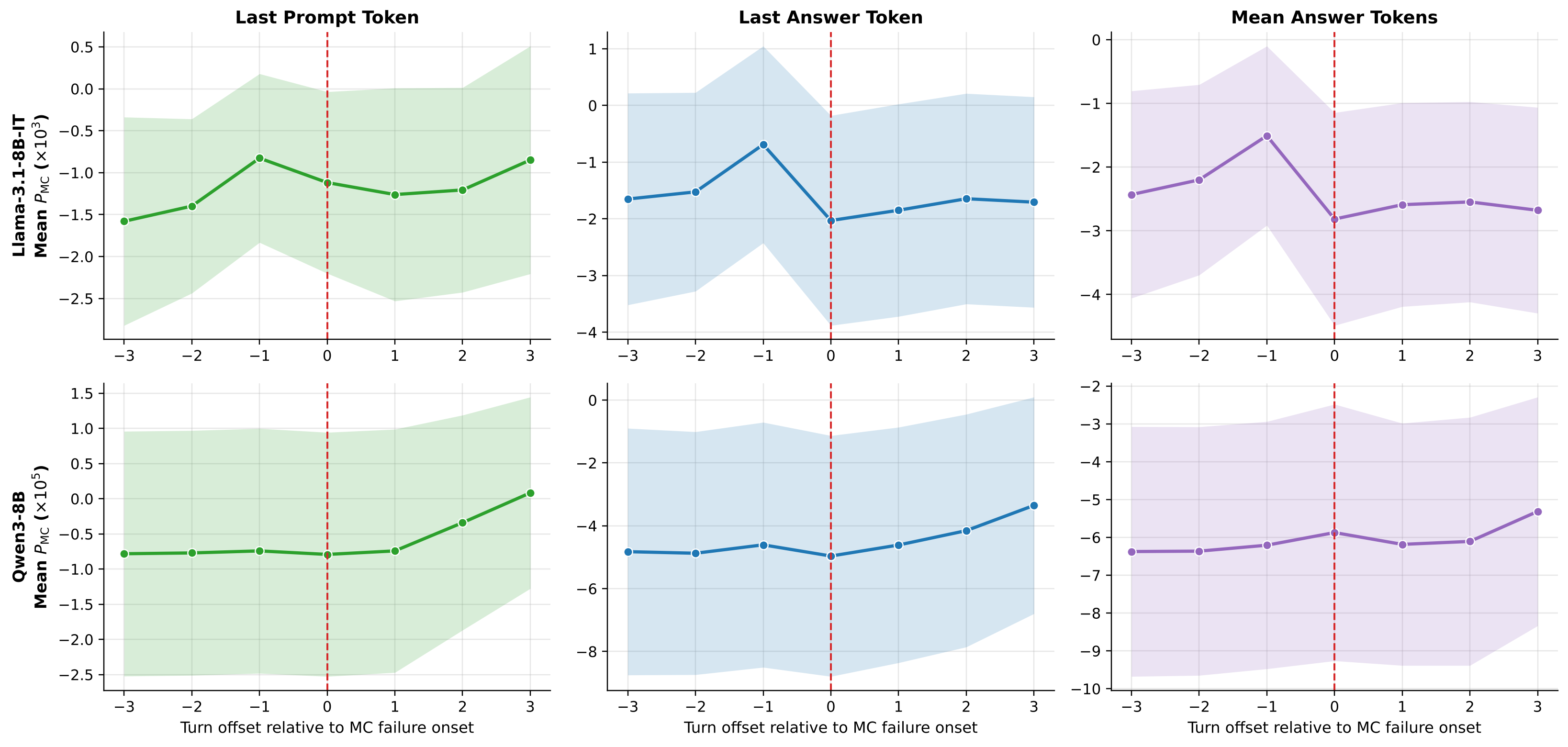}
    \caption{Mean $P_{\mathrm{MC}}$ at turn offsets $T{-}3$ to $T{+}3$ relative to MC failure onset ($T{=}0$, dashed) for Llama-3.1-8B-IT (top) and Qwen3-8B (bottom); shaded regions denote 95\% confidence intervals. Corresponds to Fig.~\ref{fig:is6}.}
    \label{fig:app-jl-temporal}
\end{figure}

\textbf{The early-warning behavior of $P_{\mathrm{MC}}$ is model-dependent.} As shown in Fig.~\ref{fig:app-jl-temporal}, for Llama-3.1-8B-IT, mean $P_{\mathrm{MC}}$ rises to $T{-}1$ and drops at failure onset at all three token positions, whereas for Qwen3-8B, trajectories remain flat through onset and increase thereafter.

\begin{figure}[h]
    \centering
    \includegraphics[width=0.85\linewidth]{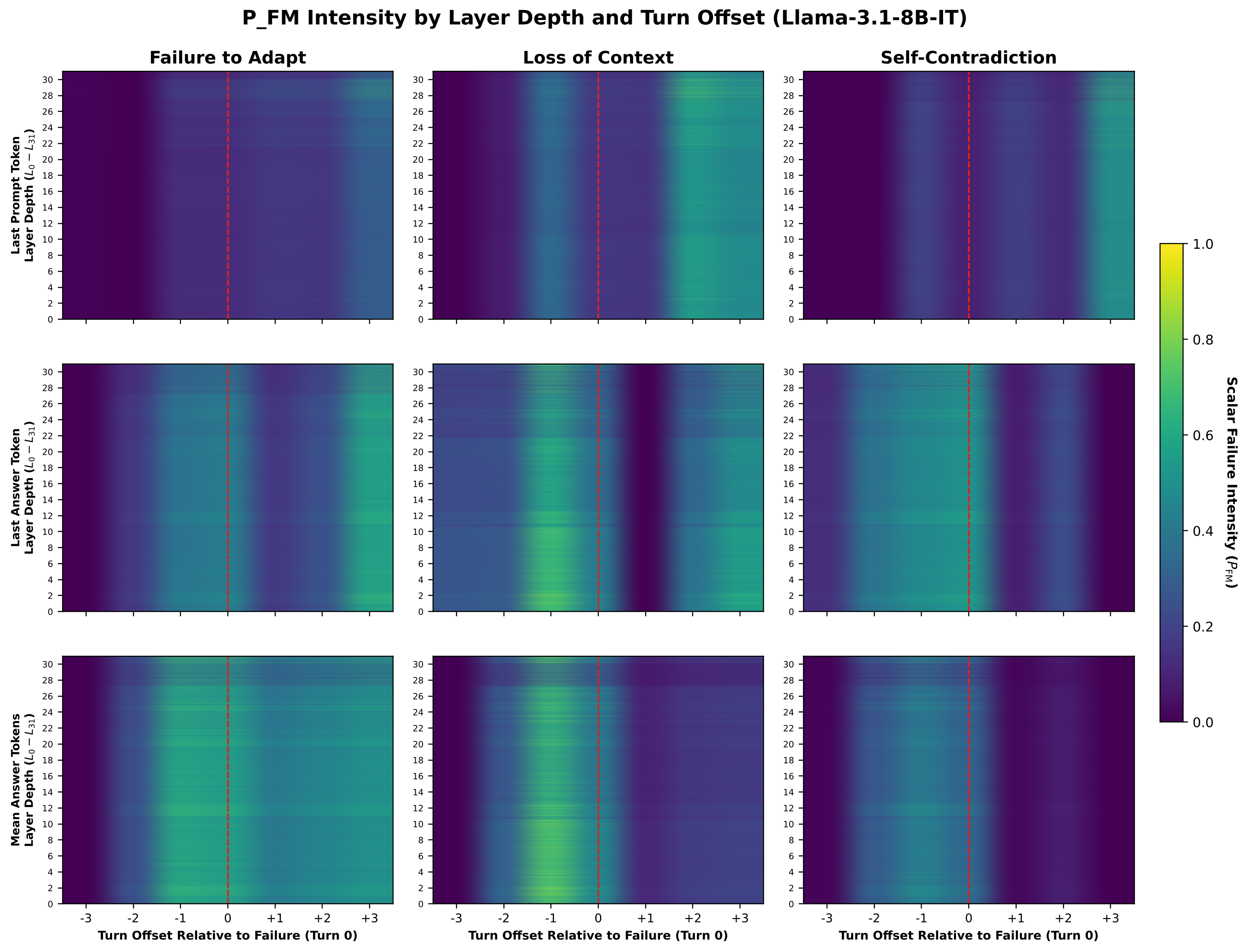}
    \caption{Spatiotemporal heatmaps of mean $P_{\mathrm{FM}}$ intensity by layer depth $\times$ turn offset relative to failure onset for Llama-3.1-8B-IT. Corresponds to Fig.~\ref{fig:is9}.}
    \label{fig:app-is9-llama}
\end{figure}

\begin{figure}[h]
    \centering
    \includegraphics[width=0.85\linewidth]{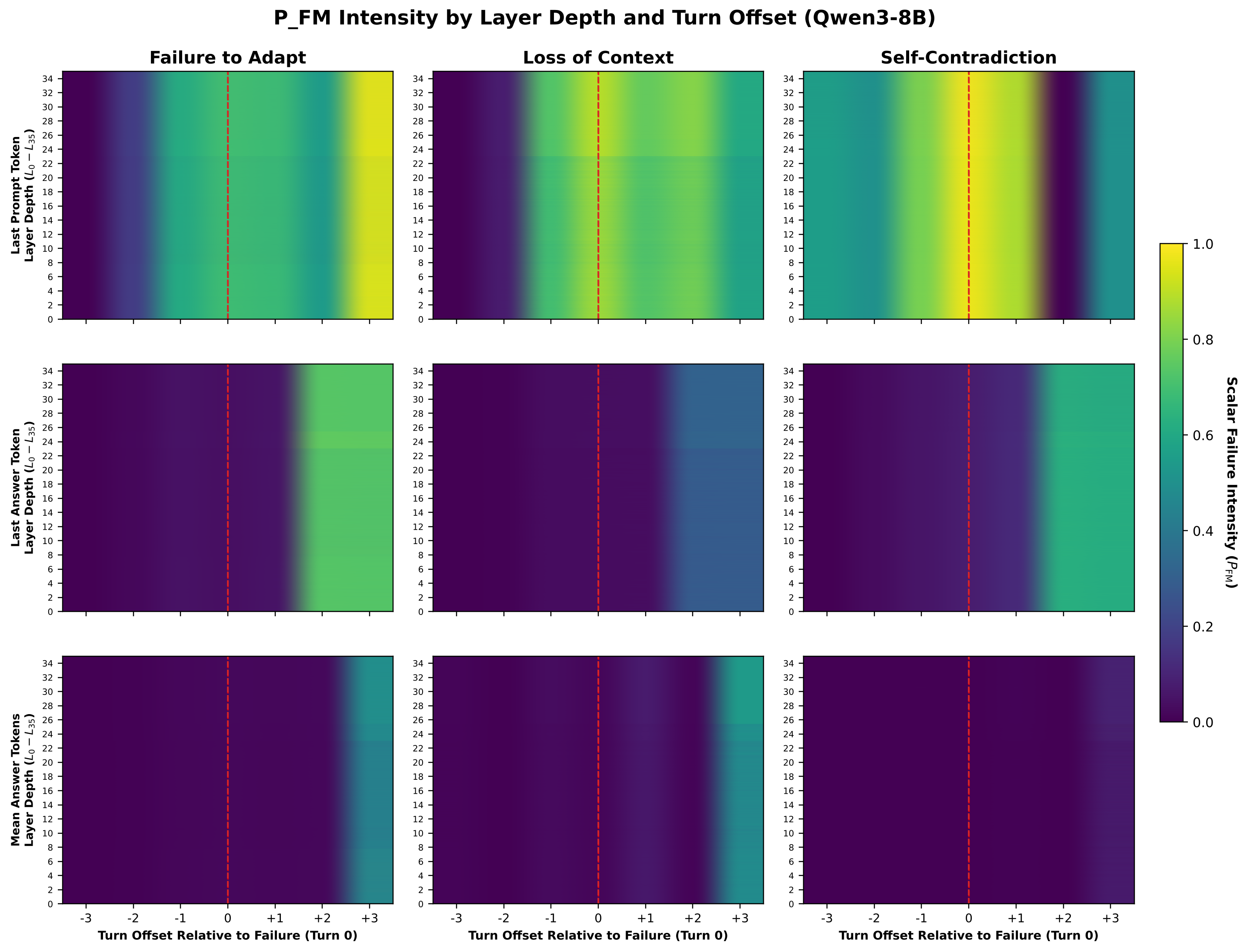}
    \caption{Spatiotemporal heatmaps of mean $P_{\mathrm{FM}}$ intensity by layer depth $\times$ turn offset relative to failure onset for Qwen3-8B. Corresponds to Fig.~\ref{fig:is9}.}
    \label{fig:app-is9-qwen}
\end{figure}

\textbf{$P_{\mathrm{FM}}$ varies with turn offset rather than depth.} We observe in Fig.s~\ref{fig:app-is9-llama} and~\ref{fig:app-is9-qwen} that, as for Gemma-3-12B-IT, $P_{\mathrm{FM}}$ intensity is largely uniform across layer depth and varies primarily with turn offset. For Qwen3-8B, the strongest signal again occurs at post-failure turns for most failure modes and token positions, whereas for Llama-3.1-8B-IT several settings instead peak around $T{-}1$, \textit{i.e.}, before failure onset.

Overall, we find the post-onset accumulation of $P_{\mathrm{FM}}$ to largely generalize across models, with the exception of several Llama-3.1-8B-IT settings, consistent with MT failures compounding as the conversation proceeds, whereas the anticipatory behavior of $P_{\mathrm{MC}}$ generalizes to Llama-3.1-8B-IT but not to Qwen3-8B. Thus, the pre-failure structure observed for Gemma-3-12B-IT is not universal across instruction-tuned LLMs, and may instead depend on factors such as post-training procedure or architecture.

\end{document}